\pdfoutput=1
\documentclass[11pt]{article}
\usepackage[T1]{fontenc}
\usepackage[utf8]{inputenc}
\usepackage{lmodern}
\usepackage{fullpage}
\usepackage{microtype}
\usepackage{amsmath,amssymb,amsthm,mathtools}
\usepackage{enumitem}
\usepackage{booktabs}
\usepackage{float}
\usepackage{xcolor}
\usepackage{fancyvrb}
\usepackage{algorithm}
\usepackage[noend]{algpseudocode}
\usepackage{tikz}
\usetikzlibrary{arrows.meta}
\usepackage[round]{natbib}
\usepackage[colorlinks=true,linkcolor=blue!55!black,citecolor=blue!55!black,urlcolor=blue!55!black]{hyperref}

\newtheorem{theorem}{Theorem}[section]
\newtheorem{lemma}[theorem]{Lemma}
\newtheorem{corollary}[theorem]{Corollary}
\newtheorem{proposition}[theorem]{Proposition}
\theoremstyle{definition}
\newtheorem{definition}[theorem]{Definition}
\newtheorem{construction}[theorem]{Construction}
\newcommand{\R}{\mathbb{R}}
\newcommand{\Z}{\mathbb{Z}}
\DeclareMathOperator*{\E}{\mathbb{E}}
\newcommand{\eps}{\varepsilon}
\newcommand{\Cal}{\mathsf{Cal}}
\newcommand{\SCal}{\mathsf{SCal}}
\newcommand{\Nr}{N}
\newcommand{\Ns}{N^{\mathsf{s}}}
\newcommand{\norm}[1]{\lVert #1\rVert}
\newcommand{\bignorm}[1]{\bigl\lVert #1\bigr\rVert}
\newcommand{\Bignorm}[1]{\Bigl\lVert #1\Bigr\rVert}
\newcommand{\inner}[2]{\langle #1,#2\rangle}
\newcommand{\ind}[1]{\mathbf{1}[#1]}
\newcommand{\floor}[1]{\lfloor #1\rfloor}
\newcommand{\ceil}[1]{\lceil #1\rceil}
\newcommand{\ball}[1]{B_{#1}^{d}}
\newcommand{\pstar}{p^{*}}
\newcommand{\Proj}{\Pi}

\title{Sharp Bounds for High-Dimensional Online Calibration}
\author{Jingwu Tang\\Carnegie Mellon University\\\texttt{jingwutang@cmu.edu}}
\date{}

\begin{document}
\pagenumbering{roman}
\maketitle
\begin{abstract}
A forecaster is calibrated if, among the rounds in which it makes the same prediction, the average outcome agrees with this prediction.
We study how many rounds are necessary to achieve calibration when the outcomes are high-dimensional vectors chosen by an adversary.
Recent work \citep{peng2025high,fishelson2025high,fishelson2026harmonic} overcame the curse of dimensionality for this problem: for any fixed accuracy $\eps$, the number of rounds is polynomial in the number of events when many events are predicted simultaneously, and independent of the dimension when the outcomes are in the Euclidean unit ball.
However, these upper bounds grow exponentially with $1/\eps$ in both cases, while the best known lower bound for the Euclidean ball is only $e^{\Omega(\eps^{-1/7})}$.

We prove the first matching lower bounds.
In sufficiently high dimensions, the optimal number of rounds is $d^{(1+o(1))/\eps}$ for predicting $d$ events and $\Theta(e^{\pi/\eps})$ for the Euclidean ball.
We also determine the order of the exponent for all $\ell_p$ balls.
Our upper bounds use a variant of the algorithm of \citet{fishelson2026harmonic}.
For the Euclidean ball in high dimensions, we show that no algorithm can achieve the same accuracy in fewer rounds than our variant with optimal parameters.
These lower bounds hold even if the adversary has to choose all outcomes before the first round.
If the forecaster has to commit to a single random prediction in every round, instead of announcing a distribution, the optimal number of rounds for the Euclidean ball increases by a factor of $\Theta(\eps^{-3})$.
A key idea in the lower bound for events is to hide from the forecaster how long each event will last.
\end{abstract}
\thispagestyle{empty}
\newpage
\pagenumbering{arabic}
\section{Introduction}
\label{sec:intro}

A weather forecaster is \emph{calibrated} if it rains on $30\%$ of the days on which the predicted probability of rain is $30\%$, and if the same is true for every other prediction \citep{dawid1982well}.
This is a basic requirement if we want to interpret the predictions as probabilities.
In this paper, we study the calibration of high-dimensional predictions.
Such predictions are common in machine learning, for example when a classifier assigns probabilities to thousands of labels \citep{guo2017calibration,gopalan2024computationally}.
If a forecaster predicts the probabilities of $d$ events every day, then for every vector $v\in[0,1]^d$, the $i$-th event has to occur on a $v_i$ fraction of the days with the prediction $v$.
This is a stronger requirement than calibration for each event separately, because the days are grouped by the entire vector $v$.

In the online setting, the forecaster makes a prediction in every round before it sees the outcome, and the outcomes can be chosen by an adversary.
\citet{foster1998asymptotic} proved that calibration is possible even in this case: there is a randomized forecaster whose average calibration error tends to zero as the number of rounds grows.
For a single event, the number of rounds that is needed to achieve an average error of $\eps$ is polynomial in $1/\eps$.
In high dimensions, however, the classical algorithms choose their predictions from an $\eps$-net, and they need $(1/\eps)^{O(d)}$ rounds \citep{mannor2010geometric,perchet2014approachability}.
\citet{hazan2012weak} posed it as an open problem to determine how many rounds are necessary.

Formally, let $Y\subseteq\R^d$ be a compact convex set of possible outcomes, and let $\norm\cdot$ be a norm on $\R^d$.
In each round $t=1,\ldots,T$, the forecaster announces a distribution $\mu_t$ over predictions in $Y$ with finite support, and then the adversary chooses an outcome $y_t\in Y$.
For every prediction $v$, we compare $v$ with the outcomes of the rounds in which it was used, where each round is weighted by the probability $\mu_t(v)$ of this prediction.
The calibration error after $T$ rounds is thus
\begin{equation}
\label{eq:cal}
\Cal_T \;=\; \sum_{v\in Y}\Bignorm{\sum_{t=1}^{T}\mu_t(v)\,(y_t-v)} .
\end{equation}
We use $\Nr(Y,\eps)$ to denote the minimax optimal number of rounds, that is, the minimum $T$ for which some forecaster guarantees $\E[\Cal_T]\le\eps T$ against every adversary, where both players may use private randomness.
We focus on two settings.
For the prediction of $d$ events, $Y$ is the cube $[0,1]^d$ and we use the $\ell_\infty$ norm, so that the error of a prediction is determined by the event with the largest deviation.
In the second setting, $Y$ is the Euclidean unit ball $\ball2$ and we use the $\ell_2$ norm.

The exponential dependence on the dimension was overcome only recently.
\citet{peng2025high} studied multi-class prediction, where $Y$ is the probability simplex with the $\ell_1$ norm, and gave an algorithm for which the number of rounds is polynomial in the number of classes for every fixed $\eps$.
\citet{fishelson2025high} generalized this approach to arbitrary convex sets and norms, and they obtained a bound for the Euclidean ball that does not depend on the dimension at all.
The best known upper bounds for our two settings are due to \citet{fishelson2026harmonic}, who proved for all $d\ge2$ that
\begin{equation}
\label{eq:fm}
\Nr([0,1]^d,\eps)\le d^{\,O(1/\eps)}
\qquad\text{and}\qquad
\Nr(\ball2,\eps)\le \exp\bigl(O(1/\eps)\bigr) .
\end{equation}

For every fixed accuracy, these bounds are at most polynomial in $d$, but they grow exponentially with $1/\eps$.
In sufficiently high dimensions, the best known lower bounds are only $\exp(\Omega(\eps^{-1/7}))$ for the Euclidean ball \citep{fishelson2025high} and $(\log d)^{\Omega(1/\eps)}$ for the cube, where the latter follows from a lower bound for swap regret \citep{zou2026swap}.
Thus it was not even known whether the number of rounds for the cube has to grow polynomially with $d$ for a fixed $\eps$, or whether $\mathrm{polylog}(d)$ rounds are sufficient.
So far, the optimal exponent is only known for multi-class prediction, where \citet{zou2026ordered} recently proved that $d^{(2+o(1))/\eps}$ rounds are necessary and sufficient in high dimensions.

\begin{samepage}
This leads to the main question of this paper:
\begin{center}
\emph{What is the minimax optimal number of rounds \\ to achieve an average calibration error of $\eps$ in high dimensions?}
\end{center}
\end{samepage}

\subsection{Our Results}
\label{sec:contributions}

We answer this question for the cube and for the Euclidean ball.
We show that in sufficiently high dimensions, the upper bounds in \eqref{eq:fm} are optimal up to a constant factor in the exponent, and we determine the optimal constants.
For the Euclidean ball in high dimensions, we also show that no algorithm can achieve the same accuracy in fewer rounds than our variant of the algorithm of \citet{fishelson2026harmonic} with optimal parameters.
Finally, we show that the optimal number of rounds for the ball increases by a factor of $\Theta(1/\eps^3)$ if the forecaster has to commit to a single random prediction in every round, instead of announcing a distribution.
Our first result concerns the cube.

\begin{theorem}[Cube, informal version of Theorems~\ref{thm:cube-upper} and~\ref{thm:cube-lower}]
\label{thm:cube-main}
If $d$ grows faster than any polynomial in $1/\eps$ as $\eps\to0$, then the optimal number of rounds for the cube is
\[
\Nr([0,1]^d,\eps)\;=\;d^{\,(1+o(1))/\eps} .
\]
\end{theorem}

In particular, reducing the error by a factor of two essentially squares the number of rounds.
For the upper bound, we give an algorithm that needs at most $(50d)^{1/\eps}$ rounds for all $d$ and $\eps$.
The lower bound holds even if all outcomes are in $\{0,1\}^d$, so that they only record which of the $d$ events occur.
In smaller dimensions $d\ge1/\eps^3$, we still obtain a lower bound of $d^{\,\Omega(1/\eps)}$ (Corollary~\ref{cor:all-dim}).
Our second result concerns the Euclidean ball.

\begin{theorem}[Euclidean ball, informal version of Theorems~\ref{thm:ball-upper}, \ref{thm:ball-rounds} and~\ref{thm:ball-factor}]
\label{thm:ball-main}
If $d\ge C/\eps^5$ for a sufficiently large constant $C$, then the optimal number of rounds for the Euclidean unit ball is
\[
\Nr(\ball2,\eps)\;=\;\Theta\bigl(e^{\pi/\eps}\bigr) .
\]
Under the weaker condition that $d$ grows faster than $1/\eps^2$ as $\eps\to0$, it is $e^{(\pi+o(1))/\eps}$.
\end{theorem}

Here $e^{\pi/\eps}$ rounds are sufficient in every dimension.
The lower bounds require some condition on $d$, because for any fixed $d$ a number of rounds that is polynomial in $1/\eps$ is sufficient.
For $d\le1/\eps^2$, we still obtain a lower bound of $\exp(\Omega(\sqrt d))$ (Corollary~\ref{cor:all-dim}).
The constant $\pi$ is the norm of the discrete Hilbert transform, as we explain in Section~\ref{sec:overview}.
If $d$ grows faster than $1/\eps^5$, we even determine the constant factor: the optimal number of rounds is then $\bigl(\frac{\pi e^{-\gamma}}{16}+o(1)\bigr)\,e^{\pi/\eps}$, where $\gamma$ is Euler's constant (Theorem~\ref{thm:ball-constant}).

Prior to our work, not even the order of the exponent was known for these two sets.
The starting point for our lower bounds is the optimal lower bound of \citet{zou2026ordered} for the simplex, which is based on randomly labeled trees \citep{peng2025high}, and which tests the predictions with random vectors that are hidden from the forecaster.
We first extend this approach to the cube and the Euclidean ball, and we obtain lower bounds of the optimal order.
However, this extension loses a constant factor in the exponent, and new ideas are needed to obtain the optimal constants.
For the cube, every event in this extension occurs in several consecutive rounds, and the forecaster knows in advance when it will end.
Our key idea is to hide this as well, which squares the number of rounds in the lower bound.
For the Euclidean ball, the outcomes and the tests are both sums of random vectors, but the outcomes in this extension contain many more of them.
Our key idea is to use weighted sums with the same decreasing weights for both.
The matching upper bounds improve the constants in \eqref{eq:fm}.

\paragraph{All $\ell_p$ balls.}
We also determine the order of the exponent for all $\ell_p$ balls.
For $1\le p\le\infty$, let $\ball p$ be the unit ball of the $\ell_p$ norm in $\R^d$, where we also measure errors in the $\ell_p$ norm.
Let $\pstar$ be the larger one of $p$ and its dual exponent $p/(p-1)$, so that $\pstar=\infty$ for $p\in\{1,\infty\}$.

\begin{theorem}[$\ell_p$ balls, informal version of Theorem~\ref{thm:lp-lower}]
\label{thm:lp-main}
For all $1\le p\le\infty$, all sufficiently small $\eps$ and all $d\ge1/\eps^3$, we have
\[
\Nr(\ball p,\eps)\;=\;e^{\Theta(\min\{\pstar,\,\log d\}/\eps)} ,
\]
where the hidden constants do not depend on $p$, $d$ or $\eps$.
\end{theorem}

The upper bound in Theorem~\ref{thm:lp-main} is due to \citet{fishelson2026harmonic}, and we prove the matching lower bound.\footnote{For $p=1$ the lower bound also follows from a result of \citet{zou2026ordered} for the simplex with the same condition on $d$, since replacing each prediction by a nearest point of the simplex increases the error by at most a factor of two.}
The exponent $3$ in the condition on $d$ can be replaced by any constant larger than $2$.
For fixed $1<p<\infty$, our construction for the Euclidean ball also gives an explicit constant in the lower bound (Theorem~\ref{thm:lp-constant}).
We summarize these bounds in Table~\ref{tab:results}.

\begin{table}[t]
\centering
\small
\begin{tabular}{@{}l@{\quad}l@{\quad}l@{\quad}l@{\quad}l@{}}
\toprule
 & \multicolumn{2}{l}{Previous results} & \multicolumn{2}{l}{This paper}\\
\cmidrule(r){2-3}\cmidrule{4-5}
Outcomes & Upper bound & Lower bound & Number of rounds & Dimension\\
\midrule
Cube $[0,1]^d$ & $d^{\,O(1/\eps)}$ & $(\log d)^{\Omega(1/\eps)}$ & $d^{\,(1+o(1))/\eps}$ & $d=(1/\eps)^{\omega(1)}$\\[3pt]
Ball $\ball2$ & $e^{O(1/\eps)}$ & $e^{\Omega(\eps^{-1/7})}$ & $\Theta(e^{\pi/\eps})$ & $d\ge C/\eps^5$\\[3pt]
Ball $\ball p$ & $e^{O(\min\{\pstar,\log d\}/\eps)}$ & for $p\in\{1,2,\infty\}$ & $e^{\Theta(\min\{\pstar,\log d\}/\eps)}$ & $d\ge1/\eps^3$\\
\bottomrule
\end{tabular}
\caption{The number of rounds needed to achieve an average calibration error of $\eps$ in sufficiently high dimensions, if the forecaster announces its distributions.
The last column contains the conditions on the dimension in our theorems, which are only needed for the lower bounds.
For the Euclidean ball, we also show that the optimal number of rounds is $\bigl(\frac{\pi e^{-\gamma}}{16}+o(1)\bigr)\,e^{\pi/\eps}$ if $d=\omega(1/\eps^5)$ and $e^{(\pi+o(1))/\eps}$ if $d=\omega(1/\eps^2)$, where $\gamma$ is Euler's constant.
The previous upper bounds are due to \citet{fishelson2026harmonic}, and the previous lower bound for the Euclidean ball is due to \citet{fishelson2025high}.
The previous lower bound for the cube follows from the lower bound of \citet{zou2026swap} for swap regret if $d\ge(1/\eps)^{1/\eps}$.}
\label{tab:results}
\end{table}

\paragraph{An optimal algorithm.}
For our upper bounds, we use a simple variant of the algorithm of \citet{fishelson2026harmonic}.
After every round, the forecaster stores a weighted sum of the past outcomes, projected onto $Y$, as a new prediction.
In every round it uses the stored predictions and a fixed default prediction with certain probabilities, where all weights and probabilities are chosen before the first round.
\citeauthor{fishelson2026harmonic} store weighted averages instead, so that no projection is needed, and they show that no other choice of the weights improves their bound by more than a constant factor.
However, a general forecaster can choose its predictions and their probabilities depending on the past outcomes in an arbitrary way.
For the Euclidean ball, we show that in high dimensions this flexibility does not save a single round.

\begin{theorem}[Optimal algorithm, informal version of Theorem~\ref{thm:any-horizon} and~Corollary~\ref{cor:exact-rounds}]
\label{thm:algorithm-main}
For any $\eps>0$ and all sufficiently large $d$, our algorithm with optimal parameters achieves an average calibration error of $\eps$ for the Euclidean unit ball in $\Nr(\ball2,\eps)$ rounds, so no algorithm can achieve the same accuracy in fewer rounds.
\end{theorem}

While Theorem~\ref{thm:ball-main} determines the number of rounds up to a constant factor, this result is exact.
We obtain it from a result for every fixed number of rounds $T$: as $d\to\infty$, the minimax optimal calibration error converges to a number $\Phi_T$, and the algorithm with the best weights guarantees an error of at most $\Phi_T$ in every dimension.
Hence the optimal number of rounds in high dimensions is the smallest $T$ with $\Phi_T\le\eps T$.
We characterize $\Phi_T$ by a semidefinite program.
The proof is based on the minimax theorem, by which finding the best weights for the algorithm is dual to finding the best outcomes and test vectors for the lower bound.
We also show that $\Phi_T=\frac{\pi T}{\log T+O(1)}$, which leads to the bound $\Theta(e^{\pi/\eps})$ in Theorem~\ref{thm:ball-main}, and a more precise analysis of $\Phi_T$ gives the constant factor.

\paragraph{Sampled predictions.}
In the model above, the forecaster announces the entire distribution $\mu_t$.
In a more demanding version of the problem, the forecaster has to commit to a single prediction $v_t$ that is drawn from $\mu_t$, and the calibration error is computed from the realized predictions $v_1,\ldots,v_T$.
We denote the optimal number of rounds for this version by $\Ns(Y,\eps)$.
The lower bounds in the theorems above hold for both versions.
In the upper bounds for the cube and the Euclidean ball, sampling costs at most a factor that is polynomial in $1/\eps$ and $\log d$ (Theorems~\ref{thm:sampled} and~\ref{thm:sampled-ball}), and for the other $\ell_p$ balls it only affects the constant in the exponent (Theorem~\ref{thm:lp-sampled}).
For the Euclidean ball in high dimensions, we determine this factor.

\begin{theorem}[Sampled predictions, informal version of Theorem~\ref{thm:sampled-ball}]
\label{thm:sampled-main}
If $d\ge C/\eps^5$ for a sufficiently large constant $C$, then the optimal number of rounds for sampled predictions and the Euclidean unit ball is
\[
\Ns(\ball2,\eps)\;=\;\Theta\bigl(\eps^{-3}\,e^{\pi/\eps}\bigr) .
\]
\end{theorem}

Compared to Theorem~\ref{thm:ball-main}, sampling thus increases the optimal number of rounds by a factor of $\Theta(1/\eps^3)$, and Theorem~\ref{thm:algorithm-main} only holds for announced distributions.
For the upper bound, we follow \citet{fishelson2026harmonic} and repeat every distribution in a block of consecutive rounds, and we show that blocks of length $\Theta(1/\eps^3)$ are sufficient.
For the lower bound, the adversary also repeats its outcomes in blocks, and it decides when a block ends based on the past predictions.
In contrast, all our other lower bounds already hold for an oblivious adversary, who fixes all outcomes before the first round.
Our upper bounds hold against an adaptive adversary.

\paragraph{Implications.}
Our lower bound for the cube separates calibration from swap regret.
Suppose that the outcomes are the payoffs of $d$ actions.
A decision maker who always plays the best action according to a calibrated forecast has small swap regret \citep{foster1997calibrated}.
For any sufficiently small constant $\eps$, an average swap regret of $\eps$ can also be achieved directly in $\mathrm{polylog}(d)$ rounds \citep{dagan2024external,peng2024fast}, whereas calibration requires $d^{\,\Omega(1/\eps)}$ rounds by Corollary~\ref{cor:all-dim}.
Thus calibrated forecasts are much more expensive than small swap regret for a single decision maker.

For a single binary event, it is known that weaker guarantees than calibration are sufficient for downstream decision makers, and that they can be achieved much faster \citep{kleinberg2023ucalibration,hu2024predict}.
Our results provide additional motivation for developing such guarantees for high-dimensional outcomes \citep{noarov2025high,roth2024forecasting,tang2026dimension}.

\paragraph{Formal verification.}
We formalized both versions of the problem in Lean~4 \citep{demoura2021lean} using the library Mathlib \citep{mathlib2020}, and we formally verified all theorems that we prove in this paper, with the same constants.
We describe the formalization in Appendix~\ref{sec:lean}.

\subsection{Technical Overview}
\label{sec:overview}

We first explain our lower bounds, which contain the main new ideas, then the algorithm for the upper bounds, and finally why no algorithm is better for the Euclidean ball and why sampling costs a factor of $1/\eps^3$.

\paragraph{Lower bounds: a new test for every round.}
To prove a lower bound, we construct a random sequence of outcomes on which every forecaster has a large calibration error.
For simplicity, we explain this for a forecaster that makes a single prediction in every round.
Fix a prediction $v$, and let $S$ be the set of rounds in which the forecaster uses $v$.
To show that the vector $\sum_{s\in S}(y_s-v)$ has a large norm, it suffices to find a \emph{test}, that is, a vector $g$ with dual norm at most $1$, for which $\sum_{s\in S}\inner{g}{y_s-v}$ is large.
On the cube, for example, the unit vector $g=e_i$ tests whether the $i$-th event occurs more often than predicted.
If we choose the test at random with expectation zero and hide it from the forecaster, then $\inner gv$ has expectation zero as well, and it remains to choose outcomes for which $\inner g{y_s}$ is large.
However, the forecaster may recognize the test as soon as it sees such an outcome, and then it can decide whether to use $v$ again depending on $\inner gv$.

\citet{zou2026ordered} solved this problem for the simplex by choosing a new test for every round, and we use the same idea for general norms.
The forecaster may still recognize the test of round $t$ after this round, but this does not help, because the next use of $v$ comes with a new test.
Together with the outcomes, we generate random tests $g_1,\ldots,g_T$ with the following two properties, up to small errors that we ignore in this overview:
\begin{itemize}[nosep]
\item \emph{Fresh.} Given everything that the forecaster has seen before round $t$, the test $g_t$ has expectation zero.
Hence $\inner{g_t}{v}$ has expectation zero for any prediction $v$ that the forecaster makes in round $t$.
\item \emph{Visible in the future.} The test $g_t$ \emph{detects} all outcomes from round $t$ on, that is, we have $\inner{g_t}{y_s}\ge\lambda$ for all $s\ge t$ and a fixed number $\lambda>0$.
For $s<t$, the inner product $\inner{g_t}{y_s}$ is zero.
\end{itemize}

Given such tests, we test $v$ with the average of the tests $g_t$ over all rounds $t\in S$.
This average also has dual norm at most $1$, and we obtain
\begin{equation}
\label{eq:overview-pairs}
\Bigl\langle\frac{1}{|S|}\sum_{t\in S}g_t\,,\,\sum_{s\in S}(y_s-v)\Bigr\rangle
\;=\;\frac{1}{|S|}\sum_{t,s\in S}\inner{g_t}{y_s}\;-\;\sum_{t\in S}\inner{g_t}{v} .
\end{equation}
The last sum has expectation zero, because $g_t$ is still fresh when the forecaster decides to use $v$ in round $t$.
In the other term, the inner products with $t\le s$ are at least $\lambda$, and the remaining ones are zero.
Since more than half of all pairs $(t,s)$ satisfy $t\le s$, this term is larger than $\frac{\lambda}2|S|$.
Summing over all predictions $v$, we conclude that the average calibration error is at least $\lambda/2$ in expectation (Lemma~\ref{lem:fresh}).
It remains to construct such outcomes and tests, where $\lambda$ should be as large as possible.

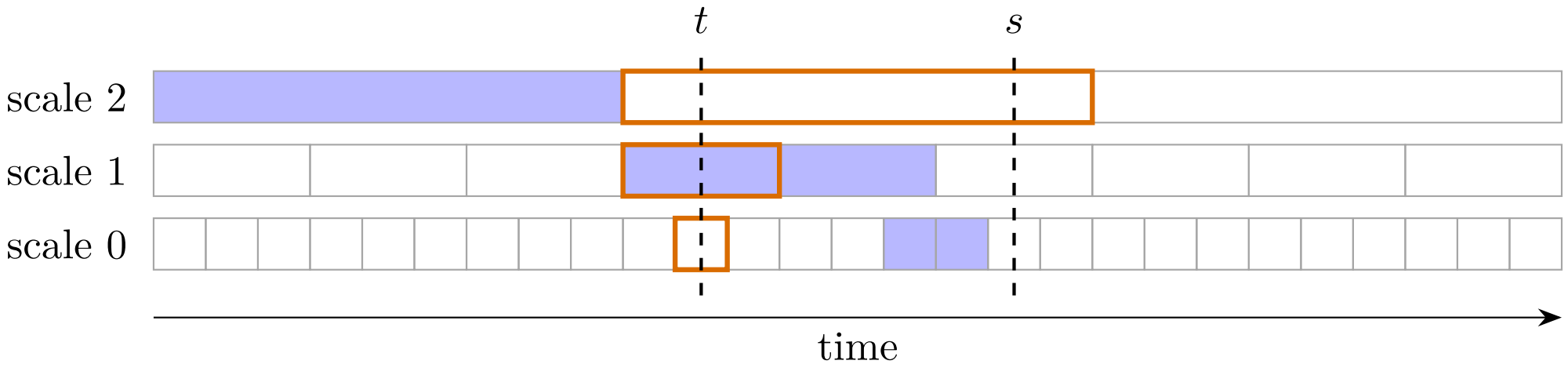
\begin{figure}[t]
\centering
\begin{tikzpicture}[x=0.44cm,y=0.62cm,>={Stealth[length=2mm]}]
\fill[blue!28] (0,2) rectangle (9,2.7);
\fill[blue!28] (9,1) rectangle (15,1.7);
\fill[blue!28] (14,0) rectangle (16,0.7);
\foreach \r in {0,...,2}{\draw[gray!70] (9*\r,2) rectangle ++(9,0.7);}
\foreach \r in {0,...,8}{\draw[gray!70] (3*\r,1) rectangle ++(3,0.7);}
\foreach \r in {0,...,26}{\draw[gray!70] (\r,0) rectangle ++(1,0.7);}
\draw[orange!85!black,very thick] (9,2) rectangle (18,2.7);
\draw[orange!85!black,very thick] (9,1) rectangle (12,1.7);
\draw[orange!85!black,very thick] (10,0) rectangle (11,0.7);
\draw[dashed,thick] (10.5,-0.35)--(10.5,3.05); \node[anchor=south] at (10.5,3.0) {\small $t$};
\draw[dashed,thick] (16.5,-0.35)--(16.5,3.05); \node[anchor=south] at (16.5,3.0) {\small $s$};
\node[anchor=east] at (-0.2,2.35) {\small scale $2$};
\node[anchor=east] at (-0.2,1.35) {\small scale $1$};
\node[anchor=east] at (-0.2,0.35) {\small scale $0$};
\draw[->] (0,-0.65)--(27,-0.65) node[midway,below] {\small time};
\end{tikzpicture}
\caption{Blocks at three scales for $K=3$.
The test of round $t$ uses the events of the three blocks with a thick border, which contain $t$.
In round $s$, the events of the blue blocks occur, which are the last $K-1$ blocks before the block of $s$ at every scale (blocks before the first round are not shown).
Scale $1$ is the largest scale at which $t$ and $s$ are in different blocks.
At this scale, the block of $t$ is one of the blue blocks, so the test of round $t$ detects the outcome of round $s$.}
\label{fig:blocks}
\end{figure}

\paragraph{A first construction.}
We first describe a construction for the cube that is based on the randomly labeled trees of \citet{peng2025high} and \citet{zou2026ordered} for the simplex.
We divide time into blocks at $R$ different scales, where a block of scale $j$ consists of $K^j$ consecutive rounds, and $T=K^R$.
For every block we choose one of the $d$ events at random, and this event occurs in all rounds of the next $K-1$ blocks of the same scale, as illustrated in Figure~\ref{fig:blocks}.
Hence the forecaster does not see the event of a block until the block is over.
The test of round $t$ is an average over the $R$ blocks that contain $t$, where a block with event $i$ contributes the vector $e_i-\frac1d(1,\ldots,1)$, which compares this event with the average of all events.
This test is fresh, because none of these $R$ events has been revealed before round $t$, and the vector $e_i-\frac1d(1,\ldots,1)$ has expectation zero for a random event $i$.
Now consider a later round $s$, and let $j$ be the largest scale at which $t$ and $s$ are in different blocks.
Both rounds are in the same block of scale $j+1$, so the block of $s$ is one of the $K-1$ blocks after the block of $t$.
Therefore, the event of the block of $t$ occurs in round $s$, and the test of round $t$ detects the outcome of round $s$.\footnote{In Section~\ref{sec:blocks} we also shift the tests by one round, so that the test of round $t$ detects the outcome of round $t$ itself.}

We divide the test by $2$, so that its $\ell_1$ norm is at most $1$, and we obtain $\lambda\approx\frac1{2R}$ for $T=K^R$ rounds.
Since fewer than $RK$ events occur in each round, the contribution of the vector $\frac1d(1,\ldots,1)$ is negligible if $K$ is smaller than $d$ by a factor that is polynomial in $R$.
The average error $\frac\lambda2\approx\frac1{4R}$ is equal to $\eps$ for $R\approx\frac1{4\eps}$, which gives a lower bound of about $d^{1/(4\eps)}$ in high dimensions.
This is already the optimal order of the exponent, which was not known before.
In Section~\ref{sec:fresh} we extend the construction to all $\ell_p$ balls and prove Theorem~\ref{thm:lp-main}.

\paragraph{Where the constant factors are lost.}
There are two reasons why this construction does not give the optimal constants.
The first reason is that only half of the pairs contribute to \eqref{eq:overview-pairs}.
\citet{zou2026ordered} avoided this loss for the simplex with an integration argument.
We instead average only over the tests from the first one percent of the uses of $v$, because these tests detect almost all outcomes in $S$.
However, whether round $t$ belongs to the first one percent depends on how often the forecaster will use $v$ in the future, so the inner products $\inner{g_t}{v}$ do not cancel in expectation anymore.
We therefore need tests for which $\inner{g_t}{v}$ is typically much smaller than $\lambda$ (Lemma~\ref{lem:sharp}).
For the Euclidean ball, it suffices to choose every event from a large set of coordinates, because a vector of norm $1$ has only a few large entries.
In the cube, all entries of $v$ can be large, so we instead average the tests over many independent copies of the construction, whose contributions to $\inner{g_t}{v}$ mostly cancel.

The second reason is that $\lambda$ becomes smaller with every additional scale, because we have to divide the tests, and in the Euclidean ball also the outcomes, by their norms.
In return, a scale only multiplies the number of rounds by $K$.
We improve this trade-off with two new constructions: for the Euclidean ball, every scale increases the product of the two norms by a smaller amount, and for the cube, every scale multiplies the number of rounds by a larger factor.

\paragraph{The Euclidean ball: the same weights for outcomes and tests.}
In the Euclidean ball, an event is simply a coordinate, and an outcome can show an event with any weight, which is the value of this coordinate.
In the first construction, every outcome shows the events of $K-1$ blocks at every scale, whereas the test only uses the event of a single block.
Hence the outcomes have a larger norm than the tests, and after we divide both vectors by their norms, we only get $\lambda\approx\frac{1}{R\sqrt{K-1}}$.
Since $R=\log T/\log K$, this is at most about $0.8/\log T$, no matter how we choose $K$.

We now treat the outcomes and the tests symmetrically.
At every scale, the outcome shows the events of the last $K-1$ blocks with weights $\alpha_0,\alpha_1,\ldots,\alpha_{K-2}$, starting from the most recent one, and the test uses the events of the current block and the next $K-2$ blocks with the same weights (see Figure~\ref{fig:weights} on page~\pageref{fig:weights}).
The test may depend on the events of future blocks, because the forecaster never sees it, and it is still fresh if we subtract the average over all possible events as before.
Suppose that the block of $t$ is $m+1$ blocks before the block of $s$, where $m\le K-2$.
Then the block of $t$ and the $m$ blocks after it appear in both vectors.
We choose the weights such that these blocks contribute
\[
\sum_{k=0}^{m}\alpha_k\,\alpha_{m-k}\;=\;1
\]
to the inner product for every such $m$.
This condition says that the square of the power series $\sum_k\alpha_kx^k$ is $\sum_mx^m=\frac1{1-x}$, so $\alpha_k$ has to be the $k$-th coefficient of $(1-x)^{-1/2}$.
The same weights appear in a classical matrix factorization \citep{bennett1977schur}, which we discuss in Section~\ref{sec:related}.
These coefficients are $\alpha_k=4^{-k}\binom{2k}{k}$, which is close to $\frac{1}{\sqrt{\pi k}}$ by Stirling's formula, and hence $\sum_{k<K}\alpha_k^2\approx\frac1\pi\log K$.
For $R$ scales, the squares of both norms are thus about $\frac R\pi\log K$, and after the normalization we obtain
\[
\lambda\;\approx\;\frac{\pi}{R\log K}\;=\;\frac{\pi}{\log T} .
\]
Without the loss from the pairs, the average error is about $\lambda$, and this gives a lower bound of $e^{(\pi-o(1))/\eps}$ rounds.

For any fixed $\eta>0$, a sufficiently large constant $K$ still gives a lower bound of $e^{(\pi-\eta)/\eps}$, and then every vector contains $O(R)$ events.
If we choose each of them from a separate set of $M$ coordinates, then $\inner{g_t}{v}$ is typically at most of order $1/\sqrt{RM}$.
It therefore suffices that $M$ is a large multiple of $R$, and the construction only needs $O(1/\eps^2)$ dimensions.
If $d$ grows faster than $1/\eps^2$, we can let $\eta$ tend to zero, which gives the second part of Theorem~\ref{thm:ball-main}.

\paragraph{The cube: hiding how long an event lasts.}
On the cube, an outcome can show many events at no cost, and only the norm of the tests grows with the number of scales.
With the tests from the first uses of $v$, the average error is about $\lambda\approx\frac1{2R}$, so we can use $R\approx\frac1{2\eps}$ scales.
In order to reach $d^{1/\eps}$ rounds, every scale has to multiply the number of rounds by almost $d^2$, whereas a scale of the first construction only gives a factor of $K\le d$.

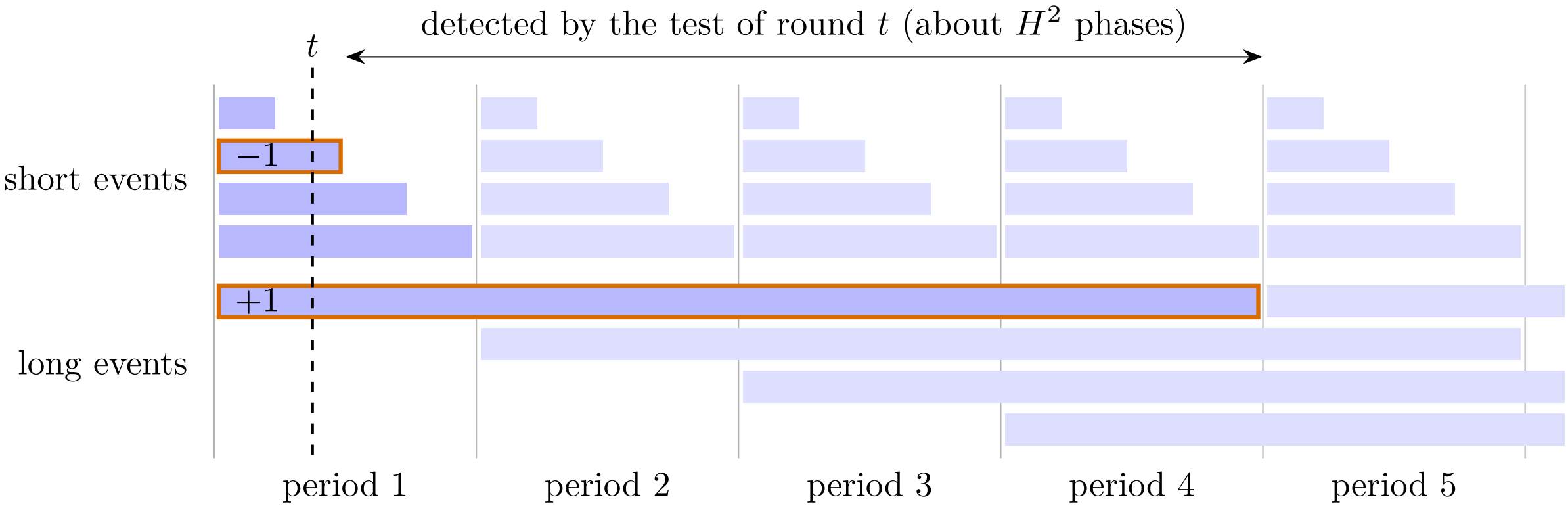
\begin{figure}[t]
\centering
\begin{tikzpicture}[x=0.66cm,y=0.43cm,>={Stealth[length=2mm]}]
\foreach \q in {0,...,5}{\draw[gray!60] (4*\q,0.05)--(4*\q,-8.7);}
\begin{scope}
\clip (-0.2,0.6) rectangle (20.6,-9);
\foreach \q in {1,...,4}{\foreach \l in {1,...,4}{\fill[blue!13] (4*\q+0.07,-\l+0.74) rectangle (4*\q+\l-0.07,-\l);}}
\foreach \q/\r in {1/6,2/7,3/8,4/5}{\fill[blue!13] (4*\q+0.07,-\r+0.34) rectangle (4*\q+15.93,-\r-0.4);}
\foreach \l in {1,...,4}{\fill[blue!28] (0.07,-\l+0.74) rectangle (\l-0.07,-\l);}
\fill[blue!28] (0.07,-4.66) rectangle (15.93,-5.4);
\end{scope}
\draw[orange!85!black,very thick] (0.07,-1.26) rectangle (1.93,-2);
\draw[orange!85!black,very thick] (0.07,-4.66) rectangle (15.93,-5.4);
\node at (0.66,-1.63) {\small $-1$};
\node at (0.66,-5.03) {\small $+1$};
\draw[dashed,thick] (1.5,0.45)--(1.5,-8.7); \node[anchor=south] at (1.5,0.4) {\small $t$};
\draw[<->] (2,0.7)--(16,0.7) node[midway,above] {\small detected by the test of round $t$ (about $H^2$ phases)};
\node[anchor=east] at (-0.2,-2.13) {\small short events};
\node[anchor=east] at (-0.2,-6.53) {\small long events};
\foreach \q in {1,...,5}{\node[anchor=north] at (4*\q-2,-8.7) {\small period $\q$};}
\end{tikzpicture}
\caption{The construction for the cube with $H=4$ at a single scale, where every bar shows when an event occurs.
In every period of $H$ phases, four short events and one long event start at the same time.
The test of round $t$ uses the two events with a thick border, which look the same until the current phase is over.
It has weight $-1$ on the short event and weight $+1$ on the long event, so it detects all outcomes from the next phase until the long event ends.
At most $2H$ events occur at any time, and therefore all bars fit into $2H$ rows.}
\label{fig:pulses}
\end{figure}

The first construction does not make full use of the test.
A positive weight detects an event that starts to occur, and a negative weight could detect an event that stops occurring.
However, the forecaster knows when every event will end, so only the positive part of the test detects something.
We therefore hide from the forecaster how long an event will last, as illustrated in Figure~\ref{fig:pulses}.

At every scale, we divide time into periods, and every period into $H$ phases, which take the role of the blocks.
At the beginning of a period, $H+1$ events start to occur, and after each of the $H$ phases, one of these events ends.
The remaining event is much longer: it lasts for $H$ periods, or $H^2$ phases.
We assign these roles to the $H+1$ events uniformly at random.
During a phase, the forecaster cannot distinguish the long event from the event that will end after this phase, since they have looked exactly the same so far.
We therefore use a test with weight $+1$ on the long event and weight $-1$ on the event that is about to end, and as before, we average over the $R$ scales and divide by $2$.
This test is fresh, because exchanging the roles of the two events changes the sign of the test, but it does not affect anything that the forecaster has seen (Lemma~\ref{lem:hidden}).
It is also visible in the future: from the next phase on, the event with weight $-1$ does not occur anymore, whereas the long event continues until about $H^2$ phases have passed.

All $H$ phases of a period share the same long event, which is possible because the forecaster does not know that it is the long one.
At any time, only the events of the current period and the long events of the last $H-1$ periods occur.
\emph{Thus at most $2H$ events occur at the same time, but every test detects the outcomes of about $H^2$ phases.}
We can therefore make the phases of the next scale longer by a factor of $H^2$, so that $R$ scales cover $T=H^{2R}$ rounds.
As in the first construction, the test of round $t$ detects the outcome of a later round $s$ at one of the scales, and the contributions of the other scales are not negative, because the event with weight $+1$ lasts longer than the event with weight $-1$.

In Section~\ref{sec:cube-lower} we choose the events of every period at random from a larger set, so that we can use the same events again in later periods.
The scales, the copies and these sets only cost factors that are polynomial in $1/\eps$ and $\log d$, so in the regime of Theorem~\ref{thm:cube-main} we can take $H=d^{\,1-o(1)}$, and we obtain a lower bound of $H^{2R}=d^{\,(1-o(1))/\eps}$ rounds.

\paragraph{Upper bounds.}
We use a variant of the algorithm of \citet{fishelson2026harmonic}.
After every round $t$, the forecaster stores a prediction $u_t$, and in every later round $s$ it uses $u_t$ with probability about $\frac{1}{(s-t)\log T}$.\footnote{For the Euclidean ball, we normalize these probabilities so that they add up to one in every round after the first one. For the cube, we use the remaining probability for a default prediction, which only affects lower-order terms.}
Let $m_t$ be the sum of these probabilities over all $s>t$.
Then the contribution of $u_t$ to the calibration error is at most the norm of $\sum_{s>t}\frac{y_s}{(s-t)\log T}-m_tu_t$.
The forecaster does not know the outcomes after round $t$, so it uses the outcomes before round $t$ with the mirrored weights instead, and it chooses $u_t$ such that $m_tu_t=\sum_{s<t}\frac{y_s}{(t-s)\log T}$, up to a projection onto $Y$ that we discuss below.
The contribution of $u_t$ is then at most about
\begin{equation}
\label{eq:overview-hilbert}
\frac{1}{\log T}\,\Bignorm{\sum_{s\ne t}\frac{y_s}{s-t}} .
\end{equation}

The sum in \eqref{eq:overview-hilbert} is the discrete Hilbert transform of the sequence of outcomes, and both constants come from classical properties of this transform.
For the Euclidean ball, we use the slightly shifted weights $\frac{1}{s-t-1/2}$.
With these weights, the transform multiplies the $\ell_2$ norm of every sequence on the integers by exactly $\pi$, which is a version of Hilbert's inequality \citep{schur1911bemerkungen,hardy1934inequalities} that \citet{fishelson2026harmonic} already used.
Since the outcomes have norm at most $1$, the average error is at most about $\pi/\log T$, which is equal to $\eps$ for $T=e^{\pi/\eps}$.
For the cube, the norm in \eqref{eq:overview-hilbert} is a maximum over $d$ coordinates, and by convexity it suffices to consider binary outcomes.
In each coordinate, the transform of a binary sequence exceeds $\tau$ in absolute value in at most an $O(e^{-\tau})$ fraction of the rounds (Lemma~\ref{lem:level}), which is a discrete version of classical results on the real line \citep{boole1857comparison,stein1959extension}.
By a union bound over the coordinates, the average error is at most about $(\log d)/\log T$, which is equal to $\eps$ for $T=d^{1/\eps}$.

Two changes compared to \citet{fishelson2026harmonic} lead to the better constants.
First, they normalize the weights so that every stored prediction is an average of past outcomes.
In most rounds, the weights of the past outcomes in our $u_t$ add up to $1+O(1/\log T)$, so this can change $u_t$ by a term of order $1/\log T$, which is not negligible compared to the bound $\pi/\log T$ for the Euclidean ball.
We instead keep the weights above, and if $u_t$ lies outside of $Y$, we replace it by its Euclidean projection onto $Y$, which can only reduce the distance to the average of the future outcomes.
Second, for the cube they use a bound on the $\ell_q$ norm of the transform for $q\approx\log d$, which loses a constant factor compared to our bound on the fraction of rounds.

\paragraph{Why no algorithm is better.}
In high dimensions, this algorithm is even optimal for the Euclidean ball if we choose the best weights (Theorem~\ref{thm:algorithm-main}).
The reason is that finding the best weights and finding the best outcomes and tests are the two sides of the same zero-sum game.
To see this, we fix the number of rounds $T$ and consider the prediction that the algorithm stores just before round $t$, or the default prediction $0$ for $t=1$.
The algorithm uses this prediction with some probability $a_{st}$ in every round $s\ge t$.
As in \eqref{eq:overview-hilbert}, its contribution to the calibration error is at most the norm of $\sum_{s\ge t}a_{st}\,y_s-\sum_{s<t}b_{st}\,y_s$, where the weights $b_{st}$ of the past outcomes can be arbitrary numbers.
This norm is the largest inner product with a test $g_t$ of norm $1$.
The sum of these inner products over all $t$ is linear in the weights, and also in the numbers $\inner{g_t}{y_s}$, whose possible values form a convex set in high dimensions.
By the minimax theorem, the best weights therefore give the same guarantee as if the algorithm knew all outcomes and tests before choosing its weights.
In this case, it could make the sum arbitrarily negative with a suitable number $b_{st}$ unless $\inner{g_t}{y_s}=0$ for all $s<t$, and in every round $s$ it would use the prediction with the smallest inner product $\inner{g_t}{y_s}$.
Hence the best weights guarantee a calibration error of at most
\[
\Phi_T\;=\;\max\,\sum_{s=1}^{T}\,\min_{t\le s}\,\inner{g_t}{y_s} ,
\]
where the maximum is over all vectors of norm at most $1$ with $\inner{g_t}{y_s}=0$ for all $s<t$.

The vectors that attain this maximum also give a matching lower bound for all algorithms.
We write them in an orthonormal basis that begins with the Gram--Schmidt vectors of $y_1,\ldots,y_T$, and we multiply all of them by the same random matrix, which hardly changes their inner products in high dimensions.
Since $g_t$ is orthogonal to the outcomes before round $t$, its image depends on other columns of this matrix than the images of these outcomes, so the new tests are fresh.
The test of every round $t\le s$ detects the outcome of round $s$ with $\lambda_s=\min_{t\le s}\inner{g_t}{y_s}$, which now depends on $s$.
We test every prediction $v$ with the test from the first round $t$ in which $v$ is used and $\inner{g_t}{v}$ is small.
Since the tests are hidden and the dimension is high, all earlier uses are negligible, and the expected calibration error of every forecaster is at least $\sum_s\lambda_s=\Phi_T$ up to a small error.

This also explains the bound $\Theta(e^{\pi/\eps})$ in Theorem~\ref{thm:ball-main}.
With the weights $\alpha_k$ at a single scale, where every round has its own coordinate, we have $\Phi_T\ge\frac{\pi T}{\log T+O(1)}$.
A random matrix with $O(1/\eps^5)$ rows preserves the inner products up to an error of $\eps^2$, and this error only changes the number of rounds by a constant factor.

\paragraph{Why sampling costs a factor of $1/\eps^3$.}
For sampled predictions, we follow \citet{fishelson2026harmonic} and repeat every distribution of the algorithm in a block of $S$ consecutive rounds.
The random errors of different rounds mostly cancel, and an average error of order $1/\sqrt S$ remains.
If we increase the number of blocks by a constant factor, the average error of the algorithm itself decreases from $\eps$ to $\eps-\Theta(\eps^2)$.
If we simply added the two errors, we would thus need blocks of length $\Theta(1/\eps^4)$.
For the Euclidean norm, however, we show that the two errors are almost orthogonal, so we can add their squares instead.
Since the square of the algorithm's error decreases by $\Theta(\eps^3)$, blocks of length $\Theta(1/\eps^3)$ are sufficient.
An adaptive adversary could try to prevent this by choosing outcomes in the direction of the past random errors.
However, every outcome counts for many predictions at the same time, and most of their random errors cancel in the corresponding weighted average.

For the lower bound, the adversary plays the outcomes with the weights $\alpha_k$ at a single scale, but it repeats every outcome in a block of up to $\Theta(1/\eps^3)$ rounds.
If it did nothing else, the forecaster would know the outcome of a block after the first round, and it could avoid almost any error by predicting this outcome in the rest of the block.
The adversary prevents this in two ways.

First, it observes the predictions, and it ends a block early as soon as a new prediction, which was not used in any earlier block, has been used $\Theta(1/\eps^2)$ times.
To explain this number, suppose that a prediction is used $h$ times in its first block and $q\ge h$ times in later blocks.
Its test only detects the outcomes of the later blocks, because the forecaster may already know the outcome of the first one.
This reduces our lower bound on the square of its error by $O(\eps^2hq)$.
On the other hand, the later outcomes contain random vectors that were unknown when the prediction was first used.
In the critical case, where $q=O(1/\eps^3)$ and most of the later blocks are far from the first one, these vectors contribute $\Omega(q)$ to the square of its error.
Hence the first $h$ uses do not help the forecaster if $h$ is at most a small multiple of $1/\eps^2$.

Second, the adversary adds a small vector to every outcome.
This vector has a similar form as the outcomes, but it begins again in every block, and it has its own clock: $k$ uses of a new prediction advance the clock by $k^2$ steps, whereas a use of an old prediction only advances it by one step.
It causes an additional error for every prediction that is mainly used in a single block.
It also causes an additional error in every block that ends early.
In such a block, every use of a new prediction contributes at least an amount that is roughly proportional to the number of steps by which this use advances the clock, so the order in which the forecaster uses its predictions does not matter.

If there are fewer than $e^{\pi/\eps-O(1)}$ blocks, then the tests already show that the average error is larger than $\eps$.
If there are more blocks but at most a small multiple of $\eps^{-3}e^{\pi/\eps}$ rounds, then most blocks end early, and their additional error makes up for the weaker bound from the tests.

\subsection{Related Work}
\label{sec:related}

\paragraph{Online calibration.}
\citet{foster1998asymptotic} proved the existence of calibrated forecasters against adversarial outcomes.
Other proofs are based on Blackwell's approachability theorem \citep{foster1999proof} and on the minimax theorem \citep{fudenberg1999easier,hart2022calibrated}.
For a single binary event, \citet{qiao2021stronger} proved the first lower bound above $\sqrt T$, and \citet{dagan2025breaking} improved both this lower bound and the classical upper bound of $O(T^{2/3})$.
Very recently, \citet{noarov2026optimal} and \citet{zou2026exponent} characterized the optimal exponent of $T$ in terms of a combinatorial game.
The exact value of the exponent is still unknown, and several papers prove explicit bounds \citep{dai2026explicit,chen2026narrowing,jiang2026online}.
For multi-class prediction with a fixed number $d$ of classes, \citet{mannor2010geometric} and \citet{perchet2014approachability} achieved an average error of $T^{-1/(d+1)}$ up to logarithmic factors.
Our work concerns the opposite regime, where $d$ is large.

\paragraph{High-dimensional calibration.}
\citet{abernethy2011does} asked whether calibration can be achieved efficiently when there are more than two possible outcomes.
\citet{hazan2012weak} proved a computational lower bound for a weaker notion of calibration, and they posed the question of how many rounds are necessary without computational considerations.
\citet{peng2025high} gave the first algorithm for the simplex for which the number of rounds is polynomial in $d$ for every fixed $\eps$, namely $d^{\tilde O(1/\eps^2)}$.
\citet{fishelson2025high} recovered this bound and proved that $\exp(\tilde O(1/\eps^2))$ rounds suffice for the Euclidean ball, but their guarantee for the cube is still exponential in $d$.
\citet{fishelson2026harmonic} improved the dependence on $\eps$ in the exponent to $1/\eps$, and they obtained the first guarantee for the cube that is polynomial in $d$ for every fixed $\eps$.
They also show that their weights are optimal for the analysis of their algorithm up to a constant factor, whereas our lower bounds apply to all forecasters.

The first lower bounds in high dimensions are due to \citet{peng2025high} and \citet{fishelson2025high}.
For the simplex, they are $d^{\tilde\Omega(\log(1/\eps))}$ and $\exp(\Omega(\min\{d^{1/14},\eps^{-1/6}\}))$, respectively, and for the Euclidean ball, \citet{fishelson2025high} obtained $\exp(\Omega(\min\{d^{1/14},\eps^{-1/7}\}))$.
\citet{zou2026ordered} then determined the optimal constant in the exponent for the simplex.
This proof uses randomly labeled trees, like the lower bound of \citet{peng2025high}, and its central idea is to choose a new test for every round and to compare every test with all later outcomes.
In Section~\ref{sec:fresh} we extend this approach to general norms, which leads to lower bounds of the optimal order for the ball and the cube.
To obtain the optimal constants, we introduce new constructions in Sections~\ref{sec:ball-lower} and~\ref{sec:cube-lower}.

\paragraph{Swap regret.}
Tree-based algorithms and lower bounds appeared earlier in the study of swap regret with many actions \citep{dagan2024external,peng2024fast,daskalakis2024lower}, where the optimal rate is now known up to constant factors \citep{zou2026swap}.
As we discussed in Section~\ref{sec:contributions}, calibrated forecasts of the payoffs of $d$ actions lead to small swap regret, so lower bounds for swap regret imply lower bounds for the cube.
For a fixed $\eps$, the best bound that one can obtain in this way is $(\log d)^{\Theta(1/\eps)}$, because small swap regret can be achieved in $(\log d)^{O(1/\eps)}$ rounds \citep{dagan2024external,peng2024fast}.
\citet{fishelson2025high} use a connection between calibration and full swap regret \citep{fishelson2025full} to prove their lower bounds.
We work directly with the calibration error, which is important for obtaining sharp constants.

\paragraph{Matrix factorizations.}
The weights that we use for the Euclidean ball also appear in a classical factorization of the lower triangular all-ones matrix \citep{bennett1977schur}.
Such factorizations have important applications in differential privacy \citep{fichtenberger2023constant,henzinger2023almost,dvijotham2024efficient}.
However, a factorization of this matrix does not hide the tests from the forecaster, and it needs at least $T$ dimensions.
We therefore use a randomized relaxation, which only needs about $\log^2T$ dimensions, and we discuss this connection in Section~\ref{sec:ball-lower}.
In concurrent work, \citet{henzinger2026tight} determined the smallest possible norm of such a factorization up to $o(1)$.
The same formula appears in our proof of Theorem~\ref{thm:ball-constant}.

\paragraph{Weaker notions of calibration.}
Many weaker or more robust notions of calibration have been studied.
One line of work considers error measures that are continuous in the predictions \citep{foster2018smooth,blasiok2023unifying,hartline2025smooth}.
For example, the distance from calibration is such a measure, and a forecaster can keep it at $O(\sqrt T)$ for a single binary event \citep{qiao2024distance,arunachaleswaran2025elementary}.
Another line of work asks for guarantees that suffice for downstream decision makers \citep{kleinberg2023ucalibration,hu2024predict,bairaktari2026testable}, and such guarantees have also been studied for multi-class and high-dimensional outcomes \citep{roth2024forecasting,luo2024optimal,noarov2025high,lu2025sample,rivkin2026improved}.
In the batch setting, decision calibration \citep{zhao2021calibrating} and projected smooth calibration \citep{gopalan2024computationally} avoid an exponential dependence on the number of classes.
\citet{tang2026dimension} show that decision calibration for decision makers with a smooth response only requires a number of samples that does not depend on the dimension.
Our lower bounds apply to the calibration error \eqref{eq:cal}, and they do not apply to these weaker notions.

\paragraph{Organization.}
We define both versions of the problem in Section~\ref{sec:prelim}.
In Section~\ref{sec:upper} we improve the constants in the upper bounds of \citet{fishelson2026harmonic}.
Section~\ref{sec:fresh} contains lower bounds of the optimal order for all $\ell_p$ balls, and Sections~\ref{sec:ball-lower} and~\ref{sec:cube-lower} contain the sharp lower bounds for the ball and the cube.
In Section~\ref{sec:optimal-algorithm} we show that our algorithm with the best weights is optimal for the ball in high dimensions.
We study sampled predictions in Section~\ref{sec:sampling}, and we conclude with a discussion in Section~\ref{sec:discussion}.
The appendix contains the remaining proofs and a description of the formal verification.
\section{Preliminaries}
\label{sec:prelim}

In this section, we define the two versions of the calibration problem, and we show that our lower bounds for announced distributions carry over to sampled predictions.
At the end of the section, we introduce the random tests that we use in our lower bounds.

\paragraph{Notation.}
We use $\log$ to denote the natural logarithm and $\ind{\cdot}$ to denote the indicator of an event, and we write $[m]=\{1,\ldots,m\}$ for a positive integer $m$.
Let $\norm\cdot$ be a norm on $\R^d$.
Its dual norm is defined as $\norm g_*=\max_{\norm x\le1}\inner gx$, so that $\inner gx\le\norm g_*\norm x$ for any $g,x\in\R^d$.
For $1\le p\le\infty$, the dual norm of $\norm\cdot_p$ is $\norm\cdot_q$, where $\frac1p+\frac1q=1$.
We write $\ball p=\{x\in\R^d:\norm x_p\le1\}$ for the unit ball and let $\pstar=\max\{p,q\}$.
Throughout the paper, the calibration error is measured in $\norm\cdot_p$ whenever the outcomes are in $\ball p$, and in $\norm\cdot_\infty$ whenever the outcomes are in the cube $[0,1]^d$.

\paragraph{Announced distributions.}
Let $Y\subseteq\R^d$ be a nonempty compact convex set.
We consider a game between a forecaster and an adversary that lasts for $T$ rounds.
In each round $t=1,\ldots,T$,
\begin{enumerate}[nosep]
\item the forecaster announces a distribution $\mu_t$ with finite support contained in $Y$;
\item the adversary chooses an outcome $y_t\in Y$, which is then revealed to the forecaster.
\end{enumerate}
The forecaster knows $T$ and may use private randomness.
An \emph{adaptive} adversary chooses $y_t$ based on $\mu_1,\ldots,\mu_t$ and $y_1,\ldots,y_{t-1}$, whereas an \emph{oblivious} adversary chooses the entire sequence $(y_1,\ldots,y_T)$, possibly at random, before the first round.

We use $\mu_t(v)$ to denote the probability of the prediction $v$ under $\mu_t$.
The \emph{calibration error} after $T$ rounds is defined as
\[
\Cal_T\;=\;\sum_{v\in Y}\Bignorm{\sum_{t=1}^{T}\mu_t(v)\,(y_t-v)} ,
\tag{\ref{eq:cal}}
\]
and we refer to $\Cal_T/T$ as the \emph{average calibration error}.
If a prediction $v$ has total weight $W=\sum_{t=1}^{T}\mu_t(v)>0$, then the term of $v$ is equal to $W$ times the distance between $v$ and the weighted average $\frac1W\sum_{t=1}^{T}\mu_t(v)\,y_t$ of the outcomes.
The sum over $v$ has only finitely many nonzero terms, because every $\mu_t$ has finite support.

\paragraph{Sampled predictions.}
In the sampled game, the forecaster chooses a distribution $\mu_t$ in round $t$ and draws a prediction $v_t\sim\mu_t$ using independent private randomness.
The adversary chooses $y_t$ without seeing $v_t$, and then both $v_t$ and $y_t$ are revealed.
Thus an adaptive adversary may choose $y_t$ based on $\mu_1,\ldots,\mu_t$, $v_1,\ldots,v_{t-1}$ and $y_1,\ldots,y_{t-1}$.
The calibration error is computed from the realized predictions, that is,
\begin{equation}
\label{eq:scal}
\SCal_T\;=\;\sum_{v\in Y}\Bignorm{\sum_{t=1}^{T}\ind{v_t=v}\,(y_t-v)} .
\end{equation}

\begin{definition}[Minimax optimal number of rounds]
\label{def:rounds}
For $\eps>0$, we define $\Nr(Y,\eps)$ as the minimum $T\ge1$ for which there exists a forecaster in the game with announced distributions that guarantees $\E[\Cal_T]\le\eps T$ against every adaptive adversary.
We define $\Ns(Y,\eps)$ in the same way for the sampled game, with $\SCal_T$ in place of $\Cal_T$.
\end{definition}

\paragraph{Reduction to deterministic forecasters.}
Except for Theorem~\ref{thm:sampled-ball}, we prove all our lower bounds using a random oblivious adversary.
The following lemma shows that it suffices to consider deterministic forecasters with announced distributions, for which $\mu_t$ is a function of $y_1,\ldots,y_{t-1}$.
In particular, every lower bound that we prove for announced distributions automatically holds for sampled predictions.

\begin{lemma}
\label{lem:easiest}
Let $(y_1,\ldots,y_T)$ be a random sequence in $Y$ that takes finitely many values, and assume that $\E[\Cal_T]\ge\theta$ for every deterministic forecaster in the game with announced distributions.
Then every forecaster has expected calibration error at least $\theta$ against the oblivious adversary that plays this sequence, both in the game with announced distributions and in the sampled game.
The same statement holds with strict inequalities.
\end{lemma}

\begin{proof}
Once its private randomness is fixed, a randomized forecaster in the game with announced distributions becomes a deterministic forecaster.
Since the private randomness is independent of the outcomes, the claim for this game follows by averaging over it.
This also works for strict inequalities, because a random variable that is always larger than $\theta$ has an expectation larger than $\theta$.
In the sampled game, we also fix all the private randomness in advance, including the randomness used for the draws.
Then every prediction $v_t$ is a function of $y_1,\ldots,y_{t-1}$, and $\SCal_T$ is equal to the calibration error \eqref{eq:cal} of the deterministic forecaster that announces the point mass at $v_t$.
\end{proof}

Suppose that for every $T\le T_0$ there is a random sequence as in Lemma~\ref{lem:easiest} with $\E[\Cal_T]>\eps T$ for every deterministic forecaster.
Then $\Nr(Y,\eps)>T_0$ and $\Ns(Y,\eps)>T_0$, and this remains true if we only require the guarantee of the forecaster against oblivious adversaries.
In contrast, our upper bounds hold against adaptive adversaries.

\paragraph{Tests.}
In our lower bounds (Sections~\ref{sec:fresh} to~\ref{sec:optimal-algorithm}), we construct a random sequence $(y_1,\ldots,y_T)$ of outcomes together with random vectors $g_1,\ldots,g_T$ on the same probability space.
All these random variables take finitely many values.
We refer to $g_t$ as the \emph{test} of round $t$, and we say that $g_t$ \emph{detects} the outcome $y_s$ if $\inner{g_t}{y_s}$ is at least a fixed positive number.
The tests are only used in the analysis, and they are never shown to the forecaster.
We fix a deterministic forecaster, so that $y_1,\ldots,y_{t-1}$ determine the distributions $\mu_1,\ldots,\mu_t$.
By ``conditioned on the past before round $t$'' we mean conditioned on $y_1,\ldots,y_{t-1}$.
\section{Upper Bounds by Replaying the Past}
\label{sec:upper}

In this section, we prove the upper bounds in Theorems~\ref{thm:cube-main} and~\ref{thm:ball-main}.
\citet{fishelson2026harmonic} already proved upper bounds with exponents of the optimal order, and we modify their algorithm to obtain the optimal constants.
After every round, the algorithm combines the past outcomes into a new prediction, which it uses in later rounds.

\subsection{The Algorithm}
\label{sec:replay}

As in the algorithms of \citet[Section 2]{fishelson2026harmonic}, the forecaster stores one prediction $u_t$ after every round $t$.
In every later round $s$ it puts the mass $A_{st}\ge0$ on $u_t$, where these numbers are chosen before the first round.
Apart from a projection to $Y$, the prediction $u_t$ is a weighted sum of the outcomes up to round $t$.
We write the weights of these outcomes as $-A_{st}$ for $s\le t$, up to a common factor.
With this convention, the error of $u_t$ will be a single sum over all rounds, as in \eqref{eq:overview-hilbert}.
Thus column $t$ of the matrix $A=(A_{st})_{s,t\in[T]}$ describes the prediction $u_t$: the entries with $s\le t$ determine the prediction itself, and the entries with $s>t$ say how often it is used later.
We can choose any real matrix $A$ that satisfies
\begin{equation}
\label{eq:weights}
A_{st}\ge0\ \text{ for all } s>t\qquad\text{and}\qquad \sum_{t<s}A_{st}\le1\ \text{ for all } s .
\end{equation}
The numbers $A_{st}$ with $s\le t$ will be negative or zero for both sets in this section, but we do not need this condition in the analysis.

Let $m_t=\sum_{s>t}A_{st}$ be the total mass that $u_t$ will receive, which is known in advance.
If $m_t=0$, for example in the last round, then $u_t$ is never used.
Otherwise, the ideal choice for $u_t$ would be the average $\bar y_t=\frac1{m_t}\sum_{s>t}A_{st}\,y_s$ of the outcomes that will be compared with $u_t$.
This average depends on the future, so the algorithm uses the vector
\begin{equation}
\label{eq:stored}
x_t=-\frac1{m_t}\sum_{s\le t}A_{st}\,y_s
\end{equation}
instead, which is available after round $t$.
We have $m_t(\bar y_t-x_t)=\sum_{s=1}^{T}A_{st}\,y_s$, and for the weights that we use below, the two vectors are close to each other if the outcomes before and after round $t$ look similar.
However, $x_t$ may lie outside of $Y$, because the weights of the outcomes in \eqref{eq:stored} may be negative, and they do not have to add up to $1$.
We therefore project $x_t$ to $Y$.
For this purpose we need a map $\Proj:\R^d\to Y$ that does not increase distances to points of $Y$, that is,
\begin{equation}
\label{eq:proj}
\norm{\Proj(x)-y}\le\norm{x-y}\qquad\text{for all } x\in\R^d \text{ and } y\in Y .
\end{equation}
When $\norm\cdot$ is the Euclidean norm, the nearest-point projection has this property for any nonempty closed convex set $Y$.
When $Y$ is the cube and $\norm\cdot$ is the $\ell_\infty$ norm, we can clip every coordinate to $[0,1]$.
Since $\bar y_t\in Y$, the projection can only bring $x_t$ closer to $\bar y_t$.
This step does not appear in the algorithms of \citet{fishelson2026harmonic}, where $x_t$ is normalized to be an average of past outcomes.
Moreover, their main algorithm does not need to know the number of rounds $T$.
Our algorithm uses $T$ to compute the masses $m_t$, but we remove this assumption in Section~\ref{sec:unknown}.
Apart from the projection, the algorithm only computes one weighted sum of past outcomes in every round, which takes time $O(dT)$.

\begin{algorithm}[t]
\caption{Replay with projection}
\label{alg:replay}
\begin{algorithmic}[1]
\Require number of rounds $T$, weights $A$ satisfying \eqref{eq:weights}, map $\Proj$ satisfying \eqref{eq:proj}, default prediction $u_0\in Y$
\For{$s=1,\ldots,T$}
\State Announce $\mu_s$, which puts mass $A_{st}$ on $u_t$ for every $t\in[s-1]$, and the remaining mass on $u_0$.
\State Observe $y_s$.
\State If $m_s>0$, store $u_s=\Proj(x_s)$ with $x_s$ from \eqref{eq:stored}; otherwise store $u_s=u_0$.
\EndFor
\end{algorithmic}
\end{algorithm}

\begin{lemma}[Replay]
\label{lem:replay}
For any sequence of outcomes, the calibration error of Algorithm~\ref{alg:replay} satisfies
\[
\Cal_T\;\le\;\sum_{t=1}^{T}\Bignorm{\sum_{s=1}^{T}A_{st}\,y_s}\;+\;\Bignorm{\sum_{s=1}^{T}\Bigl(1-\sum_{t<s}A_{st}\Bigr)(y_s-u_0)}.
\]
\end{lemma}

\begin{proof}
We bound the error separately for the default prediction and for each stored prediction $u_t$, even if some of these predictions coincide.
By the triangle inequality, this can only increase the calibration error.
The contribution of the default prediction is the last term.
For a stored prediction $u_t$ with $m_t>0$, property \eqref{eq:proj} implies that
\[
\Bignorm{\sum_{s>t}A_{st}(y_s-u_t)}=m_t\norm{\bar y_t-u_t}\le m_t\norm{\bar y_t-x_t}=\Bignorm{\sum_{s=1}^{T}A_{st}\,y_s}.
\]
If $m_t=0$, then $u_t$ receives no mass and contributes nothing.
\end{proof}

\citet[Theorem 2.1]{fishelson2026harmonic} prove a similar bound for their algorithms, with an additional factor of $3$.
It remains to choose the weights.
For both sets they are close to $\frac1{s-t}$, up to the normalization, so the sums $\sum_{s}A_{st}\,y_s$ in Lemma~\ref{lem:replay} are a version of the discrete Hilbert transform of the outcomes.

\subsection{The Euclidean Ball}
\label{sec:ball-upper}

When the outcomes are in the Euclidean ball, we use the weights of \citet{fishelson2026harmonic} with a different normalization.
For any integer $k$ let
\begin{equation}
\label{eq:half-weights}
\kappa_k=\frac{1}{k-\frac12},\qquad H_m=\sum_{k=1}^{m}\kappa_k .
\end{equation}
Note that $\kappa_k$ is positive for $k\ge1$ and negative for $k\le0$.
We use Algorithm~\ref{alg:replay} with
\begin{equation}
\label{eq:ball-weights}
A_{st}=\frac{\kappa_{s-t}}{H_{s-1}}\quad\text{for } s\ge2,\qquad A_{1t}=0 ,
\end{equation}
with the default prediction $u_0=0$, and with the nearest-point projection onto $\ball2$.
In every round $s\ge2$, the total mass on the stored predictions is exactly $1$, so the default prediction is only used in the first round.

These weights are convenient because the function $x\mapsto i\pi e^{ix/2}$ on $(0,2\pi)$ has the Fourier coefficients
\begin{equation}
\label{eq:phase}
\frac1{2\pi}\int_0^{2\pi}i\pi e^{ix/2}\,e^{-ikx}\,dx\;=\;\frac1{k-\frac12}\;=\;\kappa_k .
\end{equation}
Since this function has absolute value $\pi$ everywhere, the convolution with $\kappa$ multiplies the $\ell_2$ norm of any sequence by exactly $\pi$.

\begin{lemma}
\label{lem:hilbert}
For any vectors $z_1,\ldots,z_T$ in a Euclidean space, $\displaystyle\sum_{t\in\Z}\Bignorm{\sum_{s=1}^{T}\kappa_{s-t}\,z_s}_2^2=\pi^2\sum_{s=1}^{T}\norm{z_s}_2^2$.
\end{lemma}

\begin{proof}
Let $Z(x)=\sum_{s=1}^{T}z_se^{-isx}$.
By \eqref{eq:phase}, the Fourier coefficient of the function $i\pi e^{ix/2}Z(x)$ at $-t$ is $\sum_{s=1}^{T}\kappa_{s-t}z_s$.
We apply Parseval's identity to this function and to $Z$, and get
\[
\sum_{t\in\Z}\Bignorm{\sum_{s=1}^{T}\kappa_{s-t}\,z_s}_2^2
\;=\;\frac1{2\pi}\int_0^{2\pi}\bigl\lVert i\pi e^{ix/2}Z(x)\bigr\rVert_2^2\,dx
\;=\;\frac{\pi^2}{2\pi}\int_0^{2\pi}\norm{Z(x)}_2^2\,dx
\;=\;\pi^2\sum_{s=1}^{T}\norm{z_s}_2^2 .\qedhere
\]
\end{proof}

\begin{theorem}[Upper bound for the Euclidean ball]
\label{thm:ball-upper}
For any $T\ge2$ and every sequence of outcomes in $\ball2$, Algorithm~\ref{alg:replay} with the weights \eqref{eq:ball-weights} satisfies
\begin{equation}
\label{eq:ball-bound}
\Cal_T\;\le\;1+\pi\sqrt T\,\Bigl(\sum_{j=1}^{T-1}\frac1{H_j^2}\Bigr)^{1/2}\;=\;\bigl(\pi+o(1)\bigr)\frac{T}{\log T} .
\end{equation}
Moreover, we have $\Cal_T\le\frac{\pi T}{\log(T+1)}$ for all $T\ge23$.
Consequently, $\Nr(\ball2,\eps)\le e^{\pi/\eps}$ for all $d\ge1$ and $\eps\in(0,1]$.
\end{theorem}

\begin{proof}
We apply Lemma~\ref{lem:replay}.
The default prediction contributes $\norm{y_1}_2\le1$.
Let $z_1=0$ and $z_s=y_s/H_{s-1}$ for $s\ge2$, so that $\sum_sA_{st}y_s=\sum_s\kappa_{s-t}z_s$.
By the Cauchy--Schwarz inequality and Lemma~\ref{lem:hilbert}, the stored predictions contribute at most
\[
\sum_{t=1}^{T}\Bignorm{\sum_{s=1}^{T}\kappa_{s-t}\,z_s}_2
\;\le\;\sqrt T\,\Bigl(\sum_{t=1}^{T}\Bignorm{\sum_{s=1}^{T}\kappa_{s-t}\,z_s}_2^2\Bigr)^{1/2}
\;\le\;\pi\sqrt T\,\Bigl(\sum_{s=2}^{T}\frac{1}{H_{s-1}^2}\Bigr)^{1/2}.
\]
This proves the inequality in \eqref{eq:ball-bound}.
Since $H_j=\log j+O(1)$, the average of $H_j^{-2}$ over $j<T$ is $(1+o(1))/\log^2T$, which gives the asymptotic form of the bound.
The bound for all $T\ge23$ follows from \eqref{eq:ball-bound} by an elementary calculation, which we defer to Appendix~\ref{sec:finite}.

For the last claim, let $T=\floor{e^{\pi/\eps}}$.
Since $\eps\le1$, we have $T\ge\floor{e^\pi}=23$.
The average error is thus at most $\frac{\pi}{\log(T+1)}<\eps$.
\end{proof}

\citet[Lemma 3.2]{fishelson2026harmonic} already proved that the convolution with these weights has norm at most $\pi$ on $\ell_2$, and their analysis gives the bound $\Nr(\ball2,\eps)\le e^{9\pi/\eps}$.
The additional factor of $9$ comes from the steps that deal with the normalization of the weights, since they store averages of the past outcomes whose weights add up to $1$.
With the projection and the normalization in \eqref{eq:ball-weights}, we do not lose this factor.
We will see in Section~\ref{sec:ball-lower} that the resulting constant $\pi$ is optimal.

The proof only uses that the outcomes have norm at most $1$ and that there is a nearest-point projection.
Therefore, the same bounds hold for any nonempty closed convex subset of a Euclidean unit ball that contains the origin.

\subsection{The Cube}
\label{sec:cube-upper}

For the cube, we have to control the maximum of $d$ different sequences, and it is not enough to know their $\ell_2$ norms.
\citet{fishelson2026harmonic} use bounds on the $\ell_q$ norms of the transform for $q\approx\log d$, which give the optimal order of the exponent, but not the optimal constant.
Instead, we show that the transform of a binary sequence is large only in a small fraction of the rounds.
We use slightly different weights, for which there is a simple formula for the transform of any binary sequence.
For any integer $k$ let
\begin{equation}
\label{eq:w}
\tilde\kappa_k\;=\;\log\left|\frac{k+\frac12}{k-\frac12}\right| .
\end{equation}
Note that $\tilde\kappa_0=0$ and $\tilde\kappa_{-k}=-\tilde\kappa_k$, and that $\tilde\kappa_k=\int_{k-1/2}^{k+1/2}\frac{dx}x$ is close to $\frac1k$ for $k\ge1$.
The sum of these weights over consecutive integers telescopes.
In particular, we have
\begin{equation}
\label{eq:telescope}
\sum_{k=1}^{m}\tilde\kappa_k\;=\;\log(2m+1)\qquad\text{for all } m\ge0 .
\end{equation}

Let $D$ be a finite nonempty set of integers, for example the set of all rounds in which a certain event occurs.
We divide $D$ into maximal blocks of consecutive integers, and we describe these blocks by their endpoints $a_1<b_1<a_2<b_2<\cdots<a_m<b_m$ in $\Z+\frac12$, so that $D$ consists of all integers in $(a_1,b_1)\cup\cdots\cup(a_m,b_m)$.
For any integer $t$, the sum of $\tilde\kappa_{s-t}$ over all integers $s\in(a_i,b_i)$ telescopes to $\log\bigl|\frac{b_i-t}{a_i-t}\bigr|$, and hence
\begin{equation}
\label{eq:cell}
\sum_{s\in D}\tilde\kappa_{s-t}\;=\;\log|f(t)|\qquad\text{for}\qquad f(x)=\prod_{i=1}^{m}\frac{b_i-x}{a_i-x} .
\end{equation}
This formula allows us to count the rounds in which the transform is large.

\begin{lemma}
\label{lem:level}
Let $D$ be a finite set of integers, and let $\tau>0$.
Then there are at most $\frac{8|D|}{e^\tau-1}$ integers $t$ with $\bigl|\sum_{s\in D}\tilde\kappa_{s-t}\bigr|\ge\tau$.
\end{lemma}

\begin{proof}
We can assume that $D$ is not empty.
Let $z=e^\tau>1$.
By \eqref{eq:cell}, the absolute value of the sum is at least $\tau$ if and only if $|f(t)|\ge z$ or $|f(t)|\le\frac1z$.
Since $\tilde\kappa_{-k}=-\tilde\kappa_k$, the sum for the set $-D$ at the integer $-t$ is the negative of the sum for $D$ at $t$.
Replacing $D$ by $-D$ thus exchanges the two cases, so it suffices to show that there are at most $\frac{4|D|}{z-1}$ integers $t$ with $|f(t)|\ge z$.
We show that the set of all real numbers $x$ with $|f(x)|\ge z$ consists of $2m$ intervals, whose total length we can read off from the coefficients of two polynomials, and then we count the integers in these intervals.

We first solve the equation $f(x)=z$, which is equivalent to $\prod_i(b_i-x)=z\prod_i(a_i-x)$.
This is a polynomial equation of degree $m$.
On each of the $m$ intervals $(-\infty,a_1),(b_1,a_2),\ldots,(b_{m-1},a_m)$, the function $f$ is positive and continuous, it tends to $1$ or to $0$ at the left end, and it tends to $\infty$ at the right end.
Hence each of these $m$ intervals contains a solution $x_i<a_i$, and there are no other solutions, because the degree is $m$.
On the intervals $(a_i,b_i)$ the function $f$ is negative, and on $(b_m,\infty)$ it is smaller than $z$, because it starts at $0$ and does not take the value $z$.
It follows that $\{f\ge z\}=\bigcup_i[x_i,a_i)$.
To find the total length of these intervals, we compare the coefficients of $x^{m-1}$ on both sides of
\[
\prod_{i=1}^{m}(b_i-x)-z\prod_{i=1}^{m}(a_i-x)\;=\;(1-z)\prod_{i=1}^{m}(x_i-x) .
\]
This gives $\sum_ib_i-z\sum_ia_i=(1-z)\sum_ix_i$, and therefore
\[
\sum_{i=1}^{m}(a_i-x_i)=\frac{\sum_i(b_i-a_i)}{z-1}=\frac{|D|}{z-1} .
\]
Similarly, on each interval $(a_i,b_i)$ the function $f$ is continuous, tends to $-\infty$ at the left end and tends to $0$ at the right end, so the equation $f(x)=-z$ has exactly one solution $x_i'$ in each of these $m$ intervals.
The same calculation shows that the set $\{f\le-z\}=\bigcup_i(a_i,x_i']$ has total length $\frac{|D|}{z+1}$.

It remains to count the integers in these $2m$ intervals.
Each interval has an endpoint $a_i\in\Z+\frac12$, so if its length is $\ell$, then it contains no integer for $\ell<\frac12$ and at most $\ell+\frac12\le2\ell$ integers for $\ell\ge\frac12$.
Therefore, the number of integers $t$ with $|f(t)|\ge z$ is at most $\frac{2|D|}{z-1}+\frac{2|D|}{z+1}\le\frac{4|D|}{z-1}$.
\end{proof}

The idea of reading off the total length from the coefficients of a polynomial goes back to \citet{boole1857comparison}, and \citet{stein1959extension} proved an exact formula of this kind for the Hilbert transform on the real line.
\citet{zou2026ordered} already used Boole's idea for the weights $\frac1{k-1/2}$ in the analysis of an algorithm for the simplex.
For the cube, it is important that the bound in Lemma~\ref{lem:level} decreases exponentially with $\tau$, because we have to take a maximum over $d$ coordinates.

We can now analyze Algorithm~\ref{alg:replay} with the weights
\begin{equation}
\label{eq:cube-weights}
A_{st}=\frac{\tilde\kappa_{s-t}}{\log(2T)} ,
\end{equation}
with the default prediction $u_0=(\frac12,\ldots,\frac12)$, and with the map $\Proj$ that clips every coordinate to $[0,1]$.
By \eqref{eq:telescope}, the total mass on the stored predictions in round $s$ is $\frac{\log(2s-1)}{\log(2T)}\le1$.
In contrast to \eqref{eq:ball-weights}, the normalization is the same in all rounds, as in the algorithm of \citet{zou2026ordered} for the simplex, and this allows us to apply Lemma~\ref{lem:level} to every coordinate.
The price is that the default prediction is used more often, but its error is of lower order for large $d$.

\begin{theorem}[Upper bound for the cube]
\label{thm:cube-upper}
For any $T\ge1$, $d\ge1$ and every sequence of outcomes in $[0,1]^d$, Algorithm~\ref{alg:replay} with the weights \eqref{eq:cube-weights} satisfies
\[
\Cal_T\;\le\;\frac{\log(50d)}{\log(2T)}\;T .
\]
Consequently, $\Nr([0,1]^d,\eps)\le(50d)^{1/\eps}$ for all $d\ge1$ and $\eps\in(0,1]$.
\end{theorem}

\begin{proof}
We first consider the default prediction.
Since the logarithm is concave and $s-\frac12$ is the midpoint of $[s-1,s]$, we have $\log(2s-1)\ge\int_{s-1}^{s}\log(2x)\,dx$ for all $s\in[T]$, and therefore $\sum_{s=1}^{T}\log(2s-1)\ge\int_0^T\log(2x)\,dx=T\log(2T)-T$.
Hence the default prediction receives a total mass of
\begin{equation}
\label{eq:default-mass}
\sum_{s=1}^{T}\Bigl(1-\frac{\log(2s-1)}{\log(2T)}\Bigr)\;\le\;\frac{T}{\log(2T)} .
\end{equation}
Since every coordinate of $y_s-u_0$ is at most $\frac12$ in absolute value, the default prediction contributes at most $\frac{T}{2\log(2T)}$ to the bound in Lemma~\ref{lem:replay}.

The stored predictions contribute $\frac1{\log(2T)}\sum_{t}\norm{\sum_s\tilde\kappa_{s-t}y_s}_\infty$.
This is a convex function of the outcomes $(y_1,\ldots,y_T)\in([0,1]^d)^T$, so its maximum is attained at outcomes in $\{0,1\}^d$, and we can assume without loss of generality that all outcomes are binary.
For each $i\in[d]$, let $D_i\subseteq[T]$ be the set of all rounds $s$ in which the $i$-th coordinate of $y_s$ is $1$.
Then the $i$-th coordinate of $\sum_s\tilde\kappa_{s-t}y_s$ is $\sum_{s\in D_i}\tilde\kappa_{s-t}$.
By Lemma~\ref{lem:level} and a union bound over the $d$ coordinates, there are at most $\min\{T,\frac{8dT}{e^\tau-1}\}$ rounds $t\in[T]$ in which the norm of $\sum_s\tilde\kappa_{s-t}y_s$ is at least $\tau$.
We integrate over $\tau$ and use the first bound for $\tau\le\log(8d+1)$ to get
\begin{equation}
\label{eq:cube-stored}
\sum_{t=1}^{T}\Bignorm{\sum_{s=1}^{T}\tilde\kappa_{s-t}\,y_s}_\infty
\;\le\;T\Bigl(\log(8d+1)+8d\int_{\log(8d+1)}^{\infty}\frac{d\tau}{e^\tau-1}\Bigr)
\;\le\;T\bigl(\log(8d+1)+1\bigr) ,
\end{equation}
where the last step holds because the integral is equal to $\log\frac{8d+1}{8d}\le\frac1{8d}$.
Altogether, we have $\Cal_T\le\frac{T}{\log(2T)}\bigl(\log(9d)+\frac32\bigr)\le\frac{T}{\log(2T)}\log(50d)$.

To prove the second claim, let $X=\log(50d)/\eps$ and $T=\ceil{e^X/2}$.
Then $\log(2T)\ge X$, so $\Cal_T\le\eps T$.
Since $e^X\ge50$, we have $T\le\frac12e^X+1\le e^X=(50d)^{1/\eps}$.
\end{proof}

\subsection{Unknown Number of Rounds}
\label{sec:unknown}

If the number of rounds is not known in advance, we can restart the algorithm several times.
With the standard doubling trick, however, the last run may contain a constant fraction of all rounds, and our bounds do not apply if this run is not finished.
We therefore increase the length of the runs more slowly, and we obtain the same leading constants as before.

\begin{corollary}[Unknown number of rounds]
\label{cor:anytime}
For every $d\ge1$ there are forecasters for $\ball2$ and for $[0,1]^d$ that do not know $T$ and that satisfy
\[
\Cal_T\;\le\;\bigl(\pi+o(1)\bigr)\frac{T}{\log T}
\qquad\text{and}\qquad
\Cal_T\;\le\;\bigl(1+o(1)\bigr)\log(50d)\,\frac{T}{\log T} ,
\]
respectively, for all $T\ge2$ and every sequence of outcomes.
The $o(1)$ terms tend to zero as $T\to\infty$, and they do not depend on $d$.
\end{corollary}

\begin{proof}
For $k=1,2,\ldots$, the forecaster makes $k^2$ runs of Algorithm~\ref{alg:replay} with $2^k$ rounds each, and it starts from scratch in every run.
By the triangle inequality, its calibration error is at most the sum of the errors of all runs.
Suppose that round $T$ is in a run with $2^k$ rounds.
Then $T\ge(k-1)^2\,2^{k-1}$, because all runs with $2^{k-1}$ rounds are finished, and $T\le\sum_{j\le k}j^2\,2^j\le2k^2\,2^k$.
Thus $k$ is of order $\log T$, and this run has only $O(T/\log^2T)$ rounds.
Similarly, the runs with at most $T/\log^4T$ rounds have $O(T/\log^2T)$ rounds in total.
The errors of all these runs are of lower order, since the error of a run is at most twice the number of its rounds, even if the run is not finished.
Every other run is finished and has at least $T/\log^4T=T^{1-o(1)}$ rounds, so for the Euclidean ball its error is at most $\frac{\pi+o(1)}{\log T}$ times the number of its rounds by Theorem~\ref{thm:ball-upper}.
This proves the first bound, and the second bound follows in the same way from Theorem~\ref{thm:cube-upper}.
\end{proof}
\section{Lower Bounds from Fresh Tests}
\label{sec:fresh}

In this section, we prove the lower bound in Theorem~\ref{thm:lp-main}, which gives the optimal order of the exponent, but not the optimal constants.
We use a new random test for every round, which is hidden from the forecaster at first, but detects all later outcomes.
At the end of the section, we refine the argument and discuss its limits, to prepare the sharp bounds in Sections~\ref{sec:ball-lower} and~\ref{sec:cube-lower}.

\subsection{Averaging over All Tests}
\label{sec:all-tests}

We first ask what a single test tells us about the calibration error.
Let $y_1,\ldots,y_T\in Y$ be outcomes, and let $g_1,\ldots,g_T$ be tests with $\norm{g_t}_*\le1$ that satisfy
\begin{equation}
\label{eq:visible}
\inner{g_t}{y_s}\;\ge\;\lambda\,(\ind{s\ge t}-\delta)\qquad\text{for all } s,t\in[T],
\end{equation}
where $\lambda>0$ and $\delta\ge0$.
In other words, the test of round $t$ detects the outcomes of all rounds from $t$ on, up to a small error $\delta$, and its inner product with the earlier outcomes is never much smaller than zero.

Fix a prediction $v$, let $w_t=\mu_t(v)$ be the weight of $v$ in round $t$, and let $W=\sum_{t=1}^Tw_t$ be its total weight.
By the definition of the dual norm, every single test $g_t$ gives the lower bound
\begin{equation}
\label{eq:one-test}
\Bignorm{\sum_{s=1}^Tw_s(y_s-v)}
\;\ge\;\sum_{s=1}^Tw_s\inner{g_t}{y_s-v}
\;\ge\;\lambda\Bigl(\sum_{s=t}^{T}w_s-\delta W\Bigr)-W\inner{g_t}{v}
\end{equation}
on the error of $v$.
We say that the test $g_t$ is \emph{fresh} if $\E[g_t\mid y_1,\ldots,y_{t-1}]=0$.
In this case, $\inner{g_t}{v}$ has expectation zero at the time when the forecaster announces $\mu_t$.
However, this is not sufficient to control the last term, because $W$ also depends on the future, and the forecaster can use $v$ more often if $\inner{g_t}{v}$ turns out to be large.
The following lemma shows that this problem disappears if we average \eqref{eq:one-test} over all rounds in which $v$ is used.
This is equivalent to testing $v$ with the average of the tests, as we did in Section~\ref{sec:overview}.

\begin{lemma}[Fresh tests]
\label{lem:fresh}
Let $y_1,\ldots,y_T$ be random outcomes in $Y$, and let $g_1,\ldots,g_T$ be random vectors with $\norm{g_t}_*\le1$ that satisfy \eqref{eq:visible} for some $\lambda>0$ and $\delta\ge0$.
Suppose that $\E[g_t\mid y_1,\ldots,y_{t-1}]=0$ for all $t\in[T]$.
Then every deterministic forecaster has $\E[\Cal_T]>\lambda\bigl(\frac12-\delta\bigr)T$.
\end{lemma}

\begin{figure}[t]
\centering
\begin{tikzpicture}[x=0.62cm,y=0.62cm,>={Stealth[length=2mm]}]
\foreach \r in {0,...,5}{\foreach \c in {0,...,5}{
  \ifnum\c<\r \fill[gray!12] (\c,-\r) rectangle ++(1,-1);\else \fill[blue!28] (\c,-\r) rectangle ++(1,-1);\fi
  \draw[white,thick] (\c,-\r) rectangle ++(1,-1);}}
\node[anchor=south] at (3,0.75) {\small outcomes $y_s$, $s\in S$};
\draw[->] (0.6,0.5)--(5.4,0.5);
\node[anchor=south,rotate=90] at (-0.75,-3) {\small tests $g_t$, $t\in S$};
\draw[->] (-0.5,-0.6)--(-0.5,-5.4);
\node[anchor=south west] at (6.1,0.1) {\small fraction detected};
\foreach \r/\l in {0/1,1/{5/6},2/{4/6},3/{3/6},4/{2/6},5/{1/6}}{\node[anchor=west] at (6.3,-\r-0.5) {\small $\l$};}
\fill[blue!28] (10.2,-2.05) rectangle ++(0.6,0.5);
\node[anchor=west] at (11.0,-1.8) {\small $t\le s$: the pair contributes at least $\lambda$};
\fill[gray!12] (10.2,-3.25) rectangle ++(0.6,0.5);
\node[anchor=west] at (11.0,-3.0) {\small $t>s$: the test comes too late};
\end{tikzpicture}
\caption{The pairs $(t,s)$ of rounds in which a prediction $v$ is used, if $v$ is used in six rounds with weight $1$.
The test of round $t$ detects the outcome of round $s$ if $t\le s$.
Averaging over all tests loses a factor of about two, whereas the tests from the first uses of $v$ detect almost all outcomes.}
\label{fig:pairs}
\end{figure}
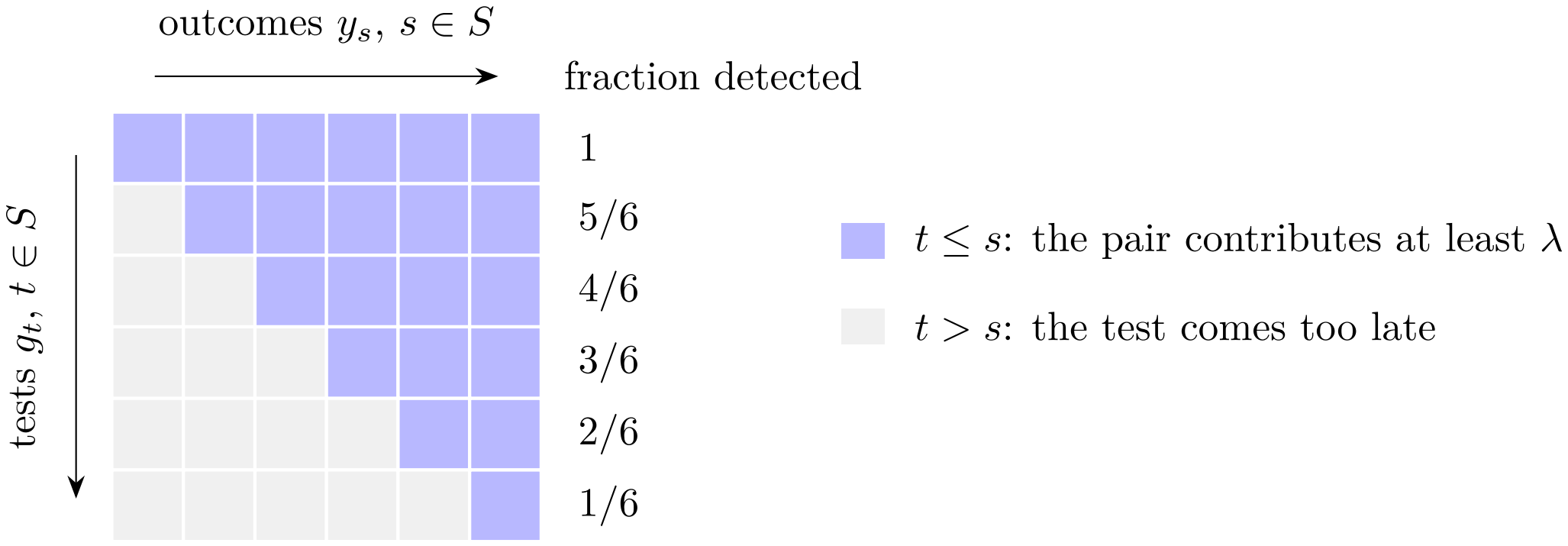

\begin{proof}
Fix a prediction $v$ with $W>0$.
We take the weighted average of \eqref{eq:one-test} over all rounds $t\in[T]$, where round $t$ has the weight $w_t/W$.
The sum of $w_tw_s$ over all pairs with $s\ge t$ is $\frac12\bigl(W^2+\sum_tw_t^2\bigr)>\frac12W^2$, so we get
\[
\Bignorm{\sum_{s=1}^Tw_s(y_s-v)}\;>\;\lambda\Bigl(\frac12-\delta\Bigr)W-\sum_{t=1}^Tw_t\inner{g_t}{v}.
\]
Summing over all predictions $v$ and using $\sum_v\mu_t(v)=1$, we obtain
\[
\Cal_T\;>\;\lambda\Bigl(\frac12-\delta\Bigr)T-\sum_{t=1}^T\sum_{v}\mu_t(v)\inner{g_t}{v}.
\]
Conditioned on the past before round $t$, the distribution $\mu_t$ is fixed and $g_t$ has expectation zero.
Therefore, the last sum has expectation zero, and the lemma follows by taking expectations.
\end{proof}

Figure~\ref{fig:pairs} illustrates the pairs in this proof.
The key point is that the total weight $W$ cancels in the last term of \eqref{eq:one-test}.
After averaging, this term is the sum of the contributions $w_t\inner{g_t}{v}$ of the individual rounds, and each of them can be analyzed at the time when $v$ is announced, no matter how the forecaster uses $v$ in the future.
For $s<t$, the inner product $\inner{g_t}{y_s}$ has expectation zero as well, but its weight $w_tw_s/W$ in the average still depends on the future.
This is why \eqref{eq:visible} also contains a condition for $s<t$.
The argument is due to \citet{zou2026ordered} in the case of the simplex.

\subsection{Random Labels at All Scales}
\label{sec:blocks}

We now construct outcomes and tests that satisfy the assumptions of Lemma~\ref{lem:fresh}.
Recall the first construction from Section~\ref{sec:overview}.
For every scale $j=0,1,\ldots,R-1$ we divide time into blocks of length $K^j$, so that every block of scale $j+1$ consists of $K$ consecutive blocks of scale $j$.
We assign an independent random label to every block, which is one of the $d$ events in the case of the cube.
At each scale, the outcome of round $s$ shows the labels of the last $K-1$ blocks before the block that contains $s$, and the test of round $t$ uses the label of the block that contains $t$, as illustrated in Figure~\ref{fig:blocks}.

This version is suitable for the cube, where an outcome can show many labels at no cost.
In other norms this increases the norm of the outcome, so it can be better if the test uses several labels as well.
In general, the outcome shows the last $K-1$ blocks with weights $b_0,b_1,\ldots,b_{K-2}$, starting from the most recent one, and the test uses the current block and the next $K-2$ blocks with weights $a_0,a_1,\ldots,a_{K-2}$.
If the block of $t$ is $m+1$ blocks before the block of $s$, then the blocks that appear in both vectors contribute $\sum_{k=0}^{m}a_kb_{m-k}$ to their inner product.
We therefore use weights in $[0,1]$ that satisfy
\begin{equation}
\label{eq:conv}
\sum_{k=0}^{m}a_k\,b_{m-k}=1\qquad\text{for all } m\in\{0,\ldots,K-2\} .
\end{equation}
In the first construction we have $a=(1,0,\ldots,0)$ and $b=(1,1,\ldots,1)$.
We can also exchange the roles of $a$ and $b$, so that the outcome shows a single label and the test uses $K-1$ labels at each scale.
In Section~\ref{sec:ball-lower} we use weights between these two extremes.

It remains to cover the case $s=t$.
The blocks that contain round $t$ are not over yet, so their labels are not visible in $y_t$.
We therefore define the test of round $t$ by the blocks that contain the time $t-1$, and the outcome of round $t$ by the blocks that contain the time $t$.

Finally, we have to assign coordinates to the labels.
A label takes one of $M$ possible values, and each value has its own coordinate.
We use separate coordinates for different scales.
This is not necessary for the cube, but it makes the norms easy to compute for all $\ell_p$ balls.
Two blocks of the same scale use the same $M$ coordinates only if their numbers agree modulo $K$.
Since every outcome and every test uses at most $K-1$ consecutive blocks of each scale, these blocks have different coordinates, but every coordinate can be used again later.

\begin{construction}[Labels at all scales]
\label{con:blocks}
Let $K\ge2$ and $R,M\ge1$ be integers with $RKM\le d$, let $T<K^R$, and let $a_0,\ldots,a_{K-2}$ and $b_0,\ldots,b_{K-2}$ be numbers in $[0,1]$ satisfying \eqref{eq:conv}.
For a time $u\ge0$ and a scale $j\in\{0,\ldots,R-1\}$, let $r_j(u)=\floor{u/K^j}$ be the number of the block of scale $j$ that contains $u$.
For every scale $j$ and every integer $r$, we draw an independent and uniformly random label $z_{j,r}\in[M]$.

We index $RKM$ of the $d$ coordinates by triples $(j,i,z)$ with $0\le j<R$, $0\le i<K$ and $z\in[M]$, and we set the remaining coordinates of all vectors to zero.
Let $e_{j,r}$ be the unit vector of the coordinate $(j,\,r\bmod K,\,z_{j,r})$, and let $\bar e_{j,r}$ be the vector that we obtain from $e_{j,r}$ by subtracting $\frac1M$ from each of the $M$ coordinates $(j,\,r\bmod K,\,\cdot\,)$.
For $t\in[T]$ we define
\[
x_t=\sum_{j=0}^{R-1}\sum_{k=0}^{K-2}b_k\,e_{j,\,r_j(t)-1-k}\,,\qquad
h_t=\sum_{j=0}^{R-1}\sum_{k=0}^{K-2}a_k\,\bar e_{j,\,r_j(t-1)+k}\,.
\]
The outcomes and tests are $y_t=c\,x_t$ and $g_t=c'h_t$ for constants $c,c'>0$ that depend on the norm.
\end{construction}

Thus the outcome $x_t$ shows the label of a block by a positive entry in the corresponding coordinate, and the test compares this coordinate with the average over all possible labels.
Note that $\bar e_{j,r}$ has expectation zero.

For example, let $K=3$, and consider the test of round $11$, which depends on the time $10$, and the outcome of round $16$.
In Figure~\ref{fig:blocks}, these two times are marked by $t$ and $s$.
At scale $1$, the time $10$ is in block $3$, so $h_{11}$ uses the labels of the blocks $3$ and $4$ with the weights $a_0$ and $a_1$.
The time $16$ is in block $5$, so $x_{16}$ shows the labels of the blocks $4$ and $3$ with the weights $b_0$ and $b_1$.
Thus both vectors use the same two blocks, which contribute $a_0b_1+a_1b_0=1$ to the inner product, up to the subtraction of the average.
At scale $0$, the test uses the blocks $10$ and $11$, and the outcome shows the blocks $15$ and $14$.
The blocks $11$ and $14$ share their $M$ coordinates because their numbers agree modulo $3$, but this decreases the inner product by at most $\frac1Ma_1b_1$.

The following lemma shows that the tests are fresh, and that they detect all later outcomes up to a small error.
This error comes from the subtraction of the average, and it is negligible if the number $M$ of possible labels is large.

\begin{lemma}
\label{lem:blocks}
In Construction~\ref{con:blocks}, we have $\E[h_t\mid y_1,\ldots,y_{t-1}]=0$ for all $t\in[T]$, and
\[
\inner{h_t}{x_s}\;\ge\;\ind{s\ge t}-\frac{R}{M}\min\Bigl\{\sum_ka_k,\,\sum_kb_k\Bigr\}\qquad\text{for all }s,t\in[T].
\]
\end{lemma}

\begin{proof}
At scale $j$, the vector $x_s$ only uses labels of blocks $r<r_j(s)$, whereas $h_t$ only uses labels of blocks $r\ge r_j(t-1)$.
Hence the labels in $h_t$ do not occur in $y_1,\ldots,y_{t-1}$.
Conditioned on these outcomes, they are still independent and uniformly distributed, which proves the first claim.

To prove the second claim, consider the blocks of a single scale $j$.
The inner product $\inner{\bar e_{j,r}}{e_{j,r'}}$ is zero unless $r\equiv r'\pmod K$, it is always at least $-\frac1M$, and it is equal to $1-\frac1M$ if $r=r'$.
Each of the two vectors uses $K-1$ consecutive blocks, so every block of one vector is congruent to at most one block of the other vector.
As the weights are in $[0,1]$, the sum of $a_kb_{k'}$ over all pairs of congruent blocks is at most $\min\{\sum_ka_k,\sum_kb_k\}$.
Therefore, the contribution of scale $j$ to $\inner{h_t}{x_s}$ is at least the sum of $a_kb_{k'}$ over the blocks that are used by both vectors, minus $\frac1M\min\{\sum_ka_k,\sum_kb_k\}$.

It remains to show that for $s\ge t$ there is a scale at which the products $a_kb_{k'}$ over the common blocks add up to $1$.
Let $j$ be the largest scale at which $t-1$ and $s$ are in different blocks, which exists because the blocks of scale $0$ consist of a single time.
If $j<R-1$, then both times are in the same block of scale $j+1$, and this block consists of $K$ blocks of scale $j$.
If $j=R-1$, then both times are smaller than $K^R$, so they are in the first $K$ blocks of scale $j$.
In both cases $r_j(s)-r_j(t-1)=m+1$ for some $m\in\{0,\ldots,K-2\}$.
For any $k\in\{0,\ldots,m\}$, the block $r_j(t-1)+k=r_j(s)-1-(m-k)$ is used by $h_t$ with weight $a_k$ and by $x_s$ with weight $b_{m-k}$.
By \eqref{eq:conv}, the products of these weights add up to $1$.
\end{proof}

Randomly labeled trees, whose nodes correspond to nested time blocks, were used by \citet{peng2025high} and \citet{zou2026ordered} for the simplex, and \citet[Proposition 4]{zou2026ordered} also used tests that subtract the average over all possible labels.
In Construction~\ref{con:blocks} we use the neighboring blocks of the same scale instead of the siblings in a tree.
In this way, all outcomes have the same norm, and we do not have to treat the boundaries of the blocks separately.

\subsection{Lower Bounds of the Optimal Order}
\label{sec:order}

We now prove the lower bound in Theorem~\ref{thm:lp-main}.
We use Construction~\ref{con:blocks} with the two extreme choices of the weights, so that either the outcome or the test uses $K-1$ labels at every scale, and the other vector uses a single label.
If the outcomes are in $\ball p$, then $K-1$ labels increase the norm of the outcome by a factor of $(K-1)^{1/p}$, or the dual norm of the test by a factor of $(K-1)^{1/q}$, where $q$ is the dual exponent of $p$.
With the better choice, we lose a factor of $(K-1)^{1/\pstar}$.
This is at most $2$ as long as $K-1\le2^{\pstar}$, and this is the reason why $\pstar$ appears in Theorem~\ref{thm:lp-main}.

\begin{theorem}
\label{thm:blocks}
Let $R\ge1$ and $K\ge2$ be integers, and let $d\ge4R^2K$.
For any $T<K^R$ and each of the following sets, there is an oblivious adversary such that every forecaster satisfies the stated bound:
\begin{enumerate}[label=(\alph*),nosep]
\item the cube $[0,1]^d$, with $\E[\Cal_T]>T/(8R)$, where all outcomes are in $\{0,1\}^d$;
\item the ball $\ball p$ for any $1\le p\le\infty$ satisfying $K-1\le2^{\pstar}$, with $\E[\Cal_T]>T/(16R)$.
\end{enumerate}
\end{theorem}

\begin{proof}
We use Construction~\ref{con:blocks} with $M=4R$.
For both extreme choices of the weights, the minimum in Lemma~\ref{lem:blocks} is equal to $1$.
If $y_t\in Y$ and $\norm{g_t}_*\le1$, then the assumptions of Lemma~\ref{lem:fresh} hold with $\lambda=cc'$ and $\delta=\frac RM=\frac14$, and we get $\E[\Cal_T]>\frac{cc'}4T$ for every deterministic forecaster.
By Lemma~\ref{lem:easiest}, this bound holds for all forecasters in both versions of the problem.
It remains to choose the weights and the constants $c$ and $c'$.
Recall that the vectors $e_{j,r}$ that occur in $x_t$ have disjoint supports, and so do the vectors $\bar e_{j,r}$ that occur in $h_t$.

\emph{Part (a).}
Let $a=(1,0,\ldots,0)$, $b=(1,\ldots,1)$, $c=1$ and $c'=\frac1{2R}$.
Then $x_t$ is a sum of distinct unit vectors, so $y_t\in\{0,1\}^d$.
Moreover, $h_t$ is a sum of $R$ vectors with $\norm{\bar e_{j,r}}_1\le2$, so $\norm{g_t}_1\le1$.

\emph{Part (b).}
We first note that $\norm{\bar e_{j,r}}_q\le2^{1/q}$.
Indeed, for $q<\infty$ we have $\norm{\bar e_{j,r}}_q^q=(1-\frac1M)^q+(M-1)M^{-q}\le2$, and for $q=\infty$ the norm is at most $1$.

Suppose first that $p\ge2$, so that $\pstar=p$.
We use the weights from part (a), and let $c=(R(K-1))^{-1/p}$ and $c'=(2R)^{-1/q}$.
Then $x_t$ is a sum of $R(K-1)$ distinct unit vectors, and $h_t$ is a sum of $R$ vectors with disjoint supports.
Hence $\norm{y_t}_p\le1$ and $\norm{g_t}_q\le1$.
Since $\frac1p+\frac1q=1$ and $K-1\le2^p$, we have
\[
\frac{cc'}4=\frac{1}{4\cdot2^{1/q}(K-1)^{1/p}R}\ge\frac1{16R} .
\]

If $p<2$, then $\pstar=q$, and we exchange the roles of the weights, so that $a=(1,\ldots,1)$ and $b=(1,0,\ldots,0)$.
Let $c=R^{-1/p}$ and $c'=(2R(K-1))^{-1/q}$.
In the same way, we get $\frac{cc'}4=\frac{1}{4\cdot2^{1/q}(K-1)^{1/q}R}\ge\frac{1}{16R}$, where we use $K-1\le2^{q}$.
\end{proof}

We do not optimize the constants in this section.
If we use $M=\ceil{R/\delta}$ labels in the proof of part (a), then we get $\E[\Cal_T]>\bigl(\frac12-\delta\bigr)\frac{T}{2R}$ whenever $d\ge2R^2K/\delta$, which corresponds to the exponent $\frac1{4\eps}$ in Section~\ref{sec:overview}.

We now choose $R$ and $K$ to obtain a lower bound on the number of rounds.

\begin{theorem}[Lower bound for $\ell_p$ balls]
\label{thm:lp-lower}
Let $0<\eps\le1/16$ and $d\ge\eps^{-2}$.
Then for all $1\le p\le\infty$,
\[
\log \Nr(\ball p,\eps)\;\ge\;\frac{1}{32\,\eps}\min\bigl\{\pstar\log2,\;\log(32\,d\eps^2)\bigr\},
\]
and the same bound holds for $\Ns(\ball p,\eps)$.
In particular, if $d\ge\eps^{-(2+\beta)}$ for some $\beta>0$, then both quantities are at least $\frac{c_\beta}{\eps}\min\{\pstar,\log d\}$, where $c_\beta=\frac1{32}\min\{\log2,\frac{\beta}{2+\beta}\}$.
\end{theorem}

Together with the upper bound of \citet{fishelson2026harmonic}, this implies Theorem~\ref{thm:lp-main}.

\begin{proof}
Let $R=\floor{1/(16\eps)}$ and $K=\min\bigl\{1+\floor{2^{\pstar}},\floor{d/(4R^2)}\bigr\}$, where we omit the first term if $\pstar=\infty$.
We use that $\floor x\ge\frac x2$ for all $x\ge1$.
Since $\eps\le1/16$, this gives $\frac1{32\eps}\le R\le\frac1{16\eps}$.
Therefore $\frac{d}{4R^2}\ge64\,d\eps^2\ge64$, which implies $K\ge2$ and $\log K\ge\min\{\pstar\log2,\log(32\,d\eps^2)\}$.
By part (b) of Theorem~\ref{thm:blocks}, for any $T<K^R$ there is an oblivious adversary such that every forecaster has $\E[\Cal_T]>\frac{T}{16R}\ge\eps T$.
Hence both $\Nr(\ball p,\eps)$ and $\Ns(\ball p,\eps)$ are at least $K^R$, and the first claim follows from $R\ge\frac1{32\eps}$.
If $d\ge\eps^{-(2+\beta)}$, then $d\eps^2\ge d^{\beta/(2+\beta)}$, which implies the second claim.
\end{proof}

The next corollary covers all sufficiently large dimensions, including those with $d<\eps^{-2}$.
For the cube, the bound has the same form as the bound of \citet{zou2026ordered} for the simplex.

\begin{corollary}
\label{cor:all-dim}
There is an absolute constant $c>0$ such that for all $d\ge256$ and $\eps\in(0,1/16]$,
\[
\log \Nr([0,1]^d,\eps)\ge c\min\{\sqrt d,1/\eps\}\log(2+d\eps^2)
\quad\text{and}\quad
\log \Nr(\ball2,\eps)\ge c\min\{\sqrt d,1/\eps\}.
\]
The same bounds hold for $\Ns$.
\end{corollary}

In particular, the lower bound for the cube is $d^{\,\Omega(1/\eps)}$ for $d\ge1/\eps^3$, because then $d\eps^2\ge d^{1/3}$.

\begin{proof}
Let $m=\min\{\sqrt d,1/\eps\}\ge16$, so that $\frac{d}{m^2}=\max\{1,d\eps^2\}$ and $\frac1m\ge\eps$.
To prove the bound for the cube, let $R=\floor{m/16}$ and $K=\floor{d/(4R^2)}$.
Then $\frac{d}{4R^2}\ge\frac{64d}{m^2}=64\max\{1,d\eps^2\}$, and hence $K\ge2+d\eps^2$.
By part (a) of Theorem~\ref{thm:blocks}, the average error is larger than $\frac1{8R}\ge\frac2m>\eps$ for any $T<K^R$.
Since $R\ge m/32$, the first bound follows.
To prove the bound for the ball, let $R=\floor{m/16}$ and $K=2$.
Then $4R^2K\le d$, and part (b) of Theorem~\ref{thm:blocks} with $p=2$ shows that the average error is larger than $\frac{1}{16R}\ge\frac1m\ge\eps$ for any $T<2^R$.
\end{proof}

\subsection{Averaging over the First Tests}
\label{sec:sharp-lemma}

Lemma~\ref{lem:fresh} loses a factor of two, because the test of round $t$ only detects the outcomes from round $t$ on.
We can avoid this loss if we average \eqref{eq:one-test} only over the first uses of $v$, say over the first one percent.
As we can see in Figure~\ref{fig:pairs}, the tests of these rounds detect almost all outcomes that are compared with $v$.
The following lemma holds for every realization of the outcomes and the tests.

\begin{lemma}[First tests]
\label{lem:first}
Let $y_1,\ldots,y_T\in Y$, and let $g_1,\ldots,g_T$ be vectors with $\norm{g_t}_*\le1$ that satisfy \eqref{eq:visible}.
Then for any $\theta\in(0,1)$, the calibration error of every forecaster satisfies
\begin{equation}
\label{eq:first-uses}
\Cal_T\;\ge\;(1-\theta-\delta)\,\lambda\,T-\frac1\theta\sum_{t=1}^{T}\sum_v\mu_t(v)\,|\inner{g_t}{v}| .
\end{equation}
\end{lemma}

\begin{proof}
Fix a prediction $v$ with $W>0$, and let $\tau$ be the first round for which $W_\tau=\sum_{t\le\tau}w_t$ is at least $\theta W$.
For every $t\le\tau$, the rounds before $t$ have a total weight of less than $\theta W$, so \eqref{eq:one-test} implies that
\[
\Bignorm{\sum_{s=1}^Tw_s(y_s-v)}\;\ge\;\lambda(1-\theta-\delta)W-W\inner{g_t}{v}.
\]
We average this inequality over all $t\le\tau$ with the weights $w_t/W_\tau$.
Since $W/W_\tau\le1/\theta$, we get
\[
\Bignorm{\sum_{s=1}^Tw_s(y_s-v)}\;\ge\;\lambda(1-\theta-\delta)W-\frac1\theta\sum_{t=1}^{T}w_t\,|\inner{g_t}{v}| ,
\]
and the lemma follows by summing over all predictions $v$.
\end{proof}

In contrast to the proof of Lemma~\ref{lem:fresh}, the last term in \eqref{eq:first-uses} contains absolute values.
The reason is that the forecaster still decides after round $t$ whether this round belongs to the first $\theta$ fraction of the uses of $v$, because this depends on how often it will use $v$ in the future.
Therefore, it is not sufficient that $\inner{g_t}{v}$ has expectation zero, and we require that it is typically much smaller than $\lambda$ in absolute value.

\begin{lemma}[Sharp test lemma]
\label{lem:sharp}
Let $\lambda>0$ and $\delta\in(0,1)$.
Let $y_1,\ldots,y_T$ be random outcomes in $Y$, and let $g_1,\ldots,g_T$ be random vectors with $\norm{g_t}_*\le1$.
Suppose that the following properties hold for a deterministic forecaster:
\begin{enumerate}[label=(\alph*),nosep]
\item $\E\bigl[\sum_v\mu_t(v)\,|\inner{g_t}{v}|\bigr]\le\delta\lambda$ for all $t\in[T]$;
\item with probability at least $1-\delta$, the tests satisfy \eqref{eq:visible}.
\end{enumerate}
Then $\E[\Cal_T]\ge(1-4\sqrt\delta)\,\lambda\,T$.
\end{lemma}

\begin{proof}
Let $\theta=\sqrt\delta$.
If the tests satisfy \eqref{eq:visible}, then \eqref{eq:first-uses} holds by Lemma~\ref{lem:first}.
The right-hand side of \eqref{eq:first-uses} is at most $\lambda T$, and $\Cal_T\ge0$.
If the tests do not satisfy \eqref{eq:visible}, which happens with probability at most $\delta$, then \eqref{eq:first-uses} is thus violated by at most $\lambda T$.
Taking expectations and using property (a), we get
\[
\E[\Cal_T]\;\ge\;(1-\sqrt\delta-\delta)\lambda T-\delta\lambda T-\frac{1}{\sqrt\delta}\,\delta\lambda T\;=\;(1-2\sqrt\delta-2\delta)\,\lambda T\;\ge\;(1-4\sqrt\delta)\,\lambda T .\qedhere
\]
\end{proof}

\citet{zou2026ordered} recovered the same factor of two for the simplex with an integration argument that uses all tests.
The proof above only uses a small fraction of them.
It is even possible to use only one test for every prediction, as in the proof of \citet[Proposition 5]{zou2026ordered}, and we will do this in Section~\ref{sec:any-horizon}.

\subsection{Limits of Fresh Tests}
\label{sec:limits}

By Lemma~\ref{lem:sharp}, tests that detect all later outcomes with a given $\lambda$ lead to an average calibration error of about $\lambda$.
How large can $\lambda$ be for a given number of rounds $T$?
The algorithms in Section~\ref{sec:upper} have a small error on every sequence of outcomes, so they also limit what we can achieve with tests.
The following proposition makes this precise.
It holds for any outcomes and tests, and not only for those in Construction~\ref{con:blocks}.

\begin{proposition}[Limits of fresh tests]
\label{prop:limits}
Let $y_1,\ldots,y_T$ be random outcomes in $Y$, and let $g_1,\ldots,g_T$ be random vectors with $\norm{g_t}_*\le1$ that satisfy $\E[g_t\mid y_1,\ldots,y_{t-1}]=0$ for all $t\in[T]$.
Suppose that $\E[\inner{g_t}{y_s}]\ge\lambda$ for all $s,t\in[T]$ with $s\ge t$.
\begin{enumerate}[label=(\alph*),nosep]
\item If $Y=\ball2$ and $T\ge23$, then $\lambda\le\frac{\pi}{\log(T+1)}$.
\item If $Y=[0,1]^d$ and $T\ge2$, then $\lambda\le\frac{\log(25d)}{\log(2T)-1}$.
\end{enumerate}
\end{proposition}

\begin{proof}
We can assume that $\lambda>0$.
Let $A$ be the weights of the algorithm for $Y$, which are defined in \eqref{eq:ball-weights} for the ball and in \eqref{eq:cube-weights} for the cube.
For $t\ge2$ let $\Delta_t=\sum_{s=1}^{T}A_{s,t-1}\,y_s$.
The norm of this vector is the bound from Lemma~\ref{lem:replay} on the error of the prediction $u_{t-1}$, which the algorithm stores just before round $t$.
We now test the vector $\Delta_t$ with $g_t$.
For $s<t$, the inner product $\inner{g_t}{y_s}$ has expectation zero because $g_t$ is fresh.
For $s\ge t$, its expectation is at least $\lambda$, and the weight $A_{s,t-1}$ is not negative.
Hence
\begin{equation}
\label{eq:duality}
\lambda\sum_{t=2}^{T}\sum_{s=t}^{T}A_{s,t-1}\;\le\;\E\Bigl[\sum_{t=2}^{T}\inner{g_t}{\Delta_t}\Bigr]\;\le\;\E\Bigl[\sum_{t=2}^{T}\norm{\Delta_t}\Bigr] .
\end{equation}
The double sum on the left-hand side is the total mass that the algorithm puts on stored predictions.

For the Euclidean ball, this mass is $T-1$.
By the proof of Theorem~\ref{thm:ball-upper}, the right-hand side of \eqref{eq:duality} is at most $\frac{\pi T}{\log(T+1)}-1$, since the term $1$ in \eqref{eq:ball-bound} is the contribution of the default prediction.
Since $\log(T+1)\ge\pi$ for $T\ge23$, this is at most $\frac{\pi}{\log(T+1)}(T-1)$, which proves part (a).
For the cube, the mass is at least $T-\frac{T}{\log(2T)}$ by \eqref{eq:default-mass}, and the right-hand side of \eqref{eq:duality} is at most $\frac{T}{\log(2T)}\bigl(\log(9d)+1\bigr)\le\frac{T}{\log(2T)}\log(25d)$ by \eqref{eq:cube-stored}.
This proves part (b).
\end{proof}

The proposition tells us what a sharp lower bound has to achieve.
For the ball we need tests with $\lambda\approx\frac{\pi}{\log T}$, and for the cube we need $\lambda\approx\frac{\log d}{\log T}$.
In comparison, Construction~\ref{con:blocks} for the cube has $\lambda=\frac1{2R}$ and $T\approx K^R$, where $K$ is at most $d$, so its value of $\lambda$ is smaller than necessary by a factor of two.
In the next two sections we construct outcomes and tests that attain the optimal values up to lower-order terms.
\section{The Sharp Lower Bound for the Euclidean Ball}
\label{sec:ball-lower}
\suppressfloats[t]

In this section, we prove the lower bound in the second part of Theorem~\ref{thm:ball-main}, which holds for all dimensions that grow faster than $1/\eps^2$.
Lemma~\ref{lem:sharp} already avoids the loss of a factor of two in Lemma~\ref{lem:fresh}.
It remains to reduce the norms of the outcomes and the tests, and for this purpose we use the same weights for both.
After the proof, we explain why the lower bound meets the upper bound from Section~\ref{sec:ball-upper}, and we consider other norms.
We prove the first part of Theorem~\ref{thm:ball-main} in Section~\ref{sec:constant-factor}.

\subsection{The Lower Bound}
\label{sec:ball-bound}

\begin{figure}[t]
\centering
\begin{tikzpicture}[x=1.02cm,y=1.02cm,>={Stealth[length=2mm]}]
\fill[gray!15] (2,-1.62) rectangle (6,2.07);
\foreach \r in {0,...,8}{\draw[gray!75,fill=white] (\r,0) rectangle ++(1,0.45);}
\node at (2.5,0.225) {\small $t-1$};
\node at (6.5,0.225) {\small $s$};
\foreach \r/\h in {2/1,3/0.5,4/0.375,5/0.3125,6/0.273,7/0.246,8/0.226}{\fill[orange!65] (\r+0.2,0.52) rectangle (\r+0.8,0.52+\h);}
\foreach \r/\h/\l in {2/1/{1},3/0.5/{\frac12},4/0.375/{\frac38},5/0.3125/{\frac5{16}}}{\node[anchor=south] at (\r+0.5,0.49+\h) {\small $\l$};}
\foreach \r/\h in {5/1,4/0.5,3/0.375,2/0.3125,1/0.273,0/0.246}{\fill[blue!38] (\r+0.2,-0.07) rectangle (\r+0.8,-0.07-\h);}
\foreach \r/\h/\l in {5/1/{1},4/0.5/{\frac12},3/0.375/{\frac38},2/0.3125/{\frac5{16}}}{\node[anchor=north] at (\r+0.5,-0.04-\h) {\small $\l$};}
\node[anchor=west] at (9.2,1.0) {\small weights in the test of round $t$};
\node[anchor=west] at (9.2,-0.55) {\small weights in the outcome of round $s$};
\end{tikzpicture}
\caption{The weights for the Euclidean ball at a single scale.
The test of round $t$ looks forward from the block of the time $t-1$, and the outcome of round $s$ looks back from the block of $s$.
The shaded blocks appear in both vectors, and the products of their weights add up to $2\cdot1\cdot\frac5{16}+2\cdot\frac12\cdot\frac38=1$.}
\label{fig:weights}
\end{figure}
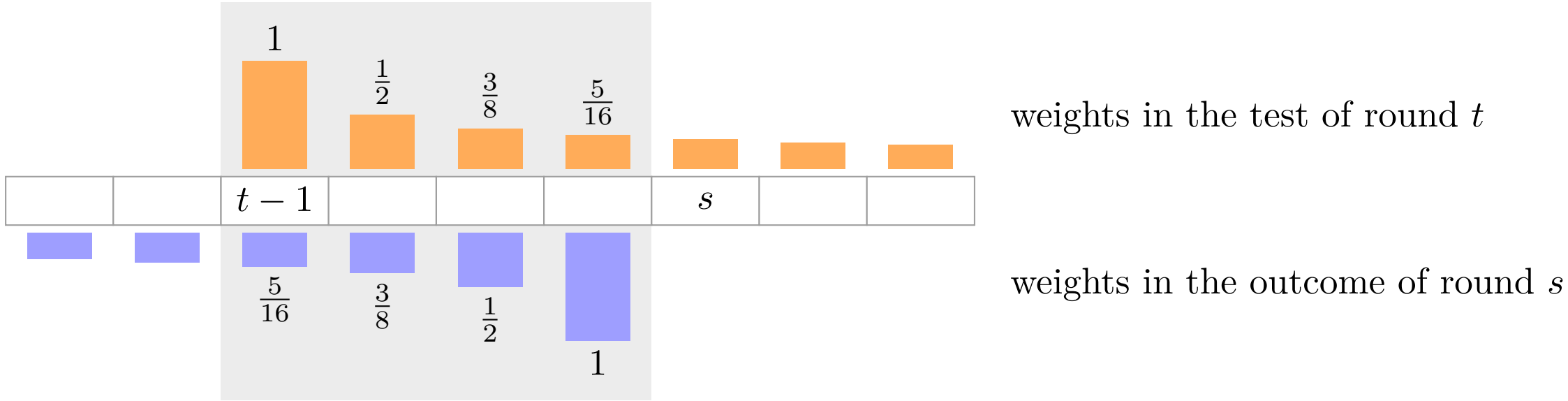

\paragraph{Choosing the weights.}
By Lemma~\ref{lem:blocks}, the inner product of the test $h_t$ with every later outcome $x_s$ is at least $1$ up to a small error, no matter which weights we use.
However, the weights determine the norms of these vectors.
Recall from Construction~\ref{con:blocks} that at each of the $R$ scales, the vector $x_s$ contains the labels of $K-1$ blocks with the weights $b_k$, and these blocks have different coordinates.
The Euclidean norm of $x_s$ is therefore $\sqrt R\,(\sum_kb_k^2)^{1/2}$.
In the same way, the norm of $h_t$ is at most $\sqrt R\,(\sum_ka_k^2)^{1/2}$.
After we normalize both vectors, the test detects the outcome with
\[
\lambda\;\approx\;\frac{1}{R\,\bigl(\sum_ka_k^2\bigr)^{1/2}\bigl(\sum_kb_k^2\bigr)^{1/2}} .
\]
Therefore, we want to make the product of the norms of $a$ and $b$ as small as possible, subject to the condition \eqref{eq:conv}.
For the two extreme choices in Section~\ref{sec:order}, one of the lists is $(1,0,\ldots,0)$ and the other one is $(1,1,\ldots,1)$, so this product is $\sqrt{K-1}$.
As in the overview, we treat the outcomes and the tests symmetrically, and we use the same weights $a_k=b_k=\alpha_k$ for both of them.
The condition \eqref{eq:conv} then determines these weights, namely as the coefficients of
\begin{equation}
\label{eq:alpha}
(1-x)^{-1/2}\;=\;\sum_{k\ge0}\alpha_kx^k,\qquad \alpha_k=4^{-k}\binom{2k}{k} .
\end{equation}
The first weights are $1,\frac12,\frac38,\frac5{16}$, and they are illustrated in Figure~\ref{fig:weights}.
It is well known that $\alpha_k\le\frac{1}{\sqrt{\pi k}}$ for $k\ge1$.
For any $K\ge2$, we thus have
\begin{equation}
\label{eq:alpha-sum}
\sum_{k=0}^{K-2}\alpha_k^2\;\le\;1+\frac1\pi\sum_{k=1}^{K-2}\frac1k\;\le\;\frac{\log K+5}{\pi} .
\end{equation}
In other words, the symmetric choice reduces the product of the norms from $\sqrt{K-1}$ to about $\frac1\pi\log K$, and this is the source of the constant $\pi$ in the following theorem.
The resulting value $\lambda\approx\frac{\pi}{R\log K}\approx\frac{\pi}{\log T}$ depends only on $T$, and not on the number of scales.
Even a single scale with $K=T$ blocks would give the right constant, but it would need separate coordinates for all $T$ blocks.
We use many scales only to save dimensions.

\begin{theorem}
\label{thm:ball-lower}
Let $\delta\in(0,1)$, let $K\ge2$ and $R\ge1$ be integers, and let $d\ge2K^2R^2/\delta^2$.
For any $T<K^R$ there is an oblivious adversary such that every forecaster for $\ball2$ satisfies
\[
\E[\Cal_T]\;\ge\;(1-4\sqrt\delta)\cdot\frac{\pi}{R\,(\log K+5)}\cdot T .
\]
\end{theorem}

For $T=K^R-1$ we have $\log T\approx R\log K$, so if $K$ is large and $\delta$ is small, the lower bound is close to $\frac{\pi T}{\log T}$, which matches the upper bound in Theorem~\ref{thm:ball-upper}.
The condition on $d$ ensures that every label is hidden among a sufficiently large number $M$ of possible labels, so that $\inner{g_t}{v}$ is typically much smaller than $\lambda$ for every prediction $v$.

\begin{proof}
We can assume that $4\sqrt\delta<1$, since the claim is trivial otherwise.
By Lemma~\ref{lem:easiest} it suffices to consider deterministic forecasters.
We use Construction~\ref{con:blocks} with the weights $a_k=b_k=\alpha_k$ and with $M=\ceil{KR/\delta^2}$, so that $RKM\le d$.
Let $\nu^2=R\sum_{k=0}^{K-2}\alpha_k^2$.
Since $x_t$ is a sum of vectors with disjoint supports and Euclidean norms $\alpha_k$ at each of the $R$ scales, its norm is $\nu$.
Similarly $\norm{h_t}_2\le\nu$, because $\norm{\bar e_{j,r}}_2\le1$.
We define $y_t=x_t/\nu$ and $g_t=h_t/\nu$, and we verify the two assumptions of Lemma~\ref{lem:sharp} for $\lambda=1/\nu^2$: the inner products of the tests with the predictions are small (a), and the tests detect all later outcomes (b).

By Lemma~\ref{lem:blocks} we have $\inner{g_t}{y_s}\ge\lambda\,(\ind{s\ge t}-\frac RM\sum_k\alpha_k)$ for all $s,t\in[T]$.
Since $\frac RM\sum_k\alpha_k\le\frac{RK}M\le\delta^2\le\delta$, this proves property (b).

To prove property (a), we condition on the past before round $t$, and we fix a prediction $v\in\ball2$.
The labels used by $h_t$ are independent and uniformly distributed, as we have seen in the proof of Lemma~\ref{lem:blocks}.
Therefore, $\inner{h_t}{v}$ is a sum of independent random variables $\alpha_k\inner{\bar e_{j,r}}{v}$ with expectation zero, one for each block $r=r_j(t-1)+k$ that is used by $h_t$.
Since $\alpha_k\le1$, the variance of such a variable is at most $\frac1M$ times the sum of the squares of the entries of $v$ on the $M$ coordinates $(j,\,r\bmod K,\,\cdot\,)$.
These sets of coordinates are disjoint for different blocks, so $\E[\inner{h_t}{v}^2]\le\frac1M\norm v_2^2\le\frac1M$.
By Jensen's inequality we obtain
\[
\E\Bigl[\sum_v\mu_t(v)\,|\inner{g_t}{v}|\Bigr]\;\le\;\frac{1}{\nu\sqrt M}\;\le\;\frac{\delta}{\nu^2}\;=\;\delta\lambda ,
\]
where we use $\nu^2\le KR\le\delta^2M$ in the second step.

Now Lemma~\ref{lem:sharp} shows that $\E[\Cal_T]\ge(1-4\sqrt\delta)\,T/\nu^2$, and the theorem follows from \eqref{eq:alpha-sum}.
\end{proof}

For a suitable choice of the parameters, we obtain the following lower bound on the number of rounds.

\begin{theorem}[Lower bound for the Euclidean ball]
\label{thm:ball-rounds}
For any $\eta>0$ there exist $\eps_0>0$ and $\Lambda>0$ such that for all $\eps\in(0,\eps_0)$ and $d\ge\Lambda/\eps^2$,
\[
\log\Nr(\ball2,\eps)\;\ge\;\frac{\pi-\eta}\eps .
\]
The same bound holds for $\Ns(\ball2,\eps)$.
\end{theorem}

Together with Theorem~\ref{thm:ball-upper}, this implies the second part of Theorem~\ref{thm:ball-main}.

\begin{proof}
We can assume that $\eta<\pi$, since the claim is trivial otherwise.
We choose $\delta$ and $K$ depending only on $\eta$ such that $(1-4\sqrt\delta)\frac{\pi\log K}{\log K+5}\ge\pi-\frac\eta2$.
Let $R$ be the largest integer that is strictly smaller than $\frac{\pi-\eta/2}{\eps\log K}$, which is positive if $\eps$ is sufficiently small.
Then $2K^2R^2/\delta^2\le\Lambda/\eps^2$ for some constant $\Lambda$ that depends only on $\eta$.
If $d\ge\Lambda/\eps^2$, then Theorem~\ref{thm:ball-lower} shows that for any $T<K^R$ there is an oblivious adversary such that the average error of every forecaster is at least
\[
(1-4\sqrt\delta)\,\frac{\pi}{R(\log K+5)}\;\ge\;\frac{\pi-\eta/2}{R\log K}\;>\;\eps .
\]
Therefore $\Nr(\ball2,\eps)\ge K^R$, and hence $\log\Nr(\ball2,\eps)\ge R\log K\ge\frac{\pi-\eta/2}\eps-\log K$, which is at least $\frac{\pi-\eta}\eps$ if $\eps$ is sufficiently small.
By Lemma~\ref{lem:easiest}, the same bound holds for $\Ns(\ball2,\eps)$.
\end{proof}

\subsection{Why the Two Bounds Meet}
\label{sec:ball-meet}

By Proposition~\ref{prop:limits}, no other choice of the outcomes and the tests could give a larger $\lambda$ up to lower-order terms.
The proof of this proposition also shows how the upper bound and the lower bound fit together.
Recall that the norm of the vector $\Delta_t=\sum_sA_{s,t-1}\,y_s$ bounds the error of the prediction that the algorithm stores just before round $t$.
If $\lambda$ is close to the largest possible value, then the two ends of \eqref{eq:duality} are almost equal, so $\inner{g_t}{\Delta_t}$ has to be close to $\norm{\Delta_t}_2$ for most rounds $t$.
In other words, on the outcomes of our lower bound, the errors of the algorithm point in the direction of the tests.

For a single scale with infinitely many blocks, the two directions agree exactly if we leave out all normalizations, that is, if we use the weights $\kappa_{s-t+1}$ with $\kappa_k=1/(k-\frac12)$ in place of $A_{s,t-1}$ and the vectors $x_s$ in place of $y_s$.
Then $\Delta_t=\pi h_t$, up to the subtraction of the average in $h_t$.
Indeed, every block consists of a single round, and the outcome of round $s=t+n+k$ shows the block $t-1+n$ with weight $\alpha_k$.
The weight of this block in $\Delta_t$ is therefore
\[
\sum_{k\ge0}\kappa_{n+1+k}\,\alpha_k\;=\;\pi\,\alpha_n\qquad\text{for every integer } n,
\]
where $\alpha_n=0$ for $n<0$, and its weight in $h_t$ is $\alpha_n$.
By \eqref{eq:phase} and \eqref{eq:alpha}, we obtain this identity by comparing the coefficients of $e^{i(n+1)x}$ on both sides of $i\pi e^{ix/2}\,(1-e^{-ix})^{-1/2}=\pi e^{ix}\,(1-e^{ix})^{-1/2}$, which holds for all $x\in(0,2\pi)$ because $1-e^{\pm ix}=2\sin(\frac x2)\,e^{\pm i(x-\pi)/2}$.
Thus the weights of the algorithm turn the weights of the outcomes into $\pi$ times the weights of the tests, and the constant $\pi$ in the lower bound is the same constant as in Hilbert's inequality.

\paragraph{Relation to matrix factorizations.}
Suppose for a moment that we do not have to hide the tests, and that we only ask for vectors of norm at most $1$ in some Euclidean space that satisfy $\inner{g_t}{y_s}=\lambda\,\ind{s\ge t}$ for all $s,t\in[T]$.
The largest possible $\lambda$ is then the reciprocal of the factorization norm $\gamma_2$ of the lower triangular all-ones matrix, which is the minimum of $\max_t\norm{g_t}_2\cdot\max_s\norm{y_s}_2$ over all vectors with $\inner{g_t}{y_s}=\ind{s\ge t}$.
It was known before that this norm is equal to $\frac1\pi\log T+O(1)$ \citep{mathias1993hadamard,dvijotham2024efficient}, where the lower bound also follows from the proof of \citet[Proposition 4.1]{matousek2020factorization}.
Recently, \citet{henzinger2026normalized,henzinger2026tight} also determined the constant term, which we discuss in Section~\ref{sec:ball-constant}.
The factorization with the weights in \eqref{eq:alpha} was already stated by \citet[p.~630]{bennett1977schur}, as noted by \citet{henzinger2023almost}.
\citet{fichtenberger2023constant} used it to release all partial sums of a sequence under differential privacy, and \citet[Proposition 2.2]{dvijotham2024efficient} proved that equal weights minimize the product of the two norms subject to \eqref{eq:conv}.

Such a factorization does not yet give a lower bound for calibration, because our problem imposes two additional requirements.
First, the tests have to be hidden from the forecaster, and we achieve this with the random labels.
Second, the dimension should be as small as possible.
The lower triangular all-ones matrix has full rank, so an exact factorization needs at least $T$ dimensions, which is exponential in $1/\eps$.
However, the inequality in Lemma~\ref{lem:blocks} is sufficient for our purpose, and it allows us to use many scales with a constant number of blocks each.
This reduces the dimension to the order of $\log^2T$, and the loss in $\lambda$ is negligible if the constant is large.

\subsection{Other Norms}
\label{sec:other-norms}

The choice of the weights in Section~\ref{sec:ball-bound} can be adapted to other norms.
For fixed $1<p<\infty$ and its dual exponent $q$, we use the coefficients of $(1-x)^{-1/p}$ for the tests and the coefficients of $(1-x)^{-1/q}$ for the outcomes.
The product of these two power series is again $\frac1{1-x}$, and the constant $\pi$ is replaced by $\Gamma(\frac1p)\,\Gamma(\frac1q)=\frac{\pi}{\sin(\pi/p)}$.
This leads to the following generalization of Theorem~\ref{thm:ball-rounds}, which we prove in Appendix~\ref{sec:lp-fixed}.
The proof has one additional step, because some predictions can now have a large inner product with the tests.
We show that these predictions have a large calibration error anyway (Lemma~\ref{lem:anticipate}).

\begin{theorem}[Fixed $p$]
\label{thm:lp-constant}
Let $1<p<\infty$.
For any $\eta>0$ there exist $\eps_0>0$ and $\Lambda>0$, depending only on $p$ and $\eta$, such that for all $\eps\in(0,\eps_0)$ and $d\ge\Lambda/\eps^2$,
\[
\log \Nr(\ball p,\eps)\;\ge\;\frac1\eps\left(\frac{\pi}{\sin(\pi/p)}-\eta\right).
\]
The same bound holds for $\Ns(\ball p,\eps)$.
\end{theorem}
\section{The Sharp Lower Bound for the Cube}
\label{sec:cube-lower}

In this section, we prove the lower bound in Theorem~\ref{thm:cube-main}.
As we explained in Section~\ref{sec:overview}, the key idea is to hide from the forecaster how long an event will last.
We first describe the outcomes and the tests.
Then we prove that every test detects all later outcomes, although it is hidden at first, and we apply Lemma~\ref{lem:sharp}.
At the end of the section, we explain why the lower bound meets the upper bound from Section~\ref{sec:cube-upper}.

\subsection{Pulses of Hidden Length}
\label{sec:pulses}

Since every event will be used many times, we introduce a name for the time intervals in which it occurs.
A \emph{pulse} is a time interval in which a certain event occurs in every round, and we say that the pulse is \emph{active} during this interval.
We let $H+1$ pulses start at the same time, one of which is much longer than the others, and we compare the long pulse with the pulse that is about to end.
As in the first construction for the cube, we get $\lambda=\frac1{2R}$ for $R$ scales, but now we have $\log T\approx2R\log d$.
Hence $\lambda\approx\frac{\log d}{\log T}$, which is the largest possible value by Proposition~\ref{prop:limits}, up to lower-order terms.

There are two details that we only mentioned briefly in the overview.
First, pulses that start at different times have to share coordinates, and a pulse of another period can thus hide the fact that a pulse has ended.
We choose the coordinates of $H+1$ pulses from a set of size $M\gg H$ to make such collisions rare.
Second, $\inner{g_t}{v}$ has to be typically much smaller than $\lambda$ for every prediction $v$, which is not the case for a single copy of the construction.
For example, the forecaster could predict $1$ for half of the current events and $0$ for the other half, and then $\inner{g_t}{v}$ is often as large as $\lambda$.
We therefore use $L$ independent copies on separate sets of coordinates, and we average the tests over all copies.
The average still detects the same outcomes, but the contributions of the copies to $\inner{g_t}{v}$ have random signs and mostly cancel.
We choose $L$ large enough such that $\inner{g_t}{v}$ is small enough, and such that only a small fraction of the copies has a collision at any time.

\begin{construction}[Pulses of hidden length]
\label{con:pulses}
Let $H\ge2$, $R,L\ge1$ and $M\ge H+1$ be integers with $RLM\le d$, and let $T<H^{2R}$.

\emph{Phases and periods.}
At scale $j\in\{0,\ldots,R-1\}$ we divide time into \emph{phases} of length $H^{2j}$, and $H$ consecutive phases form a \emph{period}.
Thus a time $u\ge0$ belongs to the period with number $P_j(u)=\floor{u/H^{2j+1}}$, and to phase $i_j(u)=\floor{u/H^{2j}}\bmod H$ of this period, where the phases of a period are numbered $0,\ldots,H-1$.

\emph{Pulses.}
We divide $RLM$ of the $d$ coordinates into groups of size $M$, one group $\gamma=(j,\ell)$ for every scale $j$ and every copy $\ell\in[L]$.
In every group and every period $P$ of the corresponding scale, there are $H+1$ pulses with numbers $0,\ldots,H$, which start at the beginning of period $P$.
For $i<H$, pulse $i$ ends at the end of phase $i$ of period $P$.
Pulse $H$ is the \emph{long pulse}, and it ends at the end of period $P+H-1$.
We assign the $H+1$ pulses to distinct coordinates of the group uniformly at random, and independently for all groups and periods.

\emph{Outcomes and tests.}
The outcome $y_t\in\{0,1\}^d$ is the indicator vector of all coordinates that have an active pulse at time $t$.
The test of round $t$ is
\[
g_t=\frac{1}{2RL}\sum_{\gamma}\bigl(e^+_{t,\gamma}-e^-_{t,\gamma}\bigr),
\]
where the sum is over all $RL$ groups.
To define its two unit vectors for a group $\gamma=(j,\ell)$, consider the pulses of period $P_j(t-1)$ in this group.
We use $e^+_{t,\gamma}$ for the coordinate of the long pulse, and $e^-_{t,\gamma}$ for the coordinate of pulse $i_j(t-1)$, which ends in the current phase.
\end{construction}

As in Construction~\ref{con:blocks}, the test of round $t$ depends on the time $t-1$, and the outcome of round $t$ depends on the time $t$.
Note that $\norm{g_t}_1\le1$.

A long pulse lasts for $H$ periods, which is the length of one phase of the next scale, and this is why $R$ scales can cover $H^{2R}$ rounds.
If the long pulses lasted for $B$ periods instead, the phases of the next scale could be longer by a factor of $HB$, but up to $H+B$ pulses would be active at the same time.
Since the number of coordinates limits how many pulses can be active at the same time, the best choice is $B=H$, up to constant factors.

\subsection{Proof of the Lower Bound}
\label{sec:cube-proof}

We show that the outcomes and tests in Construction~\ref{con:pulses} have the two properties that Lemma~\ref{lem:sharp} requires.
Every test detects all later outcomes up to a small error, which is caused by pulses that share a coordinate (Lemmas~\ref{lem:pulse-pairing} and~\ref{lem:collisions}), and the inner products of the tests with the predictions are typically small (Lemma~\ref{lem:hidden}).

We say that group $\gamma=(j,\ell)$ has a \emph{collision} for the pair $(t,s)$ if, at time $s$, the coordinate of $e^-_{t,\gamma}$ has an active pulse of a period other than $P_j(t-1)$.
Let $\chi_{t,s}$ denote the number of groups that have a collision for $(t,s)$.

\begin{lemma}[Visibility]
\label{lem:pulse-pairing}
For all $s,t\in[T]$ we have $\inner{g_t}{y_s}\ge\frac1{2R}\bigl(\ind{s\ge t}-\frac{\chi_{t,s}}{L}\bigr)$.
\end{lemma}

\begin{proof}
Consider a group $\gamma=(j,\ell)$, let $P=P_j(t-1)$ and $i=i_j(t-1)$, and let $\xi\in\{0,1\}$ indicate whether the group has a collision for $(t,s)$.
Let $x^+=\inner{e^+_{t,\gamma}}{y_s}$ and $x^-=\inner{e^-_{t,\gamma}}{y_s}$, which are in $\{0,1\}$.
By definition, $2RL\inner{g_t}{y_s}$ is the sum of $x^+-x^-$ over all groups.
We show that $x^+-x^-\ge-\xi$ in every group, which proves the lemma for $s<t$, and that $x^+-x^-\ge1-\xi$ in the $L$ groups of one scale if $s\ge t$.

The pulses of period $P$ have distinct coordinates.
If there is no collision, then $x^-=1$ only if pulse $i$ of period $P$ is active at time $s$.
In this case the long pulse of period $P$ is active as well, and $x^+=1$.
This proves the first inequality.

Now let $s\ge t$, so that $t-1<s$, and let $j$ be the largest scale at which $t-1$ and $s$ are in different phases.
Such a scale exists because the phases of scale $0$ have length $1$.
We first show that $P\le P_j(s)\le P+H-1$ for the period $P=P_j(t-1)$.
If $j<R-1$, then both times are in the same phase of scale $j+1$, which consists of $H$ periods of scale $j$.
If $j=R-1$, then both times are smaller than $H^{2R}$, so they are in the first $H$ periods of scale $j$.
Hence the long pulse of period $P$ is active at time $s$.
On the other hand, pulse $i$ of period $P$ has ended, because $s$ is in a later phase than $t-1$.
Therefore, $x^+=1$ and $x^-\le\xi$ in each of the $L$ groups of this scale.
Summing $x^+-x^-$ over all groups gives $2RL\inner{g_t}{y_s}\ge L-\chi_{t,s}$.
\end{proof}

\begin{lemma}[Collisions are rare]
\label{lem:collisions}
Let $\delta\in(0,1)$ and suppose that $M\ge8RH/\delta$.
Then $\Pr[\chi_{t,s}\ge\delta L]\le e^{-\delta L/2}$ for all $s,t\in[T]$.
\end{lemma}

\begin{proof}
Fix a group $\gamma=(j,\ell)$ and condition on the coordinate of $e^-_{t,\gamma}$.
Any pulse that is active at time $s$ is one of the $H+1$ pulses of period $P_j(s)$, or it is the long pulse of one of the $H-1$ preceding periods.
If such a pulse belongs to a period other than $P_j(t-1)$, then it is independent of $e^-_{t,\gamma}$, and it is assigned to the same coordinate with probability $\frac1M$.
By a union bound, the group has a collision with probability at most $\frac{2H}M\le\frac{\delta}{4R}$.
Since the $RL$ groups are independent, we get $\E[e^{\chi_{t,s}}]\le\bigl(1+(e-1)\frac{\delta}{4R}\bigr)^{RL}\le e^{\delta L/2}$, and the claim follows from Markov's inequality.
\end{proof}

The next lemma is the only place where we use that the forecaster does not know the length of a pulse before it ends.

\begin{lemma}[Hidden lengths]
\label{lem:hidden}
For every deterministic forecaster and every $t\in[T]$,
\[
\E\Bigl[\sum_v\mu_t(v)\,|\inner{g_t}{v}|\Bigr]\;\le\;\frac{1}{2\sqrt{RL}} .
\]
\end{lemma}

\begin{proof}
For a group $\gamma=(j,\ell)$ let $\zeta_\gamma(v)=\inner{e^+_{t,\gamma}-e^-_{t,\gamma}}{v}$, so that $\inner{g_t}{v}=\frac1{2RL}\sum_\gamma\zeta_\gamma(v)$.
Since $v\in[0,1]^d$, we have $|\zeta_\gamma(v)|\le1$.
Consider the operation that exchanges the coordinates of the long pulse and of pulse $i_j(t-1)$ of period $P_j(t-1)$ in group $\gamma$, and leaves everything else unchanged.
This operation preserves the distribution of the random choices in Construction~\ref{con:pulses}.
Moreover, at any time up to $t-1$, either both of these pulses are active or neither of them is.
Therefore, the operation does not change $y_1,\ldots,y_{t-1}$, and thus it does not change $\mu_t$.
On the other hand, it changes the sign of $\zeta_\gamma(v)$ for any $v$, and it does not affect $\zeta_{\gamma'}(v)$ for any other group $\gamma'$.
It follows that $\E[\sum_v\mu_t(v)\,\zeta_\gamma(v)\,\zeta_{\gamma'}(v)]=0$ for all $\gamma\ne\gamma'$.
Hence
\[
\E\Bigl[\sum_v\mu_t(v)\inner{g_t}{v}^2\Bigr]
=\frac{1}{(2RL)^2}\sum_\gamma\E\Bigl[\sum_v\mu_t(v)\,\zeta_\gamma(v)^2\Bigr]
\le\frac{RL}{(2RL)^2}=\frac{1}{4RL},
\]
and the lemma follows from Jensen's inequality.
\end{proof}

We are now ready to combine the three lemmas.

\begin{theorem}
\label{thm:pulses}
Let $\delta\in(0,1)$, let $H\ge2$ and $R\ge1$ be integers, and let $d\ge100\,R^3H\log H/\delta^3$.
For any $T<H^{2R}$ there is an oblivious adversary with outcomes in $\{0,1\}^d$ such that every forecaster for $[0,1]^d$ satisfies
\[
\E[\Cal_T]\;\ge\;(1-4\sqrt\delta)\cdot\frac{1}{2R}\cdot T .
\]
\end{theorem}

The factor $R^3$ in the condition on $d$ comes from the $R$ scales, from the number of copies $L\approx R$, and from the size $M\approx RH$ of the groups, if we ignore $\delta$ and logarithmic factors.
It leads to the term $3\log(1/\eps)$ in Theorem~\ref{thm:cube-lower}.

\begin{proof}
By Lemma~\ref{lem:easiest} it suffices to consider deterministic forecasters.
We use Construction~\ref{con:pulses} with $L=\ceil{10R\log H/\delta^2}$ and $M=\ceil{8RH/\delta}$.
Rounding increases these two numbers by less than $15\%$ and $7\%$, respectively, so we have $RLM\le d$, and clearly $M\ge H+1$.

We now verify the two assumptions of Lemma~\ref{lem:sharp} for $\lambda=\frac1{2R}$.
Property (a) follows from Lemma~\ref{lem:hidden}, because $L\ge R/\delta^2$ implies that $\frac{1}{2\sqrt{RL}}\le\frac{\delta}{2R}$.
For property (b), we have to show that the tests satisfy \eqref{eq:visible} with probability at least $1-\delta$.
By Lemma~\ref{lem:pulse-pairing}, this inequality holds if the number of collisions $\chi_{t,s}$ is smaller than $\delta L$ for all $s,t\in[T]$.
By Lemma~\ref{lem:collisions} and a union bound, this fails with probability at most
\[
T^2e^{-\delta L/2}\;\le\;\exp\Bigl(4R\log H-\frac{5R\log H}{\delta}\Bigr)\;\le\;\exp\Bigl(-\frac{R\log H}\delta\Bigr)\;\le\;\delta ,
\]
where the last step uses $R\log H\ge\log2$ and $\delta\log\frac1\delta\le\frac1e$.
The claim follows from Lemma~\ref{lem:sharp}.
\end{proof}

As for the Euclidean ball, it remains to choose the parameters.

\begin{theorem}[Lower bound for the cube]
\label{thm:cube-lower}
For every $\eta>0$ there is an $\eps_0>0$ such that for all $0<\eps<\eps_0$ and $d\ge1$,
\begin{equation}
\label{eq:cube-goal}
\log\Nr([0,1]^d,\eps)\;\ge\;\frac{(1-\eta)\log d-3\log(1/\eps)}{\eps} .
\end{equation}
This lower bound continues to hold if the adversary is restricted to outcomes in $\{0,1\}^d$, while the forecaster can still use the entire cube $[0,1]^d$ for its predictions.
The same bounds hold for $\Ns$.
\end{theorem}

Together with Theorem~\ref{thm:cube-upper}, this implies Theorem~\ref{thm:cube-main}, because $\log(1/\eps)$ is of lower order than $\log d$ if $d$ grows faster than any polynomial in $1/\eps$.

\begin{proof}
We can assume without loss of generality that $\eta<1$ and that the right-hand side of \eqref{eq:cube-goal} is positive.
Then $d>\eps^{-3/(1-\eta)}$, and in particular $d\to\infty$ as $\eps\to0$.
We apply Theorem~\ref{thm:pulses} with $\delta=(\eta/16)^2$, so that $4\sqrt\delta=\frac\eta4$.
We choose $R$ as the largest number of scales for which the average error is still larger than $\eps$, and $H$ as large as the dimension allows, that is,
\[
R=\Bigl\lceil\frac{1-\eta/4}{2\eps}\Bigr\rceil-1,\qquad
H=\floor h\quad\text{for}\quad h=\frac{\delta^3d}{100\,R^3\log d} .
\]
Since $2R<(1-\eta/4)/\eps$, the average error is at least $(1-\eta/4)/(2R)>\eps$ for any $T<H^{2R}$, and therefore $\Nr([0,1]^d,\eps)\ge H^{2R}$.

It remains to verify the assumptions of Theorem~\ref{thm:pulses} and to estimate $H^{2R}$.
For $\eps\le\frac\eta8$ we have $2R\ge\frac{1-\eta/4}\eps-2\ge\frac{1-\eta/2}{\eps}$, and in particular $R\ge1$.
Since $R\le\frac1{2\eps}$, we have $\frac h2\ge\frac{\delta^3}{25\log d}\,\eps^3d$.
The first factor is at least $d^{-\eta/4}$ for all sufficiently small $\eps$, because $d\to\infty$, and hence
\[
\log\frac h2\;\ge\;\Bigl(1-\frac\eta4\Bigr)\log d-3\log(1/\eps) .
\]
By our assumption on $d$, the right-hand side is positive.
Thus $h\ge2$, which implies that $H\ge2$ and $H\ge\frac h2$.
Moreover $H\le d$, and hence $100\,R^3H\log H/\delta^3\le d$.
We conclude that
\[
\log\Nr([0,1]^d,\eps)\;\ge\;2R\log H\;\ge\;\frac{(1-\frac\eta2)(1-\frac\eta4)\log d-3\log(1/\eps)}{\eps}\;\ge\;\frac{(1-\eta)\log d-3\log(1/\eps)}{\eps} .
\]
In Theorem~\ref{thm:pulses} all outcomes are in $\{0,1\}^d$, while the forecaster can use the entire cube for its predictions.
By Lemma~\ref{lem:easiest}, the same bounds hold for $\Ns$.
\end{proof}

\subsection{Why the Two Bounds Meet}
\label{sec:cube-meet}

To see why the lower bound meets the upper bound, we look at the algorithm in Section~\ref{sec:cube-upper} on the outcomes of Construction~\ref{con:pulses}.
Consider the two pulses that the test of round $t$ compares at some scale.
Both of them started at the beginning of the period, at most $H$ phases ago.
The first pulse is about to end: at distances between one and about $H$ phases from round $t$, it was active in the past, but it will not be active in the future.
The long pulse continues for about $H^2$ phases: at distances between about $H$ and $H^2$ phases, it will be active in the future, but it was not active in the past.
At all other distances, the past and the future of each pulse look about the same.
The weights of the algorithm are about $\frac1{(s-t)\log T}$, so both ranges of distances have a total weight of about $\frac{\log H}{\log T}=\frac1{2R}$.
Hence the prediction that the algorithm stores just before round $t$ is too large by about $\lambda$ for the first pulse and too small by about $\lambda$ for the long pulse.
This is exactly the error that the test detects, and it shows why the two bounds meet.

This also explains why random labels lose a factor of two for the cube, but not for the simplex.
In Construction~\ref{con:blocks} for the cube, only the positive part of the test detects an error of the algorithm, because the average of all labels looks the same in the past and in the future.
For the simplex, the coordinates of $y_s-v$ sum to zero, so we can add a constant to all coordinates of a test without changing its effect.
A test can therefore have the value $1$ on the labels that it uses and the value $-1$ on all other coordinates.
It then detects as much as twice the indicator vector of these labels, but its $\ell_\infty$ norm is only $1$.
This is why randomly labeled trees are sufficient for the sharp constant \citep{zou2026ordered}.
\section{An Optimal Algorithm for the Euclidean Ball}
\label{sec:optimal-algorithm}

The bounds in Theorems~\ref{thm:ball-upper} and~\ref{thm:ball-lower} agree up to lower-order terms as $T\to\infty$ if the dimension is sufficiently high.
In this section, we determine the optimal calibration error for every fixed number of rounds in high dimensions, and we show that Algorithm~\ref{alg:replay} with the best weights achieves it.
This proves Theorem~\ref{thm:algorithm-main}.
We then use this result to prove the first part of Theorem~\ref{thm:ball-main}, which determines the number of rounds up to a constant factor, and finally we also determine the constant factor.

\subsection{The Optimal Error for a Fixed Number of Rounds}
\label{sec:fixed-rounds}

For a fixed number of rounds, the weights in \eqref{eq:ball-weights} are in general not optimal.
For $T=2$, for example, the algorithm with these weights always predicts $0$, because $A_{11}=0$, so its error is $2$ if $y_1=y_2$ is a unit vector.
We will see a better forecaster at the end of Section~\ref{sec:sampling}.
We therefore consider Algorithm~\ref{alg:replay} with arbitrary weights, but with the same default prediction and the same projection as in Section~\ref{sec:ball-upper}.

The optimal error is given by a factorization problem that is similar to the one in Section~\ref{sec:ball-meet}, but now the inner products $\inner{g_t}{y_s}$ with $t\le s$ only have to be at least $\lambda_s$, and we maximize the sum of the numbers $\lambda_s$.
For any $T\ge1$, let
\begin{equation}
\label{eq:phi}
\Phi_T\;=\;\max\,\sum_{s=1}^{T}\,\min_{t\le s}\,\inner{g_t}{y_s} ,
\end{equation}
where the maximum is over all vectors $y_1,\ldots,y_T$ and $g_1,\ldots,g_T$ of norm at most $1$ in some Euclidean space that satisfy $\inner{g_t}{y_s}=0$ for all $s<t$.

\begin{theorem}[Optimal algorithm for the Euclidean ball]
\label{thm:any-horizon}
There is an absolute constant $C>0$ such that the following holds for any number of rounds $T\ge1$.
\begin{enumerate}[label=(\alph*),nosep]
\item For a suitable choice of the weights, which does not depend on $d$, Algorithm~\ref{alg:replay} satisfies $\Cal_T\le\Phi_T$ for every sequence of outcomes in $\ball2$.
\item For any $\eta\in(0,1]$ and $d\ge\frac{C}{\eta^2}\log\frac{2T}{\eta}$, there is an oblivious adversary such that every forecaster for $\ball2$ satisfies $\E[\Cal_T]\ge\Phi_T-\eta T$.
\end{enumerate}
\end{theorem}

Hence the minimax optimal calibration error for $T$ rounds converges to $\Phi_T$ as $d\to\infty$.
Note that \eqref{eq:phi} is a semidefinite program in the Gram matrix of the $2T$ vectors.
The best weights are the solution of the dual program, where $A_{s,t-1}$ is the multiplier of the constraint on $\inner{g_t}{y_s}$, and $A_{s0}$ is the mass on the default prediction.

The theorem also determines the exact number of rounds in high dimensions.

\begin{corollary}[Exact number of rounds]
\label{cor:exact-rounds}
For any $\eps>0$ and all sufficiently large $d$, we have
\[
\Nr(\ball2,\eps)\;=\;\min\{T\ge1:\Phi_T\le\eps T\} .
\]
\end{corollary}

\begin{proof}
The minimum exists because $\Phi_T/T\to0$ as $T\to\infty$, which follows from Theorem~\ref{thm:ball-upper} and part (b) of Theorem~\ref{thm:any-horizon}.
This number of rounds is sufficient in every dimension by part (a) of Theorem~\ref{thm:any-horizon}.
For each of the finitely many smaller $T$, we have $\Phi_T>\eps T$, so part (b) with a sufficiently small $\eta$ shows that $T$ rounds are not sufficient if $d$ is sufficiently large.
\end{proof}

In this corollary, the required dimension depends on how close the numbers $\Phi_T/T$ for these smaller $T$ are to $\eps$.
If we allow a constant factor in the number of rounds, then $d\ge C/\eps^5$ is always sufficient (Theorem~\ref{thm:ball-factor}).

By Lemma~\ref{lem:easiest}, part (b) of the theorem also holds for sampled predictions.
Part (a) does not, as we will see at the end of Section~\ref{sec:sampling}.

The two parts of Theorem~\ref{thm:any-horizon} meet because of the orthogonality condition in \eqref{eq:phi}.
For the algorithm, this condition comes from the fact that the weights $A_{st}$ with $s\le t$ can be arbitrary numbers.
For the adversary, it is what allows us to hide the test of round $t$ from a forecaster who has seen the outcomes before this round.
We now prove the two parts.

\subsection{Proof of Part (a): The Best Weights}
\label{sec:best-weights}

We write the norms in Lemma~\ref{lem:replay} as inner products with tests.
Then the bound is linear in the weights of the algorithm, and it is also linear in the numbers $\inner{g_t}{y_s}$.
The minimax theorem therefore allows us to choose the weights after the outcomes and the tests.

\begin{proof}[Proof of part (a) of Theorem~\ref{thm:any-horizon}]
We use Algorithm~\ref{alg:replay} with the default prediction $u_0=0$ and the nearest-point projection onto $\ball2$.
Let $A_{s0}=1-\sum_{t=1}^{s-1}A_{st}$ be the mass on $u_0$ in round $s$.
The prediction $u_T$ is never used, so we can set $A_{sT}=0$ for all $s$.
Let $a_{st}=A_{s,t-1}$ for $s,t\in[T]$, which describes the prediction $u_{t-1}$ that is available from round $t$ on: for $t\le s$, it is the mass on this prediction in round $s$, and for $t>s$, it determines the weight of the past outcome $y_s$ in this prediction.
By Lemma~\ref{lem:replay}, the calibration error is then at most
\begin{equation}
\label{eq:pairing}
\sum_{t=1}^{T}\Bignorm{\sum_{s=1}^{T}a_{st}\,y_s}_2
\;=\;\max_{g_1,\ldots,g_T\in\ball2}\;\sum_{s=1}^{T}\sum_{t=1}^{T}a_{st}\,\inner{g_t}{y_s} .
\end{equation}

Let $\mathcal A$ be the set of all real matrices $a=(a_{st})_{s,t\in[T]}$ for which the entries with $t\le s$ are nonnegative and add up to $1$ in every row $s$.
There is no condition on the entries with $t>s$.
Let $\mathcal G$ be the set of all matrices $G=(\inner{g_t}{y_s})_{s,t\in[T]}$ for vectors $y_1,\ldots,y_T$ and $g_1,\ldots,g_T$ of norm at most $1$ in some Euclidean space.
We can assume that this space is $\R^{2T}$, since there are only $2T$ vectors, and hence $\mathcal G$ is compact.
Moreover, $\mathcal G$ is convex: if the matrices $G$ and $G'$ belong to the vectors $y_s,g_t$ and $y'_s,g'_t$, then for any $\theta\in[0,1]$, the matrix $\theta G+(1-\theta)G'$ belongs to the vectors $(\sqrt\theta\,y_s,\sqrt{1-\theta}\,y'_s)$ and $(\sqrt\theta\,g_t,\sqrt{1-\theta}\,g'_t)$.
The set $\mathcal A$ is convex as well, and the double sum in \eqref{eq:pairing} is linear in the weights and linear in the inner products, so the minimax theorem of \citet{sion1958general} implies that
\[
\inf_{a\in\mathcal A}\,\max_{G\in\mathcal G}\,\sum_{s,t=1}^{T}a_{st}\,G_{st}
\;=\;\max_{G\in\mathcal G}\,\inf_{a\in\mathcal A}\,\sum_{s,t=1}^{T}a_{st}\,G_{st} .
\]

We first evaluate the right-hand side.
If $G_{st}\ne0$ for some $s<t$, then the infimum over $a$ is $-\infty$, because the entry $a_{st}$ can be any real number.
Otherwise, it is optimal to put the entire mass of every round $s$ on the smallest number $G_{st}$ with $t\le s$, so the infimum is $\sum_s\min_{t\le s}G_{st}$.
The maximum over all such matrices $G$ is $\Phi_T$ by definition.

It remains to show that the infimum on the left-hand side is attained.
The maximum over $G\in\mathcal G$ is a continuous function of $a$, and it is at least $|a_{st}|$ for all $s,t\in[T]$, as we can see by choosing a unit vector $y_s=\pm g_t$ and setting all other vectors to zero.
Therefore, it suffices to consider matrices $a$ in a compact set, and the infimum is attained.
The corresponding weights satisfy \eqref{eq:weights}, and for these weights, \eqref{eq:pairing} is at most $\Phi_T$ for all $d\ge1$ and all outcomes in $\ball2$.
\end{proof}

\subsection{Proof of Part (b): Hiding the Tests}
\label{sec:any-horizon}

The adversary takes optimal vectors in \eqref{eq:phi} and multiplies them by a random matrix with entries $\pm1/\sqrt d$, which approximately preserves their inner products if $d$ is large.
In suitable coordinates, the test of round $t$ and the outcomes before this round use different columns of the random matrix, so the test is hidden from the forecaster.

\begin{proof}[Proof of part (b) of Theorem~\ref{thm:any-horizon}]
Let $y_1,\ldots,y_T$ and $g_1,\ldots,g_T$ be vectors that attain the maximum in \eqref{eq:phi}, and let $\lambda_s=\min_{t\le s}\inner{g_t}{y_s}\le1$, so that $\Phi_T=\sum_s\lambda_s$.
To distinguish these vectors from the outcomes that the adversary will play, we refer to them as the \emph{original} vectors.
We first choose suitable coordinates.
By the Gram--Schmidt process, the span of $y_1,\ldots,y_T$ has an orthonormal basis such that for every $t\in[T]$, the vectors $y_1,\ldots,y_{t-1}$ have the same span as the first $n_t$ basis vectors for some $n_t<t$.
We replace every test by its orthogonal projection onto the span of $y_1,\ldots,y_T$, which does not increase its norm and does not change the inner products in \eqref{eq:phi}.
Then we write all vectors in this basis, so that they are elements of $\R^n$ for some $n\le T$.
The original vectors $y_1,\ldots,y_{t-1}$ are zero outside of the first $n_t$ coordinates, whereas $g_t$ is zero in these coordinates, because it is orthogonal to $y_1,\ldots,y_{t-1}$.

\emph{The adversary.}
Let $\delta=\eta/4$, and let $Q\in\R^{d\times n}$ be a random matrix whose entries are independent and uniform in $\{\pm1/\sqrt d\}$.
For $x\in\R^n$, we define $\hat x=(1+\delta)^{-1/2}\,Qx$ if this vector has norm at most $1$, and $\hat x=0$ otherwise.
The adversary plays the outcomes $\hat y_s$, and we use the tests $\hat g_t$.

\emph{Inner products.}
By \citet[Lemma 5]{achlioptas2001database}, applied to the unit vector $x/\norm x_2$ with relative error $\delta/4$, there is an absolute constant $c>0$ such that any fixed $x\in\R^n$ with $\norm x_2\le2$ satisfies $\bigl|\norm{Qx}_2^2-\norm x_2^2\bigr|\le\delta$ with probability at least $1-2e^{-cd\delta^2}$.
Let $\mathcal E$ be the event that this inequality holds for the vectors $y_s$, $g_t$, $g_t+y_s$ and $g_t-y_s$ for all $s,t\in[T]$, which has probability at least $1-8T^2e^{-cd\delta^2}$.
In this event, the vectors $(1+\delta)^{-1/2}\,Qy_s$ and $(1+\delta)^{-1/2}\,Qg_t$ have norm at most $1$, and the identity $4\inner{x}{x'}=\norm{x+x'}_2^2-\norm{x-x'}_2^2$ implies that
\begin{equation}
\label{eq:projected}
\inner{\hat g_t}{\hat y_s}\;\ge\;\frac{\inner{g_t}{y_s}-\delta/2}{1+\delta}\;\ge\;\inner{g_t}{y_s}-2\delta\qquad\text{for all } s,t\in[T] .
\end{equation}

\emph{Hidden tests.}
By Lemma~\ref{lem:easiest}, it suffices to consider a deterministic forecaster.
The forecaster only gains something if it uses a prediction $v$ in a round $t$ in which $\inner{\hat g_t}{v}$ is large.
We show that this rarely happens.
The outcomes before round $t$, and hence $\mu_t$, only depend on the first $n_t$ columns of $Q$, whereas $\hat g_t$ only depends on the other columns.
We condition on the first $n_t$ columns and fix a prediction $v\in\ball2$.
Then $\inner{Qg_t}{v}$ is a sum of independent random variables with expectation zero, and by Hoeffding's inequality it is larger than $\delta$ with probability at most $e^{-d\delta^2/2}$.
The same is true for $\inner{\hat g_t}{v}$, because $\hat g_t$ is equal to $(1+\delta)^{-1/2}\,Qg_t$ or to zero.
Therefore, the random variable
\[
X\;=\;\sum_{t=1}^{T}\sum_v\mu_t(v)\,\ind{\inner{\hat g_t}{v}>\delta}
\]
satisfies $\E[X]\le Te^{-d\delta^2/2}$.

\emph{The calibration error.}
Suppose that $\mathcal E$ occurs, and fix a prediction $v$ with weights $w_s=\mu_s(v)$.
We test $v$ with $\hat g_t$, where $t$ is the first round with $w_t>0$ and $\inner{\hat g_t}{v}\le\delta$.
The same choice of a test appears in the proof of \citet[Proposition 5]{zou2026ordered}.
By \eqref{eq:projected}, the inner product $\inner{\hat g_t}{\hat y_s}$ is at least $\lambda_s-2\delta$ for $s\ge t$ and at least $-2\delta$ for $s<t$, so we get
\[
\Bignorm{\sum_{s=1}^{T}w_s(\hat y_s-v)}_2\;\ge\;\sum_{s=1}^{T}w_s\,\inner{\hat g_t}{\hat y_s-v}\;\ge\;\sum_{s\ge t}w_s\lambda_s-3\delta\sum_{s=1}^{T}w_s .
\]
In every round $s<t$ with $w_s>0$, we have $\inner{\hat g_s}{v}>\delta$.
Since $\lambda_s\le1$, it follows that
\[
\Bignorm{\sum_{s=1}^{T}w_s(\hat y_s-v)}_2\;\ge\;\sum_{s=1}^{T}w_s\,\bigl(\lambda_s-3\delta-\ind{\inner{\hat g_s}{v}>\delta}\bigr) .
\]
This is also true if there is no such round $t$, because the right-hand side is then at most zero.

Summing over $v$ gives $\Cal_T\ge\Phi_T-3\delta T-X$ in the event $\mathcal E$.
Outside of $\mathcal E$, this bound is violated by at most $T$, because $\Cal_T\ge0$ and $\Phi_T\le T$.
Taking expectations, we get
\[
\E[\Cal_T]\;\ge\;\Phi_T-3\delta T-Te^{-d\delta^2/2}-8T^3e^{-cd\delta^2} .
\]
The condition on $d$ implies that $d\delta^2\ge\frac C{16}\log\frac{2T}\eta$, so the last two terms add up to at most $\delta T$ if the constant $C$ is sufficiently large.
Since $4\delta=\eta$, this proves part (b).
\end{proof}

This argument can hide any tests that satisfy the orthogonality condition, but it needs more dimensions than Construction~\ref{con:blocks}.
To obtain the leading constant $\pi$ from part (b), we have to choose $\eta=o(1/\log T)$, which requires that $d$ grows faster than $\log^3T$, compared with $\log^2T$ in Theorem~\ref{thm:ball-lower}.

\subsection{The Number of Rounds up to a Constant Factor}
\label{sec:constant-factor}

We now prove the first part of Theorem~\ref{thm:ball-main}.
Theorem~\ref{thm:ball-lower} is not sufficient for this purpose: the bound in this theorem is larger than $\eps T$ only if $\log T<R\log K<\frac\pi\eps-5R$.
To reach $\log T\ge\frac\pi\eps-O(1)$, the number of scales $R$ would thus have to be a constant, and then $K$ and the dimension are exponential in $1/\eps$.
We therefore use the weights in \eqref{eq:alpha} at a single scale, where every block consists of a single round and has its own coordinate, and we rely on the random matrix in the proof of Theorem~\ref{thm:any-horizon} to save dimensions.

Let $e_1,\ldots,e_T$ be the standard unit vectors in $\R^T$, let $\nu^2=\sum_{k=0}^{T-1}\alpha_k^2$, and let
\[
y_s\;=\;\frac1\nu\sum_{r=1}^{s}\alpha_{s-r}\,e_r
\qquad\text{and}\qquad
g_t\;=\;\frac1\nu\sum_{r=t}^{T}\alpha_{r-t}\,e_r .
\]
These vectors have norm at most $1$, and by \eqref{eq:conv} the inner product $\inner{g_t}{y_s}$ is $1/\nu^2$ for $t\le s$ and $0$ for $s<t$.
Hence $\Phi_T\ge T/\nu^2$, and \eqref{eq:alpha-sum} with $K=T+1$ implies the first inequality in
\begin{equation}
\label{eq:phi-bounds}
\frac{\pi T}{\log(T+1)+5}\;\le\;\Phi_T\;\le\;\frac{\pi T}{\log(T+1)} .
\end{equation}
The second inequality holds for all $T\ge23$, and it follows from Theorem~\ref{thm:ball-upper} and part (b) of Theorem~\ref{thm:any-horizon} as $d\to\infty$.
Thus we know $\Phi_T$ up to an additive constant in the denominator, and this is sufficient for our purpose.

\begin{theorem}[Number of rounds up to a constant factor]
\label{thm:ball-factor}
There is an absolute constant $C>0$ such that for all $\eps\in(0,1]$ and $d\ge C/\eps^5$,
\[
e^{\pi/\eps-9}\;\le\;\Nr(\ball2,\eps)\;\le\;e^{\pi/\eps} .
\]
The lower bound also holds for $\Ns(\ball2,\eps)$.
\end{theorem}

\begin{proof}
The upper bound is part of Theorem~\ref{thm:ball-upper}.
For the lower bound, we can assume that $\eps<\pi/9$, since otherwise $e^{\pi/\eps-9}\le1$.
We consider any number of rounds $T<e^{\pi/\eps-9}$.
Since $T+1\le2T$, we have $\log(T+1)+5<\frac\pi\eps-4+\log2<\frac\pi\eps-\pi$, and \eqref{eq:phi-bounds} implies that
\[
\frac{\Phi_T}T\;\ge\;\frac{\pi}{\log(T+1)+5}\;>\;\frac{\pi}{\pi/\eps-\pi}\;=\;\frac{\eps}{1-\eps}\;\ge\;\eps+\eps^2 .
\]
We apply part (b) of Theorem~\ref{thm:any-horizon} with $\eta=\eps^2$.
The condition on $d$ is satisfied if $C$ is sufficiently large, because $\log\frac{2T}{\eps^2}=O(1/\eps)$.
Thus there is an oblivious adversary such that the average error of every forecaster is at least $\Phi_T/T-\eps^2>\eps$, and therefore $\Nr(\ball2,\eps)\ge e^{\pi/\eps-9}$.
By Lemma~\ref{lem:easiest}, the same bound holds for $\Ns(\ball2,\eps)$.
\end{proof}

\subsection{The Constant Factor}
\label{sec:ball-constant}

The two bounds in Theorem~\ref{thm:ball-factor} differ by a factor of $e^9$.
If the dimension grows slightly faster, we can also determine the constant factor.

\begin{theorem}[Constant factor for the Euclidean ball]
\label{thm:ball-constant}
If $d$ grows faster than $1/\eps^5$ as $\eps\to0$, then
\[
\Nr(\ball2,\eps)\;=\;\Bigl(\frac{\pi e^{-\gamma}}{16}+o(1)\Bigr)\,e^{\pi/\eps} ,
\]
where $\gamma=0.577\ldots$ is Euler's constant.
The lower bound also holds for $\Ns(\ball2,\eps)$.
\end{theorem}

The constant is $0.110\ldots$, so the upper bound $e^{\pi/\eps}$ is about nine times the optimal number of rounds.
By Theorem~\ref{thm:any-horizon}, it suffices to determine $\Phi_T$ more precisely than in \eqref{eq:phi-bounds}.
In Appendix~\ref{sec:phi-constant}, we show that $T/\Phi_T$ is equal to the average singular value of the lower triangular all-ones matrix of size $T\times T$, up to an error of $o(1)$.
These singular values are known explicitly, and we get
\begin{equation}
\label{eq:phi-constant}
\Phi_T\;=\;\frac{\pi T}{\log T+\gamma+\log\frac{16}\pi+o(1)} .
\end{equation}
The number $T/\Phi_T$ is at most the factorization norm of this matrix, which we discussed in Section~\ref{sec:ball-meet}, and our proof shows that the two numbers only differ by $o(1)$.
This norm is important in differential privacy.
In concurrent work, \citet{henzinger2026tight} proved that it is equal to $\frac1\pi\bigl(\log T+\gamma+\log\frac{16}\pi\bigr)+o(1)$, which implies the lower bound on $\Phi_T$ in \eqref{eq:phi-constant}.
The lower bound on this norm was proved before by \citet{henzinger2026normalized}.
However, these results do not imply the upper bound on $\Phi_T$, because the minimum in \eqref{eq:phi} can be different for every round $s$.
\section{Sampled Predictions}
\label{sec:sampling}

In this section, we consider the sampled game, where the forecaster has to commit to a single random prediction in every round.
This causes an additional random error, but we show that it only increases our upper bounds for the cube and the Euclidean ball by a factor that is polynomial in $1/\eps$ and $\log d$.
For the Euclidean ball in high dimensions, we show that the optimal factor is of order $1/\eps^3$, which proves Theorem~\ref{thm:sampled-main}.
At the end of the section, we give an example with only two rounds for which the two versions of the problem are already different.

\begin{theorem}[Sampled predictions for the cube]
\label{thm:sampled}
There is an absolute constant $C>0$ such that for all $d\ge1$ and $\eps\in(0,1]$,
\[
\Ns([0,1]^d,\eps)\;\le\;\frac{C\log^3(50d)}{\eps^4}\,(50d)^{1/\eps} .
\]
\end{theorem}

\begin{theorem}[Sampled predictions for the Euclidean ball]
\label{thm:sampled-ball}
There is an absolute constant $C>0$ such that for all $\eps\in(0,1]$ and $d\ge C/\eps^5$,
\[
\frac{1}{C\eps^3}\,e^{\pi/\eps}\;\le\;\Ns(\ball2,\eps)\;\le\;\frac{C}{\eps^3}\,e^{\pi/\eps} .
\]
The upper bound holds for all $d\ge1$.
\end{theorem}

Recall that our lower bounds for announced distributions hold for the sampled game as well by Lemma~\ref{lem:easiest}.
Therefore, Theorem~\ref{thm:cube-main} and the second part of Theorem~\ref{thm:ball-main} remain true if we replace $\Nr$ by $\Ns$.
In contrast, Theorem~\ref{thm:sampled-ball} shows that the first part of Theorem~\ref{thm:ball-main} changes: for $d\ge C/\eps^5$, sampling increases the optimal number of rounds for the Euclidean ball by a factor of $\Theta(1/\eps^3)$.

We explained the ideas behind Theorem~\ref{thm:sampled-ball} in Section~\ref{sec:overview}, and we prove it in Appendix~\ref{sec:sampled-ball}.
To prove Theorem~\ref{thm:sampled}, we follow the approach of \citet[Appendix A]{fishelson2026harmonic} and repeat every distribution in a block of consecutive rounds, so that the number of rounds is multiplied by the length of the blocks.
\citet{zou2026ordered} used the same approach to preserve the leading constant for the simplex.

\begin{construction}[Repetition]
\label{con:repeat}
Let $S\ge1$ be an integer and let $F$ be a deterministic forecaster for $n$ rounds in the game with announced distributions.
The \emph{repeated forecaster} plays $T=nS$ rounds of the sampled game, which are divided into $n$ blocks of $S$ consecutive rounds.
In each round of block $j$, it draws a fresh prediction from the distribution that $F$ announces in round $j$.
After block $j$, it computes the average $\bar y_j$ of the $S$ outcomes in this block, and gives $\bar y_j$ to $F$ as the outcome of round $j$.
\end{construction}

Note that $\bar y_j\in Y$ because $Y$ is convex.
The following lemma bounds the additional error that is caused by the sampling.
The random errors of different draws mostly cancel if every prediction is drawn many times, and we therefore assume that $F$ uses at most $n$ different predictions.
Algorithm~\ref{alg:replay} has this property, because in $n$ rounds it only uses the default prediction and the predictions that it stores in the first $n-1$ rounds.
\citet[Theorem A.2]{fishelson2026harmonic} prove such a bound for their algorithm using the Euclidean norm.
For the cube, we obtain shorter blocks if we use an $\ell_r$ norm with $r\approx\log d$ instead, because the Euclidean diameter of the cube is $\sqrt d$, whereas its diameter in this norm is at most a constant.

\begin{lemma}
\label{lem:repeat}
Let $2\le r<\infty$, and suppose that $\norm x\le\norm x_r$ for all $x\in\R^d$ and that $\norm{y-y'}_r\le D$ for all $y,y'\in Y$.
Let $F$ be a deterministic forecaster for $n$ rounds, and suppose that it uses at most $n$ different predictions and satisfies $\Cal_n\le\Gamma$ for every sequence of outcomes in $Y$.
Then the repeated forecaster satisfies
\[
\E[\SCal_T]\;\le\;S\,\Gamma+D\,T\sqrt{\frac{2(r-1)}S}
\]
against every adaptive adversary.
\end{lemma}

\begin{proof}
For a round $t\in[T]$, let $j(t)$ denote the block that contains $t$, so that $v_t$ is drawn from the distribution $\mu_{j(t)}$ that $F$ announces in round $j(t)$.
For any prediction $v$, the vector
\[
\Xi_t(v)=\sum_{s=1}^{t}\bigl(\ind{v_s=v}-\mu_{j(s)}(v)\bigr)(y_s-v)
\]
compares the predictions that were drawn in the first $t$ rounds with their distributions.
Since the distribution is the same in all $S$ rounds of a block, we have $\sum_{t=1}^{T}\mu_{j(t)}(v)(y_t-v)=S\sum_{j=1}^{n}\mu_j(v)(\bar y_j-v)$, and therefore
\begin{equation}
\label{eq:split}
\SCal_T=\sum_v\Bignorm{\sum_{t=1}^{T}\ind{v_t=v}(y_t-v)}
\;\le\;S\sum_v\Bignorm{\sum_{j=1}^{n}\mu_j(v)(\bar y_j-v)}+\sum_v\norm{\Xi_T(v)} .
\end{equation}
The first term on the right-hand side is $S$ times the calibration error of $F$ on the outcomes $\bar y_1,\ldots,\bar y_n$, which is at most $S\,\Gamma$.

To bound the second term, we use the potential $\sum_v\norm{\Xi_t(v)}_r^2$.
Since the adversary chooses $y_t$ without seeing $v_t$, we can assume that $v_t$ is drawn after $y_t$ has been chosen.
We condition on everything that happens before this draw.
For any prediction $v$, the indicator $\ind{v_t=v}$ then has expectation $a=\mu_{j(t)}(v)$, and its variance is at most $a$.
We apply part (i) of Lemma~\ref{lem:martingale} to $x=\Xi_{t-1}(v)$ and $\xi=(\ind{v_t=v}-a)(y_t-v)$, so that $\Xi_t(v)=x+\xi$.
It shows that the conditional expectation of $\norm{\Xi_t(v)}_r^2$ is at most $\norm{\Xi_{t-1}(v)}_r^2+2(r-1)D^2a$.
Summing over all $v$ shows that the expected potential increases by at most $2(r-1)D^2$ in every round, so it is at most $2(r-1)D^2T$ at the end.
Since $F$ uses at most $n$ different predictions, at most $n$ of the vectors $\Xi_T(v)$ are nonzero.
By the Cauchy--Schwarz inequality and Jensen's inequality, we conclude that
\[
\E\Bigl[\sum_v\norm{\Xi_T(v)}\Bigr]
\;\le\;\Bigl(n\,\E\Bigl[\sum_v\norm{\Xi_T(v)}_r^2\Bigr]\Bigr)^{1/2}
\;\le\;D\sqrt{2(r-1)\,nT}\;=\;D\,T\sqrt{\frac{2(r-1)}S} .\qedhere
\]
\end{proof}

\begin{proof}[Proof of Theorem~\ref{thm:sampled}]
Let $L=\log(50d)$.
We allow an additional error of $\Delta=\frac{\eps^2}{2L}$ for the sampling, and an average error of $\eps-\Delta$ for the forecaster $F$.
By Theorem~\ref{thm:cube-upper}, Algorithm~\ref{alg:replay} achieves this error for some number of rounds $n$ with $\log n\le\frac L{\eps-\Delta}$.
Since $\Delta\le\frac\eps2$, we have $\frac{L}{\eps-\Delta}=\frac L\eps+\frac{L\Delta}{\eps(\eps-\Delta)}\le\frac L\eps+1$.

We apply Lemma~\ref{lem:repeat} with $r=\max\{2,\log d\}$ and $D=e$.
This is possible because for any $x\in\R^d$, we have $\norm x_\infty\le\norm x_r\le d^{1/r}\norm x_\infty\le e\norm x_\infty$.
We let $S=\ceil{2(r-1)D^2/\Delta^2}$, so that the additional error in Lemma~\ref{lem:repeat} is at most $\Delta T$.
Hence the repeated forecaster has an average error of at most $\eps$, and its number of rounds is $nS\le e^{L/\eps+1}S$.
Since $r=O(L)$ and $S=O(rL^2/\eps^4)$, this implies the claimed bound.
\end{proof}

\paragraph{Two rounds.}
The difference between the two versions of the problem is already visible for two rounds.
In the sampled game, the forecaster has to choose between two options.
It can repeat a prediction, so that the errors of different rounds may cancel, or it can adapt its prediction to the past outcomes.
With announced distributions, it can combine both.

Suppose that $T=2$ and that $d$ is large.
Let $(w,w')$ be a uniformly random pair of orthogonal unit vectors, and let the adversary play $y_1=w$ and $y_2=\frac35w+\frac45w'$.
The forecaster does not know $w$ and $w'$ before the first round, and it does not know $w'$ before the second round.
Hence the inner products of the first prediction with $w$ and $w'$ and of the second prediction with $w'$ have an expected absolute value of at most $1/\sqrt{d-1}$, because $\E[\inner{w}{v}^2]=\frac1d\norm v_2^2$ for a uniformly random unit vector $w$.
Let $\xi$ be the sum of these three absolute values.
If the forecaster makes the same prediction in both rounds, then we use the test $\frac1{\sqrt5}(2w+w')$, which has the same direction as $y_1+y_2$, and the calibration error is at least $\norm{y_1+y_2}_2-2\xi=\frac4{\sqrt5}-2\xi$.
If it makes two different predictions, then we test the first one with $w$ and the second one with $w'$, and the calibration error is at least $1+\frac45-\xi$.
Thus the calibration error is always at least $\frac4{\sqrt5}-2\xi$, and its expectation is larger than $1.78$ if $d$ is sufficiently large.

Now consider announced distributions.
Suppose that the forecaster predicts $0$ in the first round, and that it puts mass $\frac12$ on each of $0$ and $\frac35y_1$ in the second round.
Then its calibration error is at most $a+b$ for $a=\norm{y_1+\frac12y_2}_2$ and $b=\frac12\norm{y_2-\frac35y_1}_2$.
By the Cauchy--Schwarz inequality, we have
\[
(a+b)^2\;\le\;\Bigl(\frac{10}3+1\Bigr)\Bigl(\frac3{10}\,a^2+b^2\Bigr)\;=\;\frac{13}3\Bigl(\frac{39}{100}\norm{y_1}_2^2+\frac{13}{40}\norm{y_2}_2^2\Bigr)\;<\;3.1\;<\;1.77^2
\]
for any outcomes $y_1,y_2\in\ball2$, where the weights are chosen such that the terms $\pm\frac3{10}\inner{y_1}{y_2}$ from the two squares cancel.
By part (b) of Theorem~\ref{thm:any-horizon}, this implies that $\Phi_2<1.77$, so part (a) of this theorem does not hold for sampled predictions.
\section{Discussion}
\label{sec:discussion}

We determined the optimal number of rounds for online calibration in high dimensions, including the leading constant in the exponent, for both the Euclidean ball and the cube.
For the Euclidean ball in sufficiently high dimensions, we even determined the constant factor, and we showed that a simple variant of the algorithm of \citet{fishelson2026harmonic} is optimal among all algorithms.
The lower bounds rely on two new constructions of hard sequences: for the Euclidean ball, we use the same weights for the outcomes and for the tests, and for the cube, we hide from the forecaster how long each event will last.
We also showed that sampling the predictions increases the optimal number of rounds for the Euclidean ball in high dimensions by a factor of $\Theta(1/\eps^3)$, where the lower bound uses an adversary that reacts to the past predictions.

Our results show that calibration in high dimensions requires a number of rounds that is exponential in $1/\eps$, no matter which algorithm is used.
On the other hand, calibration is often stronger than what is needed for good decisions \citep{kleinberg2023ucalibration,hu2024predict}.
For example, \citet{noarov2025high} give an online algorithm whose predictions are unbiased with respect to a given collection of conditioning events.
These events can be chosen for the decision problems at hand, and the number of rounds only depends logarithmically on the dimension and on the size of the collection.
Our lower bounds are thus a further reason to use such guarantees in high dimensions.
\paragraph{Use of AI tools.}
The author used Anthropic's Claude and OpenAI's Codex extensively in this work: to develop ideas and proofs, to formalize the proofs in Lean, and to draft and revise the text.
The author takes full responsibility for the content of the paper.
\bibliographystyle{plainnat}
\bibliography{references}

\begin{thebibliography}{61}
\providecommand{\natexlab}[1]{#1}
\providecommand{\url}[1]{\texttt{#1}}
\expandafter\ifx\csname urlstyle\endcsname\relax
  \providecommand{\doi}[1]{doi: #1}\else
  \providecommand{\doi}{doi: \begingroup \urlstyle{rm}\Url}\fi

\bibitem[Abernethy and Mannor(2011)]{abernethy2011does}
Jacob Abernethy and Shie Mannor.
\newblock Does an efficient calibrated forecasting strategy exist?
\newblock In \emph{Proceedings of the 24th Annual Conference on Learning Theory
  (COLT)}, volume~19 of \emph{Proceedings of Machine Learning Research}, pages
  809--812, 2011.

\bibitem[Achlioptas(2001)]{achlioptas2001database}
Dimitris Achlioptas.
\newblock Database-friendly random projections.
\newblock In \emph{Proceedings of the 20th ACM SIGMOD-SIGACT-SIGART Symposium
  on Principles of Database Systems (PODS)}, pages 274--281, 2001.

\bibitem[Arunachaleswaran et~al.(2025)Arunachaleswaran, Collina, Roth, and
  Shi]{arunachaleswaran2025elementary}
Eshwar~Ram Arunachaleswaran, Natalie Collina, Aaron Roth, and Mirah Shi.
\newblock An elementary predictor obtaining {$2\sqrt{T}+1$} distance to
  calibration.
\newblock In \emph{Proceedings of the 2025 Annual ACM-SIAM Symposium on
  Discrete Algorithms (SODA)}, pages 1366--1370, 2025.

\bibitem[Bairaktari et~al.(2026)Bairaktari, Hu, Nguyen, and
  Ullman]{bairaktari2026testable}
Konstantina Bairaktari, Lunjia Hu, Huy~L. Nguyen, and Jonathan Ullman.
\newblock Testable and actionable calibration for full swap regret.
\newblock In \emph{Advances in Neural Information Processing Systems
  (NeurIPS)}, 2026.
\newblock \href{https://arxiv.org/abs/2605.17749}{arXiv:2605.17749}.

\bibitem[Ball et~al.(1994)Ball, Carlen, and Lieb]{ball1994sharp}
Keith Ball, Eric~A. Carlen, and Elliott~H. Lieb.
\newblock Sharp uniform convexity and smoothness inequalities for trace norms.
\newblock \emph{Inventiones Mathematicae}, 115:\penalty0 463--482, 1994.

\bibitem[Bennett(1977)]{bennett1977schur}
Grahame Bennett.
\newblock Schur multipliers.
\newblock \emph{Duke Mathematical Journal}, 44\penalty0 (3):\penalty0 603--639,
  1977.

\bibitem[B{\l}asiok et~al.(2023)B{\l}asiok, Gopalan, Hu, and
  Nakkiran]{blasiok2023unifying}
Jaros{\l}aw B{\l}asiok, Parikshit Gopalan, Lunjia Hu, and Preetum Nakkiran.
\newblock A unifying theory of distance from calibration.
\newblock In \emph{Proceedings of the 55th Annual ACM Symposium on Theory of
  Computing (STOC)}, pages 1727--1740, 2023.

\bibitem[Boole(1857)]{boole1857comparison}
George Boole.
\newblock On the comparison of transcendents, with certain applications to the
  theory of definite integrals.
\newblock \emph{Philosophical Transactions of the Royal Society of London},
  147:\penalty0 745--803, 1857.

\bibitem[Chen(2026)]{chen2026narrowing}
Ethan Chen.
\newblock Narrowing the sequential calibration gap from both sides.
\newblock \href{https://arxiv.org/abs/2612.20611}{arXiv:2612.20611}, 2026.

\bibitem[Dagan et~al.(2024)Dagan, Daskalakis, Fishelson, and
  Golowich]{dagan2024external}
Yuval Dagan, Constantinos Daskalakis, Maxwell Fishelson, and Noah Golowich.
\newblock From external to swap regret 2.0: An efficient reduction for large
  action spaces.
\newblock In \emph{Proceedings of the 56th Annual ACM Symposium on Theory of
  Computing (STOC)}, pages 1216--1222, 2024.

\bibitem[Dagan et~al.(2025)Dagan, Daskalakis, Fishelson, Golowich, Kleinberg,
  and Okoroafor]{dagan2025breaking}
Yuval Dagan, Constantinos Daskalakis, Maxwell Fishelson, Noah Golowich, Robert
  Kleinberg, and Princewill Okoroafor.
\newblock Breaking the {$T^{2/3}$} barrier for sequential calibration.
\newblock In \emph{Proceedings of the 57th Annual ACM Symposium on Theory of
  Computing (STOC)}, pages 2007--2018, 2025.

\bibitem[Dai and Fishelson(2026)]{dai2026explicit}
Eric Dai and Maxwell Fishelson.
\newblock Explicit asymptotic bounds for sequential calibration beyond
  {$T^{2/3}$}.
\newblock \href{https://arxiv.org/abs/2610.07623}{arXiv:2610.07623}, 2026.

\bibitem[Daskalakis et~al.(2024)Daskalakis, Farina, Golowich, Sandholm, and
  Zhang]{daskalakis2024lower}
Constantinos Daskalakis, Gabriele Farina, Noah Golowich, Tuomas Sandholm, and
  Brian~Hu Zhang.
\newblock A lower bound on swap regret in extensive-form games.
\newblock \href{https://arxiv.org/abs/2406.13116}{arXiv:2406.13116}, 2024.

\bibitem[Dawid(1982)]{dawid1982well}
A.~Philip Dawid.
\newblock The well-calibrated {B}ayesian.
\newblock \emph{Journal of the American Statistical Association}, 77\penalty0
  (379):\penalty0 605--610, 1982.

\bibitem[de~Moura and Ullrich(2021)]{demoura2021lean}
Leonardo de~Moura and Sebastian Ullrich.
\newblock The {L}ean 4 theorem prover and programming language.
\newblock In \emph{Automated Deduction (CADE 28)}, volume 12699 of
  \emph{Lecture Notes in Computer Science}, pages 625--635, 2021.

\bibitem[Dvijotham et~al.(2024)Dvijotham, McMahan, Pillutla, Steinke, and
  Thakurta]{dvijotham2024efficient}
Krishnamurthy~(Dj) Dvijotham, H.~Brendan McMahan, Krishna Pillutla, Thomas
  Steinke, and Abhradeep Thakurta.
\newblock Efficient and near-optimal noise generation for streaming
  differential privacy.
\newblock In \emph{Proceedings of the 65th IEEE Annual Symposium on Foundations
  of Computer Science (FOCS)}, pages 2306--2317, 2024.

\bibitem[Fichtenberger et~al.(2023)Fichtenberger, Henzinger, and
  Upadhyay]{fichtenberger2023constant}
Hendrik Fichtenberger, Monika Henzinger, and Jalaj Upadhyay.
\newblock Constant matters: Fine-grained error bound on differentially private
  continual observation.
\newblock In \emph{Proceedings of the 40th International Conference on Machine
  Learning (ICML)}, volume 202 of \emph{Proceedings of Machine Learning
  Research}, pages 10072--10092, 2023.

\bibitem[Fishelson and Mohri(2026)]{fishelson2026harmonic}
Maxwell Fishelson and Mehryar Mohri.
\newblock High-dimensional online calibration from harmonic weights.
\newblock \href{https://arxiv.org/abs/2610.07740v2}{arXiv:2610.07740v2}, 2026.

\bibitem[Fishelson et~al.(2025{\natexlab{a}})Fishelson, Golowich, Mohri, and
  Schneider]{fishelson2025high}
Maxwell Fishelson, Noah Golowich, Mehryar Mohri, and Jon Schneider.
\newblock High-dimensional calibration from swap regret.
\newblock In \emph{Advances in Neural Information Processing Systems
  (NeurIPS)}, volume~38, pages 56149--56181, 2025{\natexlab{a}}.
\newblock Full version
  \href{https://arxiv.org/abs/2505.21460v2}{arXiv:2505.21460v2}.

\bibitem[Fishelson et~al.(2025{\natexlab{b}})Fishelson, Kleinberg, Okoroafor,
  Leme, Schneider, and Teng]{fishelson2025full}
Maxwell Fishelson, Robert Kleinberg, Princewill Okoroafor, Renato~Paes Leme,
  Jon Schneider, and Yifeng Teng.
\newblock Full swap regret and discretized calibration.
\newblock In \emph{Proceedings of the 36th International Conference on
  Algorithmic Learning Theory (ALT)}, volume 272 of \emph{Proceedings of
  Machine Learning Research}, pages 444--480, 2025{\natexlab{b}}.

\bibitem[Foster(1999)]{foster1999proof}
Dean~P. Foster.
\newblock A proof of calibration via {B}lackwell's approachability theorem.
\newblock \emph{Games and Economic Behavior}, 29\penalty0 (1--2):\penalty0
  73--78, 1999.

\bibitem[Foster and Hart(2018)]{foster2018smooth}
Dean~P. Foster and Sergiu Hart.
\newblock Smooth calibration, leaky forecasts, finite recall, and {N}ash
  dynamics.
\newblock \emph{Games and Economic Behavior}, 109:\penalty0 271--293, 2018.

\bibitem[Foster and Vohra(1997)]{foster1997calibrated}
Dean~P. Foster and Rakesh~V. Vohra.
\newblock Calibrated learning and correlated equilibrium.
\newblock \emph{Games and Economic Behavior}, 21\penalty0 (1--2):\penalty0
  40--55, 1997.

\bibitem[Foster and Vohra(1998)]{foster1998asymptotic}
Dean~P. Foster and Rakesh~V. Vohra.
\newblock Asymptotic calibration.
\newblock \emph{Biometrika}, 85\penalty0 (2):\penalty0 379--390, 1998.

\bibitem[Fudenberg and Levine(1999)]{fudenberg1999easier}
Drew Fudenberg and David~K. Levine.
\newblock An easier way to calibrate.
\newblock \emph{Games and Economic Behavior}, 29\penalty0 (1--2):\penalty0
  131--137, 1999.

\bibitem[Gopalan et~al.(2024)Gopalan, Hu, and
  Rothblum]{gopalan2024computationally}
Parikshit Gopalan, Lunjia Hu, and Guy~N. Rothblum.
\newblock On computationally efficient multi-class calibration.
\newblock In \emph{Proceedings of the 37th Annual Conference on Learning Theory
  (COLT)}, volume 247 of \emph{Proceedings of Machine Learning Research}, pages
  1983--2026, 2024.

\bibitem[Guo et~al.(2017)Guo, Pleiss, Sun, and Weinberger]{guo2017calibration}
Chuan Guo, Geoff Pleiss, Yu~Sun, and Kilian~Q. Weinberger.
\newblock On calibration of modern neural networks.
\newblock In \emph{Proceedings of the 34th International Conference on Machine
  Learning (ICML)}, volume~70 of \emph{Proceedings of Machine Learning
  Research}, pages 1321--1330, 2017.

\bibitem[Hardy et~al.(1934)Hardy, Littlewood, and
  P{\'o}lya]{hardy1934inequalities}
G.~H. Hardy, J.~E. Littlewood, and G.~P{\'o}lya.
\newblock \emph{Inequalities}.
\newblock Cambridge University Press, 1934.

\bibitem[Hart(2022)]{hart2022calibrated}
Sergiu Hart.
\newblock Calibrated forecasts: The minimax proof.
\newblock \href{https://arxiv.org/abs/2209.05863}{arXiv:2209.05863}, 2022.

\bibitem[Hartline et~al.(2025)Hartline, Wu, and Yang]{hartline2025smooth}
Jason Hartline, Yifan Wu, and Yunran Yang.
\newblock Smooth calibration and decision making.
\newblock In \emph{Symposium on Foundations of Responsible Computing (FORC)},
  2025.
\newblock \href{https://arxiv.org/abs/2504.15582}{arXiv:2504.15582}.

\bibitem[Hazan and Kakade(2012)]{hazan2012weak}
Elad Hazan and Sham~M. Kakade.
\newblock (weak) {C}alibration is computationally hard.
\newblock In \emph{Proceedings of the 25th Annual Conference on Learning Theory
  (COLT)}, volume~23 of \emph{Proceedings of Machine Learning Research}, pages
  3.1--3.10, 2012.

\bibitem[Henzinger et~al.(2023)Henzinger, Upadhyay, and
  Upadhyay]{henzinger2023almost}
Monika Henzinger, Jalaj Upadhyay, and Sarvagya Upadhyay.
\newblock Almost tight error bounds on differentially private continual
  counting.
\newblock In \emph{Proceedings of the 2023 Annual ACM-SIAM Symposium on
  Discrete Algorithms (SODA)}, pages 5003--5039, 2023.

\bibitem[Henzinger et~al.(2026{\natexlab{a}})Henzinger, Kalinin, Upadhyay, and
  Upadhyay]{henzinger2026tight}
Monika Henzinger, Nikita Kalinin, Jalaj Upadhyay, and Sarvagya Upadhyay.
\newblock Tight bound on differentially private continual counting.
\newblock \href{https://arxiv.org/abs/2612.44794}{arXiv:2612.44794},
  2026{\natexlab{a}}.

\bibitem[Henzinger et~al.(2026{\natexlab{b}})Henzinger, Kalinin, and
  Upadhyay]{henzinger2026normalized}
Monika Henzinger, Nikita~P. Kalinin, and Jalaj Upadhyay.
\newblock Normalized square root: Sharper matrix factorization bounds for
  differentially private continual counting.
\newblock In \emph{7th Symposium on Foundations of Responsible Computing
  (FORC)}, 2026{\natexlab{b}}.
\newblock Full version
  \href{https://arxiv.org/abs/2509.14334}{arXiv:2509.14334}.

\bibitem[Hu and Wu(2024)]{hu2024predict}
Lunjia Hu and Yifan Wu.
\newblock Predict to minimize swap regret for all payoff-bounded tasks.
\newblock In \emph{Proceedings of the 65th IEEE Annual Symposium on Foundations
  of Computer Science (FOCS)}, pages 244--263, 2024.
\newblock Full version titled ``Calibration Error for Decision Making'',
  \href{https://arxiv.org/abs/2404.13503}{arXiv:2404.13503}.

\bibitem[Jiang et~al.(2026)Jiang, Wang, and Yao]{jiang2026online}
Bowen Jiang, Xue Wang, and Tao Yao.
\newblock Online calibration below the square-root barrier across games and
  dimensions.
\newblock Zenodo preprint,
  \href{https://doi.org/10.5281/zenodo.25545993}{doi:\allowbreak
  10.5281/\allowbreak zenodo.\allowbreak 25545993}, version 3.0, 2026.

\bibitem[Kleinberg et~al.(2023)Kleinberg, Leme, Schneider, and
  Teng]{kleinberg2023ucalibration}
Robert Kleinberg, Renato~Paes Leme, Jon Schneider, and Yifeng Teng.
\newblock U-calibration: Forecasting for an unknown agent.
\newblock In \emph{Proceedings of the 36th Annual Conference on Learning Theory
  (COLT)}, volume 195 of \emph{Proceedings of Machine Learning Research}, pages
  5143--5145, 2023.

\bibitem[Lu et~al.(2025)Lu, Roth, and Shi]{lu2025sample}
Jiuyao Lu, Aaron Roth, and Mirah Shi.
\newblock Sample efficient omniprediction and downstream swap regret for
  non-linear losses.
\newblock In \emph{Proceedings of the 38th Annual Conference on Learning Theory
  (COLT)}, volume 291 of \emph{Proceedings of Machine Learning Research}, pages
  3829--3878, 2025.

\bibitem[Luo et~al.(2024)Luo, Senapati, and Sharan]{luo2024optimal}
Haipeng Luo, Spandan Senapati, and Vatsal Sharan.
\newblock Optimal multiclass {U}-calibration error and beyond.
\newblock In \emph{Advances in Neural Information Processing Systems
  (NeurIPS)}, volume~37, pages 7521--7551, 2024.

\bibitem[Mannor and Stoltz(2010)]{mannor2010geometric}
Shie Mannor and Gilles Stoltz.
\newblock A geometric proof of calibration.
\newblock \emph{Mathematics of Operations Research}, 35\penalty0 (4):\penalty0
  721--727, 2010.

\bibitem[Mathias(1993)]{mathias1993hadamard}
Roy Mathias.
\newblock The {H}adamard operator norm of a circulant and applications.
\newblock \emph{SIAM Journal on Matrix Analysis and Applications}, 14\penalty0
  (4):\penalty0 1152--1167, 1993.

\bibitem[Matou{\v{s}}ek et~al.(2020)Matou{\v{s}}ek, Nikolov, and
  Talwar]{matousek2020factorization}
Ji{\v{r}}{\'\i} Matou{\v{s}}ek, Aleksandar Nikolov, and Kunal Talwar.
\newblock Factorization norms and hereditary discrepancy.
\newblock \emph{International Mathematics Research Notices}, 2020\penalty0
  (3):\penalty0 751--780, 2020.

\bibitem[Noarov(2026)]{noarov2026optimal}
Georgy Noarov.
\newblock Optimal sequential calibration.
\newblock \href{https://arxiv.org/abs/2612.31356}{arXiv:2612.31356}, 2026.

\bibitem[Noarov et~al.(2025)Noarov, Ramalingam, Roth, and Xie]{noarov2025high}
Georgy Noarov, Ramya Ramalingam, Aaron Roth, and Stephan Xie.
\newblock High-dimensional prediction for sequential decision making.
\newblock In \emph{Proceedings of the 42nd International Conference on Machine
  Learning (ICML)}, volume 267 of \emph{Proceedings of Machine Learning
  Research}, pages 46762--46783, 2025.

\bibitem[Peng(2025)]{peng2025high}
Binghui Peng.
\newblock High dimensional online calibration in polynomial time.
\newblock In \emph{Proceedings of the 66th IEEE Annual Symposium on Foundations
  of Computer Science (FOCS)}, 2025.

\bibitem[Peng and Rubinstein(2024)]{peng2024fast}
Binghui Peng and Aviad Rubinstein.
\newblock Fast swap regret minimization and applications to approximate
  correlated equilibria.
\newblock In \emph{Proceedings of the 56th Annual ACM Symposium on Theory of
  Computing (STOC)}, pages 1223--1234, 2024.

\bibitem[Perchet(2014)]{perchet2014approachability}
Vianney Perchet.
\newblock Approachability, regret and calibration: Implications and
  equivalences.
\newblock \emph{Journal of Dynamics and Games}, 1\penalty0 (2):\penalty0
  181--254, 2014.

\bibitem[Qiao and Valiant(2021)]{qiao2021stronger}
Mingda Qiao and Gregory Valiant.
\newblock Stronger calibration lower bounds via sidestepping.
\newblock In \emph{Proceedings of the 53rd Annual ACM SIGACT Symposium on
  Theory of Computing (STOC)}, pages 456--466, 2021.

\bibitem[Qiao and Zheng(2024)]{qiao2024distance}
Mingda Qiao and Letian Zheng.
\newblock On the distance from calibration in sequential prediction.
\newblock In \emph{Proceedings of the 37th Annual Conference on Learning Theory
  (COLT)}, volume 247 of \emph{Proceedings of Machine Learning Research}, pages
  4307--4357, 2024.

\bibitem[Rivkin et~al.(2026)Rivkin, Vuong, Kleinberg, Onyeze, Sinanaj, and
  Tardos]{rivkin2026improved}
Joey Rivkin, Ramiro N. Deo-Campo Vuong, Robert Kleinberg, Chido Onyeze, Erald
  Sinanaj, and Eva Tardos.
\newblock Improved multi-dimensional forecasting for swap regret.
\newblock In \emph{Proceedings of the 27th ACM Conference on Economics and
  Computation (EC)}, 2026.
\newblock \href{https://arxiv.org/abs/2606.29533}{arXiv:2606.29533}.

\bibitem[Roth and Shi(2024)]{roth2024forecasting}
Aaron Roth and Mirah Shi.
\newblock Forecasting for swap regret for all downstream agents.
\newblock In \emph{Proceedings of the 25th ACM Conference on Economics and
  Computation (EC)}, pages 466--488, 2024.

\bibitem[Schur(1911)]{schur1911bemerkungen}
Issai Schur.
\newblock Bemerkungen zur {T}heorie der beschr{\"a}nkten {B}ilinearformen mit
  unendlich vielen {V}er{\"a}nderlichen.
\newblock \emph{Journal f{\"u}r die reine und angewandte Mathematik},
  140:\penalty0 1--28, 1911.

\bibitem[Sion(1958)]{sion1958general}
Maurice Sion.
\newblock On general minimax theorems.
\newblock \emph{Pacific Journal of Mathematics}, 8\penalty0 (1):\penalty0
  171--176, 1958.

\bibitem[Stein and Weiss(1959)]{stein1959extension}
Elias~M. Stein and Guido Weiss.
\newblock An extension of a theorem of {M}arcinkiewicz and some of its
  applications.
\newblock \emph{Journal of Mathematics and Mechanics}, 8\penalty0 (2):\penalty0
  263--284, 1959.

\bibitem[Tang et~al.(2026)Tang, Wu, Wu, and Zhang]{tang2026dimension}
Jingwu Tang, Jiayun Wu, Zhiwei~Steven Wu, and Jiahao Zhang.
\newblock Dimension-free decision calibration for nonlinear loss functions.
\newblock In \emph{International Conference on Learning Representations
  (ICLR)}, 2026.
\newblock \href{https://arxiv.org/abs/2504.15615}{arXiv:2504.15615}.

\bibitem[{The mathlib Community}(2020)]{mathlib2020}
{The mathlib Community}.
\newblock The {L}ean mathematical library.
\newblock In \emph{Proceedings of the 9th ACM SIGPLAN International Conference
  on Certified Programs and Proofs (CPP)}, pages 367--381, 2020.

\bibitem[von Bahr and Esseen(1965)]{vonbahr1965inequalities}
Bengt von Bahr and Carl-Gustav Esseen.
\newblock Inequalities for the $r$th absolute moment of a sum of random
  variables, $1\le r\le 2$.
\newblock \emph{The Annals of Mathematical Statistics}, 36\penalty0
  (1):\penalty0 299--303, 1965.

\bibitem[Zhao et~al.(2021)Zhao, Kim, Sahoo, Ma, and Ermon]{zhao2021calibrating}
Shengjia Zhao, Michael~P. Kim, Roshni Sahoo, Tengyu Ma, and Stefano Ermon.
\newblock Calibrating predictions to decisions: A novel approach to multi-class
  calibration.
\newblock In \emph{Advances in Neural Information Processing Systems
  (NeurIPS)}, volume~34, 2021.

\bibitem[Zou(2026{\natexlab{a}})]{zou2026exponent}
Zhen Zou.
\newblock The exponent of sequential calibration against adaptive and oblivious
  adversaries.
\newblock \href{https://arxiv.org/abs/2612.26869}{arXiv:2612.26869},
  2026{\natexlab{a}}.

\bibitem[Zou(2026{\natexlab{b}})]{zou2026ordered}
Zhen Zou.
\newblock Online simplex calibration via ordered pairs.
\newblock Zenodo preprint,
  \href{https://doi.org/10.5281/zenodo.25329824}{doi:\allowbreak
  10.5281/\allowbreak zenodo.\allowbreak 25329824}, 2026{\natexlab{b}}.

\bibitem[Zou(2026{\natexlab{c}})]{zou2026swap}
Zhen Zou.
\newblock Minimax swap regret with full information.
\newblock Zenodo preprint,
  \href{https://doi.org/10.5281/zenodo.25301721}{doi:\allowbreak
  10.5281/\allowbreak zenodo.\allowbreak 25301721}, 2026{\natexlab{c}}.

\end{thebibliography}
\appendix
\section{A Calculation for the Euclidean Ball}
\label{sec:finite}

In this section, we complete the proof of Theorem~\ref{thm:ball-upper}.
We have to show that for all $T\ge23$, the bound in \eqref{eq:ball-bound} is at most $\frac{\pi T}{\log(T+1)}$.
We first estimate the sum in this bound by induction, and then we insert the estimate.
Let
\[
S_T=\sum_{j=1}^{T-1}\frac1{H_j^2}\qquad\text{and}\qquad F(x)=\frac{x}{\log^2x} .
\]

\paragraph{Step 1.}
We first prove that $S_T\le F(T)-\frac13$ for all $T\ge23$.
The function $F$ is increasing for $x\ge e^2$, because its derivative is $F'(x)=(\log x-2)/\log^3x$.
For $23\le T\le33$ we thus have
\[
S_T\le S_{33}<1.9<F(23)-\tfrac13\le F(T)-\tfrac13 ,
\]
where the numerical values are $S_{33}=1.871\ldots$ and $F(23)=2.339\ldots$.

For $T\ge33$ we use induction.
The difference $H_j-\log(j+1)$ is increasing in $j$, because $\frac1{j-1/2}>\frac1j>\log\frac{j+1}{j}$.
Since it is equal to $1.932\ldots$ for $j=32$, we have $H_T\ge\log(T+1)+1.9$ for all $T\ge33$.
For any $x\in[T,T+1]$ and $u=\log x\ge3.4$, it follows that
\[
F'(x)=\frac{u-2}{u^3}\ge\frac{1}{(u+1.9)^2}\ge\frac1{H_T^2} ,
\]
where the first inequality holds because $(u-2)(u+1.9)^2-u^3=1.8u^2-3.99u-7.22$ is positive for $u\ge3.4$.
We integrate over $x$ and get $F(T+1)-F(T)\ge H_T^{-2}=S_{T+1}-S_T$, which completes the induction.

\paragraph{Step 2.}
Let $L=\log T\ge\log23>3.1$.
By the first step and the inequality $\sqrt{1-z}\le1-\frac z2$, the bound in \eqref{eq:ball-bound} satisfies
\[
1+\pi\sqrt{T\,S_T}\;\le\;1+\pi\sqrt{\frac{T^2}{L^2}-\frac T3}\;\le\;1+\frac{\pi T}{L}-\frac{\pi L}6 .
\]
On the other hand, $\log(T+1)-L\le\frac1T$ implies that
\[
\frac{\pi T}{\log(T+1)}\;\ge\;\frac{\pi T}{L}-\frac{\pi}{L^2} .
\]
It remains to show that $1+\frac{\pi}{L^2}\le\frac{\pi L}6$.
This holds for $L=3.1$, and hence for all larger $L$.
\hfill$\qed$
\section{The Lower Bound for Fixed \texorpdfstring{$p$}{p}}
\label{sec:lp-fixed}

In this section, we prove Theorem~\ref{thm:lp-constant}.
We follow the proof for the Euclidean ball in Section~\ref{sec:ball-lower}, but the outcomes and the tests now have different weights.
There is one additional difficulty, because some predictions have a large inner product with the tests.
We show that these predictions are far from the average outcome, so that their error is large anyway.

\paragraph{The weights.}
Fix $1<p<\infty$ and the dual exponent $q=p/(p-1)$, and let $(a_k)_{k\ge0}$ and $(b_k)_{k\ge0}$ be the coefficients of the power series
\[
(1-x)^{-1/p}=\sum_{k\ge0}a_kx^k,\qquad(1-x)^{-1/q}=\sum_{k\ge0}b_kx^k .
\]
Since $\frac1p+\frac1q=1$, the product of the two power series is $\frac1{1-x}$, so the weights satisfy \eqref{eq:conv} for every $K$.
We have $a_0=1$ and $a_k=\prod_{i=1}^{k}\frac{i-1+1/p}{i}=\frac{\Gamma(k+1/p)}{\Gamma(1/p)\,\Gamma(k+1)}$, and in particular $0<a_k\le1$.
Since $\log\Gamma$ is convex, $\Gamma(k+\frac1p)\le\Gamma(k)^{1/q}\,\Gamma(k+1)^{1/p}=\Gamma(k+1)\,k^{-1/q}$ for $k\ge1$.
The same argument applies to $b_k$, and we get
\[
a_k\le\frac{k^{-1/q}}{\Gamma(1/p)}\qquad\text{and}\qquad b_k\le\frac{k^{-1/p}}{\Gamma(1/q)}\qquad\text{for all } k\ge1 .
\]
We will use these weights in Construction~\ref{con:blocks} with $R$ scales.
Before we normalize them, the outcomes and the tests will have the norms $\nu_1=\bigl(R\sum_{k=0}^{K-2}b_k^p\bigr)^{1/p}$ and $\nu_2=\bigl(R\sum_{k=0}^{K-2}a_k^q\bigr)^{1/q}$, respectively.
By the two estimates above, there is a constant $C_p$ that depends only on $p$ such that $\sum_{k\le K-2}b_k^p\le\Gamma(\frac1q)^{-p}(\log K+C_p)$ and $\sum_{k\le K-2}a_k^q\le\Gamma(\frac1p)^{-q}(\log K+C_p)$.
Using Euler's reflection formula $\Gamma(\frac1p)\,\Gamma(1-\frac1p)=\frac{\pi}{\sin(\pi/p)}$, we obtain
\begin{equation}
\label{eq:lp-normalizer}
\nu_1\nu_2\;\le\;\frac{R\,(\log K+C_p)}{\Gamma(\frac1p)\,\Gamma(\frac1q)}\;=\;\frac{\sin(\pi/p)}{\pi}\,R\,(\log K+C_p) .
\end{equation}

\paragraph{Outcomes and tests.}
We use Construction~\ref{con:blocks} with these weights, but in the definition of the tests we replace $\bar e_{j,r}$ by $e_{j,r}$, so that all entries are nonnegative.
We thus define
\[
y_t=\frac1{\nu_1}\sum_{j=0}^{R-1}\sum_{k=0}^{K-2}b_k\,e_{j,\,r_j(t)-1-k}\,,\qquad
g_t=\frac1{\nu_2}\sum_{j=0}^{R-1}\sum_{k=0}^{K-2}a_k\,e_{j,\,r_j(t-1)+k}\,.
\]
Then $\norm{y_t}_p=\norm{g_t}_q=1$.
The expectation of $g_t$ is not zero anymore, but this is not necessary for Lemma~\ref{lem:first}, and we will need nonnegative entries in Lemma~\ref{lem:anticipate}.
Since all entries of these vectors are nonnegative, the proof of Lemma~\ref{lem:blocks} shows that
\begin{equation}
\label{eq:lp-visible}
\inner{g_t}{y_s}\ge\lambda\,\ind{s\ge t}\qquad\text{for all } s,t\in[T],\quad\text{where }\lambda=\frac{1}{\nu_1\nu_2} .
\end{equation}

\paragraph{Predictions that are far from the outcomes.}
The proof for the Euclidean ball uses that $\inner{g_t}{v}$ is typically much smaller than $\lambda$ for every prediction $v$.
This is not true in the present setting if $d$ is of order $1/\eps^2$.
For example, let $v$ be the vector with $\norm v_p=1$ that has the same entry in all $RKM$ coordinates of the construction.
Its entries are $(RKM)^{-1/p}$, and for constant $K$ the entries of $g_t$ add up to a number of order $R^{1/p}$, so $\inner{g_t}{v}$ is of order $M^{-1/p}$.
This is much larger than $\lambda$ if $M$ is of order $R$, because $\lambda$ is of order $1/R$.
For $p>2$, subtracting the average from the tests would not help: for predictions whose entries have random signs, $\inner{g_t}{v}$ is still of order $R^{-1/2}M^{-1/p}$, which is much larger than $1/R$ if $M$ is of order $R$.
However, an outcome has at most one nonzero entry among the $M$ coordinates of a block, so the sum of the absolute values of these entries is much larger for $v$ than for any outcome.
Such a prediction is therefore far from the average outcome, and its error is large anyway.
The following lemma makes this precise.

\begin{lemma}
\label{lem:anticipate}
For every deterministic forecaster,
\[
\E\Bigl[\sum_{t=1}^{T}\sum_v\mu_t(v)\,|\inner{g_t}{v}|\Bigr]\;\le\;\frac TM+M^{-1/p}\,\E[\Cal_T] .
\]
\end{lemma}

\begin{proof}
Consider round $t$, and let $\bar g_t$ be the conditional expectation of $g_t$ given the past before round $t$.
As in the proof of Lemma~\ref{lem:blocks}, the labels used by $g_t$ are independent of the past and uniformly distributed.
Thus $\bar g_t$ is a fixed vector.
We obtain it from $g_t$ by dividing every nonzero entry into $M$ equal parts, one for each possible label.
This has two consequences.
First, $\norm{\bar g_t}_q=(M\cdot M^{-q})^{1/q}\,\norm{g_t}_q=M^{-1/p}$.
Second, let $y$ be any outcome in the support of our construction.
For each pair $(j,i)$, the outcome $y$ has at most one nonzero entry among the $M$ coordinates $(j,i,\cdot\,)$, and $\bar g_t$ is constant on these coordinates.
Therefore $\inner{\bar g_t}{y}=\frac1M\inner{g_t'}{y}$, where we obtain $g_t'$ from $g_t$ by moving its nonzero entry for each pair $(j,i)$ to the coordinate in which $y$ is nonzero.
Since $\norm{g_t'}_q=\norm{g_t}_q=1$, H\"older's inequality implies that $\inner{\bar g_t}y\le\frac1M$.

Now fix a prediction $v$ with $W=\sum_{t=1}^{T}\mu_t(v)>0$, and let $\bar y_v=\frac1W\sum_{t=1}^{T}\mu_t(v)\,y_t$ be the average outcome that is compared with $v$.
Let $|v|$ denote the vector of the absolute values of the entries of $v$.
Since $\bar y_v$ has nonnegative entries, the absolute value of each entry of $|v|-\bar y_v$ is at most the absolute value of the corresponding entry of $v-\bar y_v$.
Hence for all $t\in[T]$ we have
\[
\inner{\bar g_t}{|v|}\;\le\;\inner{\bar g_t}{\bar y_v}+\norm{\bar g_t}_q\,\norm{v-\bar y_v}_p\;\le\;\frac1M+M^{-1/p}\,\norm{v-\bar y_v}_p .
\]
We multiply this inequality by $\mu_t(v)$ and sum over all $t$ and $v$.
Since $\sum_v\sum_t\mu_t(v)\,\norm{v-\bar y_v}_p=\Cal_T$, the result is
\[
\sum_{t=1}^{T}\sum_v\mu_t(v)\,\inner{\bar g_t}{|v|}\;\le\;\frac TM+M^{-1/p}\,\Cal_T .
\]
Finally, $|\inner{g_t}{v}|\le\inner{g_t}{|v|}$ because $g_t$ has nonnegative entries, and conditioned on the past before round $t$ the expectation of $\inner{g_t}{|v|}$ is $\inner{\bar g_t}{|v|}$ for any $v$ in the support of $\mu_t$.
The lemma follows by taking expectations.
\end{proof}

\begin{proof}[Proof of Theorem~\ref{thm:lp-constant}]
Let $\delta\in(0,1)$, let $T<K^R$, and suppose that $M\ge RK/\delta$, $M\ge\delta^{-p}$ and $RKM\le d$.
Since all weights are at most $1$, we have $\nu_1\nu_2\le RK$ and therefore $\frac1M\le\delta\lambda$.
By \eqref{eq:lp-visible}, we can apply Lemma~\ref{lem:first} with $\theta=\sqrt\delta$, and with $0$ in place of $\delta$.
We take expectations and use Lemma~\ref{lem:anticipate} to get
\[
\E[\Cal_T]\;\ge\;(1-\sqrt\delta)\lambda T-\frac{1}{\sqrt\delta}\bigl(\delta\lambda T+\delta\,\E[\Cal_T]\bigr) .
\]
We solve this inequality for $\E[\Cal_T]$ and use \eqref{eq:lp-normalizer} to conclude that
\[
\E[\Cal_T]\;\ge\;\frac{1-2\sqrt\delta}{1+\sqrt\delta}\,\lambda T\;\ge\;(1-3\sqrt\delta)\,\lambda T\;\ge\;(1-3\sqrt\delta)\cdot\frac{\pi}{\sin(\pi/p)}\cdot\frac{T}{R(\log K+C_p)} ,
\]
where we assume that $3\sqrt\delta\le1$ in the last step.

It remains to choose the parameters.
Let $\gamma=\frac{\pi}{\sin(\pi/p)}$, and assume without loss of generality that $\eta<\gamma$.
We choose $\delta$ and $K$ depending only on $p$ and $\eta$ such that $(1-3\sqrt\delta)\frac{\log K}{\log K+C_p}\ge1-\frac{\eta}{2\gamma}$.
Let $R$ be the largest integer that is strictly smaller than $\frac{\gamma-\eta/2}{\eps\log K}$, which is positive if $\eps$ is sufficiently small, and let $M=\ceil{\max\{RK/\delta,\delta^{-p}\}}$.
Then $RKM\le\Lambda/\eps^2$ for some constant $\Lambda$ that depends only on $p$ and $\eta$, so the construction is possible for all $d\ge\Lambda/\eps^2$.
For any $T<K^R$, the average error of every deterministic forecaster is at least
\[
(1-3\sqrt\delta)\,\frac{\gamma}{R(\log K+C_p)}\;\ge\;\frac{\gamma-\eta/2}{R\log K}\;>\;\eps .
\]
By Lemma~\ref{lem:easiest}, both $\log\Nr(\ball p,\eps)$ and $\log\Ns(\ball p,\eps)$ are thus at least $R\log K\ge\frac{\gamma-\eta/2}\eps-\log K$, which is at least $\frac{\gamma-\eta}{\eps}$ if $\eps$ is sufficiently small.
\end{proof}
\section{The Constant Factor for the Euclidean Ball}
\label{sec:phi-constant}

In this section, we prove \eqref{eq:phi-constant} and then Theorem~\ref{thm:ball-constant}.
We consider the lower triangular all-ones matrix $L\in\R^{n\times n}$ with the entries $L_{st}=\ind{t\le s}$, whose singular values are known explicitly.
We show that $T/\Phi_T$ is equal to the average singular value of this matrix for $n=T$, up to an error of $o(1)$.

\paragraph{The singular value decomposition.}
For $k\in[n]$, let $\theta_k=\frac{(2k-1)\pi}{2n+1}$ and $\sigma_k=\frac{1}{2\sin(\theta_k/2)}$, and let $u_k,v_k\in\R^n$ be the vectors with the entries
\[
u_k(s)=\frac{2}{\sqrt{2n+1}}\,\sin(s\theta_k)\qquad\text{and}\qquad v_k(t)=\frac{2}{\sqrt{2n+1}}\,\cos\bigl((t-\tfrac12)\theta_k\bigr) .
\]
For every $\theta$, we have $2\sin(\frac\theta2)\sum_{t=1}^{s}\cos((t-\frac12)\theta)=\sin(s\theta)$, and therefore $Lv_k=\sigma_ku_k$.
In the same way, $L^\top u_k=\sigma_kv_k$ follows from $\cos((n+\frac12)\theta_k)=0$.
Hence $v_1,\ldots,v_n$ are eigenvectors of $L^\top L$ with the distinct eigenvalues $\sigma_k^2$, so they are orthogonal, and the same argument with $LL^\top$ applies to $u_1,\ldots,u_n$.
All of these vectors have norm one, because $\inner{u_k}{Lv_k}=\sigma_k\norm{u_k}_2^2=\sigma_k\norm{v_k}_2^2$ and $\sum_{s=1}^{n}2\sin^2(s\theta_k)=n-\sum_{s=1}^{n}\cos(2s\theta_k)=n+\frac12$.
We thus have $L=U\Sigma V^\top$, where $U$ and $V$ are the orthogonal matrices with the columns $u_k$ and $v_k$, and $\Sigma$ is the diagonal matrix with the entries $\sigma_k$.
Let
\[
F(l)\;=\;\frac{2}{2n+1}\sum_{k=1}^{n}\sigma_k\cos(l\theta_k)\qquad\text{and}\qquad a\;=\;F(0) .
\]
Up to a factor of $\frac{2n}{2n+1}$, the number $a$ is the average singular value of $L$.
Since $2\sin^2x=1-\cos(2x)$ and $2\cos^2x=1+\cos(2x)$, we have
\begin{equation}
\label{eq:diagonals}
(U\Sigma U^\top)_{ss}\;=\;a-F(2s)\qquad\text{and}\qquad(V\Sigma V^\top)_{tt}\;=\;a+F(2t-1) .
\end{equation}

The function $F$ satisfies $F(2n+1-l)=-F(l)$, because $(2n+1)\theta_k$ is an odd multiple of $\pi$.
For $0\le l\le2n$ and $x=\frac{(l+1/2)\pi}{2n+1}$, we have
\begin{equation}
\label{eq:F-steps}
F(l)-F(l+1)\;=\;\frac{2}{2n+1}\sum_{k=1}^{n}\sin\bigl((l+\tfrac12)\theta_k\bigr)\;=\;\frac{2}{2n+1}\cdot\frac{\sin^2(nx)}{\sin x}\;\ge\;0 ,
\end{equation}
so $F$ is nonincreasing.
If $l\le n$, then $x\le\frac\pi2$ and $\sin x\ge\frac2\pi x$, so this difference is at most $\frac1{l+1/2}$.
Since $F(n+1)=-F(n)\le0$, it follows that
\begin{equation}
\label{eq:F-bound}
0\;\le\;F(l)\;\le\;\sum_{j=l}^{n}\frac{1}{j+1/2}\;\le\;\log\frac{n+1}{l}\qquad\text{for } 1\le l\le n .
\end{equation}
In particular, the sums $\sum_{s=1}^{n}|F(2s)|^j$ with $j\le4$ are $O(n)$.

\paragraph{The average singular value.}
We next show that
\begin{equation}
\label{eq:trace}
a\;=\;\frac1\pi\Bigl(\log n+\gamma+\log\frac{16}\pi\Bigr)+o(1)\qquad\text{as } n\to\infty ,
\end{equation}
which was already proved by \citet[Lemma 2]{henzinger2026normalized}.
Let $x_k=\theta_k/2$, so that $a=\frac{1}{2n+1}\sum_k\frac{1}{\sin x_k}$.
The function $\frac{1}{\sin x}-\frac1x$ is continuous on $[0,\frac\pi2]$ if we set its value at $x=0$ to zero, and its integral over this interval is $\log\frac4\pi$.
Since $x_1,\ldots,x_n$ are the midpoints of consecutive intervals of length $\frac{\pi}{2n+1}$ that begin at $0$, the average $\frac{1}{2n+1}\sum_k\bigl(\frac1{\sin x_k}-\frac1{x_k}\bigr)$ converges to $\frac1\pi\log\frac4\pi$.
The remaining part is
\[
\frac{1}{2n+1}\sum_{k=1}^{n}\frac1{x_k}\;=\;\frac2\pi\sum_{k=1}^{n}\frac{1}{2k-1}\;=\;\frac1\pi(\log n+\gamma+\log4)+o(1) ,
\]
and the sum of the two parts is \eqref{eq:trace}.

\paragraph{The upper bound on $\Phi_T$.}
Let $n=T$, let $y_1,\ldots,y_T$ and $g_1,\ldots,g_T$ be vectors that attain the maximum in \eqref{eq:phi}, and let $\lambda_s=\min_{t\le s}\inner{g_t}{y_s}\le1$.
We combine the tests with the entries of the orthogonal matrix $W=UV^\top$.
Since $2\sin x\cos x'=\sin(x+x')+\sin(x-x')$, \eqref{eq:F-steps} implies that for all $t\le s$,
\[
W_{st}\;=\;\frac{4}{2n+1}\sum_{k=1}^{n}\sin(s\theta_k)\cos\bigl((t-\tfrac12)\theta_k\bigr)\;=\;F(s+t-1)-F(s+t)+F(s-t)-F(s-t+1)\;\ge\;0 .
\]
Moreover, $WL^\top=U\Sigma U^\top$, so $\sum_{t\le s}W_{st}=a-F(2s)$ by \eqref{eq:diagonals}.
We have $\inner{g_t}{y_s}\ge\lambda_s$ for $t\le s$ and $\inner{g_t}{y_s}=0$ for $t>s$, and therefore
\begin{equation}
\label{eq:polar}
\bigl(a-F(2s)\bigr)\,\lambda_s\;\le\;\sum_{t=1}^{T}W_{st}\,\inner{g_t}{y_s}\;\le\;\norm{z_s}_2 ,\qquad\text{where } z_s=\sum_{t=1}^{T}W_{st}\,g_t .
\end{equation}
Since $W$ is orthogonal, $\sum_s\norm{z_s}_2^2=\sum_t\norm{g_t}_2^2\le T$.
If all numbers $F(2s)$ were zero, the Cauchy--Schwarz inequality would thus give $\Phi_T=\sum_s\lambda_s\le T/a$.

It remains to show that the numbers $\rho_s=F(2s)/a$ only change this bound by lower-order terms.
If $\rho_s\le\frac12$, then $(1-\rho_s)^{-2}\le1+2\rho_s+8\rho_s^2$, and \eqref{eq:polar} implies that
\[
\lambda_s\;\le\;\frac{\norm{z_s}_2}{a\,(1-\rho_s)}\;\le\;\frac{\norm{z_s}_2^2+(1-\rho_s)^{-2}}{2a}\;\le\;\frac{\norm{z_s}_2^2+1+2\rho_s+8\rho_s^2}{2a} .
\]
If $\rho_s>\frac12$, we use that $\lambda_s\le1\le16\rho_s^4$.
We sum these bounds over all $s$.
By \eqref{eq:diagonals}, $\sum_s(a-F(2s))=\sum_k\sigma_k=(T+\frac12)\,a$, so $\sum_s\rho_s=-\frac12$.
By \eqref{eq:F-bound}, we have $\sum_s\rho_s^2=O(T/a^2)$ and $\sum_s\rho_s^4=O(T/a^4)$.
Hence
\begin{equation}
\label{eq:phi-above}
\Phi_T\;\le\;\frac Ta\Bigl(1+O\Bigl(\frac1{a^2}\Bigr)\Bigr) ,\qquad\text{and therefore}\qquad\frac T{\Phi_T}\;\ge\;a-o(1) .
\end{equation}

\paragraph{The lower bound on $\Phi_T$.}
Suppose that the lower triangular all-ones matrix of size $T\times T$ is a product $XH^\top$, where all rows $x_s$ of $X$ and $h_t$ of $H$ have squared norm at most $b$.
Then the vectors $y_s=x_s/\sqrt b$ and $g_t=h_t/\sqrt b$ show that $\Phi_T\ge T/b$.
In concurrent work, \citet{henzinger2026tight} proved that such a factorization exists for a number $b=\frac1\pi\bigl(\log T+\gamma+\log\frac{16}\pi\bigr)+o(1)$.
We now describe a similar factorization, so that our proof is self-contained.

The singular value decomposition directly gives the factors $U\Sigma^{1/2}$ and $V\Sigma^{1/2}$, whose rows have the squared norms in \eqref{eq:diagonals}.
Most of them are close to $a$, but the last rows of the first factor and the first rows of the second factor are longer.
We therefore start with a slightly larger matrix, of which we only use the rows in the middle.
To balance the two factors, we multiply the columns of the first factor by suitable numbers and divide the columns of the second factor by the same numbers, which does not change the product.
Before this step, we multiply both factors by $U^\top$ from the right, which changes neither the product nor the norms of the rows.
The new factors $U\Sigma^{1/2}U^\top$ and $V\Sigma^{1/2}U^\top$ have small entries far away from the diagonal, so rescaling their columns has almost the same effect as rescaling their rows.

Fix $\delta\in(0,1)$, let $m=\ceil{\delta T}$ and $n=T+2m$, and let $f_k=F(2k)$.
In this part, the constants in the $O$-notation can depend on $\delta$.
Let $X=U\Sigma^{1/2}U^\top$ and $H=V\Sigma^{1/2}U^\top$, and let
\[
\tilde X_{sk}=X_{sk}\,e^{f_k/(2a)}\qquad\text{and}\qquad\tilde H_{sk}=H_{sk}\,e^{-f_k/(2a)} .
\]
Then $\tilde X\tilde H^\top=XH^\top=L$, so the rows $m+1,\ldots,m+T$ of $\tilde X$ and $\tilde H$ give a factorization of the lower triangular all-ones matrix of size $T\times T$.
We now show that the squared norms of these rows are at most $a+O(1/a)$.

We first prove that for all $s\ne k$,
\begin{equation}
\label{eq:factor-entries}
X_{sk}^2+H_{sk}^2\;=\;O\Bigl(\frac{1}{|s-k|}\Bigr) .
\end{equation}
We have $X_{sk}=\frac{2}{2n+1}\sum_l\sigma_l^{1/2}\bigl(\cos((s-k)\theta_l)-\cos((s+k)\theta_l)\bigr)$, and $H_{sk}$ is a sum of the same form with $\sin((k+s-\frac12)\theta_l)+\sin((k-s+\frac12)\theta_l)$.
Let $r$ be one of the four numbers $s-k$, $s+k$, $k+s-\frac12$ and $k-s+\frac12$, and let $D$ be its distance to the closest multiple of $2n+1$, which is at least $|s-k|/2$.
The sum of $\cos(r\theta_l)$ or $\sin(r\theta_l)$ over any consecutive numbers $l$ is at most $1/\sin(\frac{\pi D}{2n+1})=O(n/D)$ in absolute value, and the numbers $\sigma_l^{1/2}=O(\sqrt{n/l})$ are decreasing in $l$.
We bound the terms with $l\le n/D$ by their absolute values and use summation by parts for the other terms.
Both parts are $O(n/\sqrt D)$, which implies \eqref{eq:factor-entries}.

Now fix a row $s\in\{m+1,\ldots,m+T\}$.
By \eqref{eq:F-steps} and the symmetry of $F$, all differences $F(l)-F(l+1)$ with $m\le l\le2n-m$ are at most $\frac1m$, so $|f_k-f_s|\le\frac2m|k-s|$ if $|k-s|\le\frac m2$.
Moreover, \eqref{eq:F-bound} implies that $f_s=O(1)$ and $\sum_k|f_k|=O(m)$.
Together with \eqref{eq:factor-entries}, we get
\[
\sum_{k\ne s}X_{sk}^2\,|f_k-f_s|\;\le\sum_{0<|k-s|\le m/2}O\Bigl(\frac{1}{|s-k|}\Bigr)\,\frac{2|k-s|}{m}\;+\;O\Bigl(\frac1m\Bigr)\sum_{k=1}^{n}\bigl(|f_k|+|f_s|\bigr)\;=\;O(1) ,
\]
and the same holds for $H$.
Since $|f_k|\le a$ for all $k$, we have $|e^{f_k/a}-e^{f_s/a}|\le\frac ea|f_k-f_s|$, and by \eqref{eq:diagonals} it follows that
\[
\sum_{k=1}^{n}\tilde X_{sk}^2\;\le\;e^{f_s/a}\sum_{k=1}^{n}X_{sk}^2+O\Bigl(\frac1a\Bigr)\;=\;e^{f_s/a}(a-f_s)+O\Bigl(\frac1a\Bigr)\;\le\;a+O\Bigl(\frac1a\Bigr) .
\]
The last step is the inequality $(1-x)e^x\le1$.
In the same way, we obtain $\sum_k\tilde H_{sk}^2\le e^{-f_s/a}\bigl(a+F(2s-1)\bigr)+O(\frac1a)\le a+O(\frac1a)$, because $F(2s-1)\le f_s+\frac1m$.

This proves that $T/\Phi_T\le a+O(1/a)$ with $n=T+2\ceil{\delta T}$, so \eqref{eq:trace} implies that
\[
\frac T{\Phi_T}\;\le\;\frac1\pi\Bigl(\log T+\log(1+2\delta)+\gamma+\log\frac{16}\pi\Bigr)+o(1) .
\]
Since $\delta>0$ is arbitrary, \eqref{eq:phi-constant} follows from this bound and \eqref{eq:phi-above}.
The factorization norm of the lower triangular all-ones matrix is at least $T/\Phi_T$, and the factors $\tilde X$ and $\tilde H$ show that it satisfies the same upper bound, so it is equal to $\frac1\pi\bigl(\log T+\gamma+\log\frac{16}\pi\bigr)+o(1)$ as well.

\paragraph{The number of rounds.}
We can now prove the theorem.

\begin{proof}[Proof of Theorem~\ref{thm:ball-constant}]
Let $c=\gamma+\log\frac{16}\pi$, so that $e^{-c}=\frac{\pi e^{-\gamma}}{16}$, and fix $\delta\in(0,1)$.
For the upper bound, let $T=\ceil{e^{\pi/\eps-c+\delta}}$.
By \eqref{eq:phi-constant}, $T/\Phi_T\ge\frac1\pi\bigl(\frac\pi\eps+\delta-o(1)\bigr)>\frac1\eps$ for all sufficiently small $\eps$, so $T$ rounds are sufficient by part (a) of Theorem~\ref{thm:any-horizon}.

For the lower bound, we consider any $T\le e^{\pi/\eps-c-\delta}$ and show that $\frac{\Phi_T}T\ge\eps+\frac{\delta}{2\pi}\eps^2$ for all sufficiently small $\eps$.
By \eqref{eq:phi-constant}, there is a constant $T_\delta$ such that $T/\Phi_T\le\frac1\pi(\log T+c+\frac\delta2)\le\frac1\eps-\frac{\delta}{2\pi}$ for all $T\ge T_\delta$, which implies the claim.
For the finitely many $T<T_\delta$, the numbers $\Phi_T/T$ do not depend on $\eps$ and are positive by \eqref{eq:phi-bounds}, so the claim also holds if $\eps$ is sufficiently small.
We apply part (b) of Theorem~\ref{thm:any-horizon} with $\eta=\frac{\delta}{4\pi}\eps^2$.
Since $\frac1{\eta^2}\log\frac{2T}\eta=O(1/\eps^5)$ for fixed $\delta$, the condition on $d$ is satisfied for all sufficiently small $\eps$.
Hence the average error of every forecaster is at least $\frac{\Phi_T}T-\eta>\eps$, and we get $\Nr(\ball2,\eps)\ge e^{\pi/\eps-c-\delta}$.
By Lemma~\ref{lem:easiest}, the same bound holds for $\Ns(\ball2,\eps)$.
Since $\delta$ can be arbitrarily small, this completes the proof.
\end{proof}
\section{Sampled Predictions for the Euclidean Ball}
\label{sec:sampled-ball}

In this section, we prove Theorem~\ref{thm:sampled-ball}.
For the upper bound, we analyze the repeated forecaster from Construction~\ref{con:repeat} more carefully and add the squares of its two errors.
For the lower bound, we define the adaptive adversary that we described in Section~\ref{sec:overview}, we bound the error of a single prediction from below, and then we add up the errors of all predictions.
All norms in this section are Euclidean.

\subsection{The Upper Bound}

Let $n\ge2$ and $S\ge1$, and let $F$ be Algorithm~\ref{alg:replay} for $n$ rounds with the weights \eqref{eq:ball-weights}.
We consider the repeated forecaster for $F$, which plays $T=nS$ rounds.
For a block $s\ge2$ and $i\in[S]$, let $y_{s,i}$ be the outcome in round $i$ of this block, and let $I_{s,i}<s$ be the index of the stored prediction that is drawn in this round, so that $I_{s,i}=t$ with probability $A_{st}$.
We can assume that the adversary also sees this index after the round.
Let $\bar y_s=\frac1S\sum_{i=1}^{S}y_{s,i}$ be the average outcome of the block.

For $t<n$, the sum of $y_{s,i}-u_t$ over all rounds with the index $t$ is equal to $S(q_t+Z_t)$, where
\[
q_t\;=\;\sum_{s>t}A_{st}\,(\bar y_s-u_t)
\qquad\text{and}\qquad
Z_t\;=\;\frac1S\sum_{s>t}\sum_{i=1}^{S}\bigl(\ind{I_{s,i}=t}-A_{st}\bigr)(y_{s,i}-u_t) .
\]
Thus $q_t$ is the error of $F$ for the prediction $u_t$, and $Z_t$ is the random error of the draws.
The default prediction is only used in the first block, where the error is at most $S$.
By the triangle inequality, the Cauchy--Schwarz inequality and Jensen's inequality, we get
\begin{equation}
\label{eq:sampled-squares}
\frac{\E[\SCal_T]}T\;\le\;\frac1n+\frac1n\sum_{t<n}\E\norm{q_t+Z_t}
\;\le\;\frac1n+\Bigl(\frac1n\sum_{t<n}\E\norm{q_t+Z_t}^2\Bigr)^{1/2} .
\end{equation}

\paragraph{The projection.}
Let $D_t=\sum_{s=1}^{n}A_{st}\,\bar y_s$ be the vector from Lemma~\ref{lem:replay}, and let $p_t=m_t(x_t-u_t)$ be the change that is caused by the projection.
By \eqref{eq:stored}, we have $q_t=D_t+p_t$.
Since $u_t$ is the point of the ball that is closest to $x_t$, we have $\inner{y-u_t}{x_t-u_t}\le0$ for every $y$ in the ball.
We apply this to the weighted average of the outcomes in $q_t$ and get $\inner{q_t}{p_t}\le0$.
Hence $\norm{q_t}^2\le\norm{q_t-p_t}^2=\norm{D_t}^2$, and therefore
\begin{equation}
\label{eq:sampled-expand}
\norm{q_t+Z_t}^2\;\le\;\norm{D_t}^2+2\inner{D_t}{Z_t}+2\inner{p_t}{Z_t}+\norm{Z_t}^2 .
\end{equation}
The adversary chooses $y_{s,i}$ without seeing $I_{s,i}$.
Conditioned on everything that happens before this draw, every term of $Z_t$ thus has expectation zero.
The vector $p_t$ is already known after block $t$, and all terms of $Z_t$ belong to later blocks, so $\E\inner{p_t}{Z_t}=0$.
We now sum the other three terms in \eqref{eq:sampled-expand} over $t<n$.

\paragraph{The three sums.}
As in the proof of Theorem~\ref{thm:ball-upper}, Lemma~\ref{lem:hilbert} implies that $\sum_{t<n}\norm{D_t}^2\le\pi^2\sum_{j=1}^{n-1}H_j^{-2}$.
The terms of $Z_t$ are orthogonal in expectation.
Since $\norm{y_{s,i}-u_t}\le2$ and the variance of $\ind{I_{s,i}=t}$ is at most $A_{st}$, we get
\[
\sum_{t<n}\E\norm{Z_t}^2\;\le\;\frac4S\sum_{s=2}^{n}\sum_{t<s}A_{st}\;\le\;\frac{4n}S .
\]

It remains to bound the sum of $\E\inner{D_t}{Z_t}$, which can be positive because the adversary may react to the random errors.
Let $Z_t^{(s)}$ be the part of $Z_t$ that comes from the blocks up to $s$.
The terms of the later blocks have expectation zero conditioned on everything that happens up to block $s$, so $\E\inner{\bar y_s}{Z_t}=\E\inner{\bar y_s}{Z_t^{(s)}}$, and this is zero for $s\le t$.
For $W_s=\sum_{t<s}A_{st}\,Z_t^{(s)}$, we thus have
\[
\sum_{t<n}\E\inner{D_t}{Z_t}\;=\;\sum_{s=2}^{n}\E\inner{\bar y_s}{W_s}\;\le\;\sum_{s=2}^{n}\bigl(\E\norm{W_s}^2\bigr)^{1/2} .
\]
A round of block $\ell\le s$ with the index $I=I_{\ell,i}$ contributes to $S\,W_s$ the vector $A_{sI}(y_{\ell,i}-u_I)$ minus its conditional expectation.
These contributions are again orthogonal in expectation, and it follows that $\E\norm{W_s}^2\le\frac4SK_s$ for
\[
K_s\;=\;\sum_{\ell=2}^{s}\sum_{t<\ell}A_{\ell t}\,A_{st}^2\;=\;\frac1{H_{s-1}^2}\sum_{t=1}^{s-1}\kappa_{s-t}^2\sum_{\ell=t+1}^{s}\frac{\kappa_{\ell-t}}{H_{\ell-1}} .
\]
The inner sum is at most $H_{s-t}/H_t$, because $H_{\ell-1}\ge H_t$.
Since $\kappa_k$ is decreasing in $k\ge1$ and $H_1=2$, we have $H_s\le H_t+H_{s-t}\le H_t\,H_{s-t}$, and hence $\frac1{H_t}\le\frac{H_{s-t}}{H_s}$.
This shows that
\[
K_s\;\le\;\frac1{H_{s-1}^2\,H_s}\sum_{j\ge1}\kappa_j^2H_j^2\;=\;O\bigl(H_{s-1}^{-3}\bigr) .
\]

\paragraph{The number of rounds.}
Altogether, the average error is at most
\[
\frac1n+\Bigl(\frac{\pi^2}n\sum_{j=1}^{n-1}\frac1{H_j^2}+\frac4S+O\Bigl(\frac1{\sqrt S}\Bigr)\cdot\frac1n\sum_{j=1}^{n-1}\frac1{H_j^{3/2}}\Bigr)^{1/2} .
\]
Since $H_j=\log j+O(1)$, the averages of $H_j^{-2}$ and $H_j^{-3/2}$ over $j<n$ are $\frac1{\log^2n}+O(\frac1{\log^3n})$ and $O(\frac1{\log^{3/2}n})$.
For $S=\ceil{\log^3n}$, the sum in parentheses is thus $\frac{\pi^2}{\log^2n}+O(\frac1{\log^3n})$.
Hence there is an absolute constant $C_1\ge1$ such that the average error is at most $\frac{\pi}{\log n}+\frac{C_1}{\log^2n}$ for all $n\ge2$.

Now let $\eps\in(0,1]$ and $n=\ceil{e^{\pi/\eps+C_1}}$.
Then $\eps\log n-\pi\ge\eps C_1\ge\frac{C_1}{\log n}$, where the last step holds because $\log n\ge\frac\pi\eps$.
Therefore, the average error is at most $\eps$, and the number of rounds is $n\ceil{\log^3n}=O(\eps^{-3}e^{\pi/\eps})$.
This proves the upper bound in Theorem~\ref{thm:sampled-ball}.

\subsection{The Adversary}

We now show that $\Ns(\ball2,\eps)\ge\frac c{\eps^3}e^{\pi/\eps}$ for a sufficiently small constant $c>0$, provided that $d\ge C/\eps^5$ for a sufficiently large constant $C$.
We can assume that $\eps$ is smaller than any given absolute constant, because otherwise this bound is at most $1$ for a suitable choice of $c$.
We consider any $T<\frac c{\eps^3}e^{\pi/\eps}$ and construct a random adversary for which every forecaster has an average error larger than $\eps$.
The adversary draws random signs before the first round, and then its outcomes only depend on these signs and on the past predictions.
As in the proof of Lemma~\ref{lem:easiest}, we can fix the private randomness of the forecaster, so that $v_t$ is a function of $y_1,\ldots,y_{t-1}$.

\paragraph{Blocks.}
Let $b=\floor{10^{-6}/\eps^2}$ and $M=\ceil{b/\eps}$.
The adversary divides the rounds into blocks, which we number by $j=0,1,2,\ldots$.
We say that a prediction is \emph{new} in the block in which it is used for the first time, and \emph{old} in all later blocks.
A block ends as soon as some new prediction has been used $b$ times, or when it has $M$ rounds.
Within a block, the adversary measures the time by a number $\tau$, which we call the \emph{energy}.
It is zero at the beginning of the block.
If a new prediction is used for the $k$-th time, then the energy increases by $2k-1$, so that $k$ uses increase it by $k^2$ in total.
If an old prediction is used, then the energy increases by $1$.
Since the $r$-th round of a block increases the energy by at most $2r-1$, it is at most $M^2$.
The \emph{state} $(j,\tau)$ of a round consists of its block and of the energy before this round.
It is determined by the earlier predictions.

\paragraph{Outcomes.}
Let $e_l$ for $l\ge0$ and $f_{j,a}$ for $j\ge0$ and $0\le a\le M^2$ be orthonormal vectors.
In the state $(j,\tau)$, the outcome will be the image of $x_j+z_{j,\tau}$ under a random matrix, where
\[
x_j\;=\;\sqrt{\frac{1-2\eps}{V_{j+1}}}\;\sum_{l=0}^{j}\alpha_{j-l}\,e_l
\qquad\text{and}\qquad
z_{j,\tau}\;=\;\sqrt\eps\,\sum_{a=0}^{\tau}w_{\tau-a}\,f_{j,a} .
\]
Here $\alpha_k$ are the weights in \eqref{eq:alpha}, $V_k=\sum_{u=0}^{k-1}\alpha_u^2$, and $w_0,w_1,\ldots$ are nonnegative weights with $\sum_{x=0}^{M^2}w_x^2\le1$ that we choose below.
Thus $\norm{x_j}^2=1-2\eps$ and $\norm{z_{j,\tau}}^2\le\eps$.
Up to its normalization, the first part is the outcome from Section~\ref{sec:constant-factor}, and it is the same in all rounds of a block.
The second part has a similar form with the energy in place of the time, and it begins again in every block.

\paragraph{Tests.}
Suppose that a prediction is used for the first time in the state $(i,\sigma)$.
We test it with the vectors
\[
g_i^\Lambda\;=\;\frac1{\sqrt{V_\Lambda}}\,\sum_{u=0}^{\Lambda-1}\alpha_u\,e_{i+1+u}
\qquad\text{and}\qquad
h_{i,\sigma}\;=\;\sum_{a=0}^{M^2-\sigma}w_a\,f_{i,\sigma+a} ,
\]
which have norm at most $1$.
We can choose the length $\Lambda\ge1$ of the first test after the end of the game.
The earlier outcomes have states $(j,\tau)$ with $j<i$, or with $j=i$ and $\tau<\sigma$.
Hence they do not contain any of the basis vectors that occur in the two tests.
By \eqref{eq:conv}, we have
\begin{equation}
\label{eq:block-tests}
\inner{g_i^\Lambda}{x_j}\;=\;\sqrt{\frac{1-2\eps}{V_\Lambda\,V_{j+1}}}\quad\text{for } i<j\le i+\Lambda ,\qquad
\inner{h_{i,\sigma}}{z_{i,\tau}}\;=\;\sqrt\eps\,\rho(\tau-\sigma)\quad\text{for }\tau\ge\sigma ,
\end{equation}
where $\rho(x)=\sum_{a=0}^{x}w_a\,w_{x-a}$.
Moreover, $\inner{g_i^\Lambda}{x_j}=0$ for $j\le i$ and $\inner{h_{i,\sigma}}{z_{j,\tau}}=0$ for $j\ne i$, and all inner products are nonnegative.
Thus the first test detects the outcomes in all later blocks, but not the outcome $x_i$, which the forecaster may already know when it uses the prediction for the first time.
The second test detects the outcomes in this block.

\paragraph{The weights of the second part.}
The number $\rho(x)$ describes how much the second test detects if the energy has increased by $x$ since the first use of a prediction.
We choose the weights such that $\rho(x)$ is always at least of order $\sqrt\eps$, and of constant order if $x$ is close to $b^2$.
The first property leads to an error for every prediction that is mainly used in a single block.
The second property leads to an error for every block that ends early, because the energy of such a block is at least $b^2$.
Since the sum of the squared weights is at most $1$, we cannot achieve a constant order for all $x$.
Let
\[
w_x^2\;=\;\frac14\min\Bigl\{\frac{1}{b\sqrt{x+1}},\,\frac{b^2}{(x+1)^2}\Bigr\}+\frac{20\sqrt\eps}{x+1} .
\]
The sum of the first terms over all $x\ge0$ is at most $\frac14(2+1)$, and the sum of the second terms over $x\le M^2$ tends to zero with $\eps$, so the sum of all $w_x^2$ with $x\le M^2$ is at most $1$.
Since the weights are decreasing, we have $\rho(x)\ge(x+1)\,w_x^2$, and therefore
\begin{equation}
\label{eq:payments}
\rho(x)\;\ge\;20\sqrt\eps\qquad\text{and}\qquad\rho(x)\;\ge\;\frac14\min\Bigl\{\frac{\sqrt{x+1}}b,\,\frac{b^2}{x+1}\Bigr\} .
\end{equation}

\paragraph{Random signs.}
As in Section~\ref{sec:any-horizon}, we use random matrices to reduce the dimension.
Let $d_1=\floor{d/2}$ and $\delta=\eps^2/1000$.
Let $Q$ and $Q'$ be random matrices with $d_1$ rows whose entries are independent and uniform in $\{\pm((1+\delta)d_1)^{-1/2}\}$, where the columns of $Q$ correspond to the vectors $e_l$ and the columns of $Q'$ to the vectors $f_{j,a}$.
We write $\hat x=Qx$ and $\hat z=Q'z$ for linear combinations $x$ of the vectors $e_l$ and $z$ of the vectors $f_{j,a}$.
In the state $(j,\tau)$, the adversary plays the outcome $(\hat x_j,\hat z_{j,\tau})$, where we identify $\R^{d_1}\times\R^{d_1}$ with a subspace of $\R^d$, and it plays $0$ if this vector has norm larger than $1$.
For a prediction $v$, let $v'$ and $v''$ denote its orthogonal projections onto the two copies of $\R^{d_1}$.

\begin{lemma}
\label{lem:good-signs}
Let $\Lambda_0=\ceil{e^{\pi/\eps-100}}$, $N=T+\Lambda_0+1$ and $m_0=\ceil{16b/\eps}$.
If $d\ge C/\eps^5$ for a sufficiently large constant $C$, then with probability at least $1-\eps^2$, the following holds for all $i,j\le T$, all $\sigma,\tau\le M^2$ and all $\Lambda\le N$.
\begin{enumerate}[label=(\alph*),nosep]
\item The vectors $(\hat x_j,\hat z_{j,\tau})$, $\hat g_i^\Lambda$ and $\hat h_{i,\sigma}$ have norm at most $1$, and we have $\inner{\hat g_i^\Lambda}{\hat x_j}\ge\inner{g_i^\Lambda}{x_j}-2\delta$ and $\inner{\hat h_{i,\sigma}}{\hat z_{j,\tau}}\ge\inner{h_{i,\sigma}}{z_{j,\tau}}-2\delta$.
\item If the forecaster uses a prediction $v$ in the state $(i,\sigma)$, then $\inner{\hat g_i^\Lambda}{v'}\le\delta$ and $\inner{\hat h_{i,\sigma}}{v''}\le\delta$.
\item Suppose that the forecaster uses a prediction $v$ in block $i$.
Let $j_1,\ldots,j_m\le T$ be any blocks with $m\le m_0$, let $R=\sum_{k=1}^{m}(\hat x_{j_k}-v')$, and let $X$ be the projection of $\sum_{k=1}^{m}x_{j_k}$ onto the span of $e_{i+1},e_{i+2},\ldots$
Then
\[
\norm R^2\;\ge\;\inner{\hat g_i^\Lambda}{R}^2+\frac12\bignorm{X-\inner{g_i^\Lambda}{X}\,g_i^\Lambda}^2 .
\]
\end{enumerate}
\end{lemma}

\begin{proof}
We use a union bound, and we note that $T$, $N$ and $M$ are at most $e^{O(1/\eps)}$.
Part (a) follows as in the proof of Theorem~\ref{thm:any-horizon}, where we use that $\norm{x_j}^2+\norm{z_{j,\tau}}^2\le1-\eps$.
There are $e^{O(1/\eps)}$ pairs of vectors, and the inequalities for one pair fail with probability at most $e^{-\Omega(d\delta^2)}$, where $d\delta^2=\Omega(C/\eps)$.

For part (b), we fix a round $t$, a state $(i,\sigma)$ and a length $\Lambda$.
We condition on the columns of $e_l$ with $l\le i$ and on the columns of $f_{j,a}$ with $j<i$, or with $j=i$ and $a<\sigma$.
The outcomes of all states before $(i,\sigma)$ only depend on these columns.
Therefore, they determine whether round $t$ has the state $(i,\sigma)$, and in this case they also determine the prediction $v=v_t$.
The two tests only use other columns, so $\inner{\hat g_i^\Lambda}{v'}$ is a sum of independent random variables with expectation zero.
By Hoeffding's inequality, it is larger than $\delta$ with probability at most $e^{-d_1\delta^2/2}$, and the same holds for $\inner{\hat h_{i,\sigma}}{v''}$.
There are $e^{O(1/\eps)}$ choices of $t$, $i$, $\sigma$ and $\Lambda$.

For part (c), we fix a round $t$, a block $i$, a length $\Lambda$ and the blocks $j_1,\ldots,j_m$, and we write $g=g_i^\Lambda$.
Let $s=\norm{X-\inner gX\,g}$.
We can assume that $s>0$, so that $X=\inner gX\,g+s\,f$ for a unit vector $f$ that is orthogonal to $g$.
We condition on $Q'$ and on the columns of $e_l$ with $l\le i$.
They determine whether round $t$ belongs to block $i$, and in this case also $v=v_t$ and the vector $O=Q\bigl(\sum_kx_{j_k}-X\bigr)-m\,v'$, whereas $f$ and $g$ only use other columns.
For $z=\inner gX-\inner{\hat g}{R}$, we have
\[
R-\inner{\hat g}{R}\,\hat g\;=\;s\hat f+z\hat g+O .
\]
By the same inequalities as before with constant precision, the numbers $\norm{\hat f}^2$ and $\norm{\hat g}^2$ are at least $\frac78$, the number $|\inner{\hat f}{\hat g}|$ is at most $\frac1{16}$, and $|\inner{\hat f}{O}|$ and $|\inner{\hat g}{O}|$ are at most $\frac1{16}\norm O$, except with probability $e^{-\Omega(d)}$.
In this case, we expand the square and get
\[
\norm{s\hat f+z\hat g+O}^2\;\ge\;\frac78(s^2+z^2)+\norm O^2-\frac18\bigl(s|z|+s\norm O+|z|\norm O\bigr)\;\ge\;\frac{s^2}2 .
\]
Part (a) implies that $\norm{\hat g}\le1$, so $\norm R^2\ge\inner{\hat g}{R}^2+\norm{R-\inner{\hat g}{R}\,\hat g}^2$, and the claim follows.
The number of possible lists $j_1,\ldots,j_m$ is at most $(T+2)^{m_0}=e^{O(1/\eps^4)}$, because $m_0=O(1/\eps^3)$.
If $C$ is sufficiently large, then all failure probabilities add up to at most $\eps^2$.
\end{proof}

\subsection{The Error of a Single Prediction}

From now on, we assume that the properties in Lemma~\ref{lem:good-signs} hold.
In particular, the outcome in the state $(j,\tau)$ is always $(\hat x_j,\hat z_{j,\tau})$.
We use that $\frac1{\sqrt{\pi(k+1)}}\le\alpha_k\le\frac1{\sqrt{\pi k}}$, which implies together with \eqref{eq:alpha-sum} that
\begin{equation}
\label{eq:V-bounds}
\frac{\log(k+1)}\pi\;\le\;V_k\;\le\;\frac{\log(k+1)+5}\pi\qquad\text{for all } k\ge1 .
\end{equation}
In particular, $\frac1{2\eps}\le V_{\Lambda_0}\le\frac1\eps-20$.

\begin{lemma}
\label{lem:one-prediction}
Let $\Lambda\in[\Lambda_0,N]$ be a length with $V_\Lambda\le\frac3{2\eps}$ that is larger than the number of every block in the first $T$ rounds, and let $\lambda=\sqrt{1-2\eps}/V_\Lambda$.
Consider a prediction $v$ that is used $m\ge1$ times, and let $(i,\sigma)$ be the state of its first use.
Let
\[
P(v)\;=\;\sqrt\eps\,\sum_\tau\rho(\tau-\sigma) ,
\]
where the sum is over the states $(i,\tau)$ of all uses of $v$ in block $i$.
Then
\[
\Bignorm{\sum_{t:\,v_t=v}(y_t-v)}^2\;\ge\;\Bigl(\lambda-\frac{\eps^2}4\Bigr)^2m^2+\frac12\max\{0,\,P(v)-3\delta m\}^2 .
\]
\end{lemma}

The first term is the error that we would get if the first test detected all outcomes.
Let $h$ be the number of uses of $v$ in block $i$, and let $q=m-h$ be the number of later uses.
The first test only detects the later uses, so the lemma says that the uses in block $i$ do not help the forecaster.
We distinguish three situations.
If a constant fraction of the uses is in block $i$, then the second test detects a large error.
If $m$ is large, then $h\le b$ is negligible.
In all other cases, the outcomes of the later uses contain many basis vectors that the forecaster did not know when it used $v$ for the first time, and they cause an additional error that is orthogonal to the first test.

\begin{proof}
Let $R$ and $R'$ be the projections of $\sum_{t:\,v_t=v}(y_t-v)$ onto the two copies of $\R^{d_1}$.
By parts (a) and (b) of Lemma~\ref{lem:good-signs} and by \eqref{eq:block-tests}, we have $\inner{\hat h_{i,\sigma}}{R'}\ge P(v)-3\delta m$, and hence $\norm{R'}\ge\max\{0,P(v)-3\delta m\}$.
We use one half of $\norm{R'}^2$ for the second term of the claim.
It remains to show that
\begin{equation}
\label{eq:first-part}
\norm R^2+\frac12\max\{0,\,P(v)-3\delta m\}^2\;\ge\;\Bigl(\lambda-\frac{\eps^2}4\Bigr)^2m^2 .
\end{equation}
Every later use of $v$ is in a block $j$ with $i<j<\Lambda$, and then $\inner{g_i^\Lambda}{x_j}\ge\lambda$ by \eqref{eq:block-tests}.
Therefore,
\begin{equation}
\label{eq:later-uses}
\inner{\hat g_i^\Lambda}{R}\;\ge\;\lambda q-3\delta m .
\end{equation}
Note that $h\le b$, because block $i$ ends after $b$ uses of $v$, and that $\frac\eps2\le\lambda\le2\eps$.

\emph{Case 1: $h\ge\frac m5$.}
By \eqref{eq:payments}, we have $P(v)\ge20\eps h\ge4\eps m$.
The second term in \eqref{eq:first-part} is thus at least $\frac12(3\eps m)^2\ge(2\eps m)^2\ge\lambda^2m^2$.

\emph{Case 2: $m>m_0$.}
Then $h\le b\le\frac{\eps m}{16}$, and \eqref{eq:later-uses} implies that $\norm R\ge\lambda m-\frac{\lambda\eps m}{16}-3\delta m\ge(\lambda-\frac{\eps^2}4)m$.

In the remaining cases, we have $h<\frac m5$ and $m\le m_0$, and in particular $h\le\frac q4$.
Let $L=\ceil{e^{\pi/(200\eps)}}$ and $H=L^4+L$.
By \eqref{eq:V-bounds}, we have $V_L\ge\frac1{200\eps}$, and $V_H\le\frac1{50\eps}+O(1)\le\frac1{16}V_{\Lambda_0}\le\frac1{16}V_\Lambda$.
In particular, $H\le\Lambda_0\le N$.

\emph{Case 3: at least half of the later uses are in the blocks $i+1,\ldots,i+H$.}
We use the shorter test $g_i^H$.
For these blocks, \eqref{eq:block-tests} implies that $\inner{g_i^H}{x_j}\ge\sqrt{(1-2\eps)/(V_HV_\Lambda)}\ge4\lambda$.
Hence $\norm R\ge4\lambda\cdot\frac q2-3\delta m\ge\frac85\lambda m-3\delta m\ge\lambda m$.

\emph{Case 4: more than half of the later uses are in blocks $j>i+H$.}
We apply part (c) of Lemma~\ref{lem:good-signs} to the blocks of all $m$ uses, and we write $g=g_i^\Lambda$.
We first show that
\begin{equation}
\label{eq:new-labels}
\bignorm{X-\inner gX\,g}^2\;\ge\;\frac q{3200} .
\end{equation}
For $j>i+H$, let $x_j^*$ be the part of $x_j$ that consists of the last $L$ basis vectors $e_{j-L+1},\ldots,e_j$.
Its squared norm is $(1-2\eps)\frac{V_L}{V_{j+1}}\ge\frac1{400}$, because $V_{j+1}\le V_\Lambda\le\frac3{2\eps}$.
Let $\psi$ be the sum of $x_j^*$ over all uses of $v$ in blocks $j>i+H$.
Since all coefficients are nonnegative, we have $\norm\psi^2\ge\frac q2\cdot\frac1{400}$ and $\inner X\psi\ge\norm\psi^2$.
On the other hand, the basis vectors in $x_j^*$ have an index larger than $i+1+L^4$, so their coefficients in $g$ are at most $\alpha_{L^4}\le L^{-2}$, and therefore $\inner g{x_j^*}\le L\cdot L^{-2}=\frac1L$.
We also have $\inner gX\le\norm X\le q$.
It follows that
\[
\bignorm{X-\inner gX\,g}\,\norm\psi\;\ge\;\inner{X}{\psi}-\inner gX\inner g\psi\;\ge\;\norm\psi^2-\frac{q^2}L\;\ge\;\frac12\norm\psi^2 ,
\]
where the last step holds because $q\le m_0=O(1/\eps^3)$, whereas $L$ is exponential in $1/\eps$.
This proves \eqref{eq:new-labels}.

By part (c) of Lemma~\ref{lem:good-signs} and \eqref{eq:later-uses}, we get $\norm R^2\ge(\lambda q-3\delta m)^2+\frac q{6400}$.
Since $h\le b\le\frac{10^{-6}}{\eps^2}$ and $h\le\frac q4$, we also have
\[
\lambda^2m^2\;=\;\lambda^2q^2+\lambda^2h(2q+h)\;\le\;\lambda^2q^2+4\cdot10^{-6}\cdot\frac94\,q\;\le\;\lambda^2q^2+\frac q{6400} .
\]
We combine these two bounds and use that $6\delta\le\frac{\eps^2}4\le\lambda$.
This gives
\[
\Bigl(\lambda-\frac{\eps^2}4\Bigr)^2m^2\;\le\;\lambda^2m^2-\frac{\lambda\eps^2}4m^2\;\le\;\lambda^2q^2+\frac q{6400}-6\lambda\delta qm\;\le\;(\lambda q-3\delta m)^2+\frac q{6400}\;\le\;\norm R^2 .\qedhere
\]
\end{proof}

\subsection{Proof of the Lower Bound}

It remains to add up the errors of all predictions.
We first show that every block that ends early contributes to the second part of the error.

\paragraph{Blocks that end early.}
Consider a block that ends because a new prediction has been used $b$ times, and let $E$ be the energy after its last round.
Then $E\ge b^2$.
Suppose that a new prediction is used for the $k$-th time in some round of this block, and let $x$ be the difference between the energy before this round and the energy before its first use.
We have $(k-1)^2\le x\le E-1$ and $k\le b$, so \eqref{eq:payments} implies that
\[
\rho(x)\;\ge\;\frac14\min\Bigl\{\frac{k-1}b,\,\frac{b^2}E\Bigr\}\;\ge\;\frac{b\,(k-1)}{4E}\;=\;\frac b{8E}\bigl((2k-1)-1\bigr) .
\]
Here $2k-1$ is the increase of the energy in this round, whereas an old prediction only increases the energy by $1$.
Since the block has at most $M\le\frac{b^2}2\le\frac E2$ rounds, the sum of $\rho(x)$ over all its rounds with new predictions is at least $\frac b{8E}(E-M)\ge\frac b{16}$.

Let $B$ be the number of blocks that are completed in the first $T$ rounds.
At most $T/M$ of them have $M$ rounds, and all others end early.
Hence the numbers $P(v)$ in Lemma~\ref{lem:one-prediction} satisfy
\begin{equation}
\label{eq:total-payment}
P\;:=\;\sum_vP(v)\;\ge\;\frac{\sqrt\eps\,b}{16}\Bigl(B-\frac TM\Bigr) .
\end{equation}

\paragraph{The calibration error.}
We choose the constant $c$ such that $T\le\frac{\Lambda_0b}{100\,\eps}$.
Let $\Lambda=\max\{\Lambda_0,B+1\}\le N$, and let $\xi=B/\Lambda_0$ if $B\ge\Lambda_0$, and $\xi=0$ otherwise.
Since $\alpha_k^2\le\frac1{\pi k}$, we have
\[
V_\Lambda\;\le\;V_{\Lambda_0}+\frac{\Lambda-\Lambda_0}{\pi\Lambda_0}\;\le\;\frac1\eps-20+\frac\xi\pi .
\]
Every completed block has at least $b$ rounds, so $B\le T/b$ and $\xi\le\frac1{100\,\eps}$.
Thus $\Lambda$ satisfies the assumptions of Lemma~\ref{lem:one-prediction}, and we apply this lemma to all predictions.
By the triangle inequality in $\R^2$, we get
\begin{equation}
\label{eq:two-errors}
\Bigl(\frac{\SCal_T}T\Bigr)^2\;\ge\;\Bigl(\lambda-\frac{\eps^2}4\Bigr)^2+\frac12\max\Bigl\{0,\,\frac PT-3\delta\Bigr\}^2 .
\end{equation}
Since $\frac1{1-y}\ge1+y$ for all $y<1$, we have
\[
\lambda\;\ge\;\frac{1-2\eps}{V_\Lambda}\;\ge\;\eps\,(1-2\eps)\Bigl(1+\bigl(20-\tfrac\xi\pi\bigr)\eps\Bigr)\;\ge\;\eps+\bigl(17.5-\tfrac\xi\pi\bigr)\eps^2 .
\]
If $B<\Lambda_0$, then $\xi=0$, and the average error is at least $\lambda-\frac{\eps^2}4\ge\eps+\eps^2$.

If $B\ge\Lambda_0$, then more blocks have decreased $\lambda$, but this is compensated by the second term in \eqref{eq:two-errors}.
Indeed, we have $\frac TM\le\frac{\eps T}b\le\frac{\Lambda_0}{100}\le\frac B{100}$, and hence
\[
\frac PT\;\ge\;\frac{\sqrt\eps\,b}{16}\cdot\frac{99}{100}\,B\cdot\frac{100\,\eps}{\Lambda_0b}\;\ge\;6\,\eps^{3/2}\,\xi .
\]
Since $\xi\ge1$, the second term in \eqref{eq:two-errors} is at least $\frac12(5\eps^{3/2}\xi)^2\ge12\,\eps^3\xi$.
The first term is at least $\eps^2\bigl(1+(17-\frac\xi\pi)\eps\bigr)^2\ge\eps^2+34\,\eps^3-\frac{2\xi}\pi\eps^3$.
The sum of the two terms is thus at least $\eps^2+34\,\eps^3\ge(\eps+\eps^2)^2$.

In both cases, we have $\SCal_T\ge(\eps+\eps^2)\,T$ whenever the properties in Lemma~\ref{lem:good-signs} hold.
This happens with probability at least $1-\eps^2$, and $\SCal_T$ is never negative.
Therefore, the expected calibration error is at least $(1-\eps^2)(\eps+\eps^2)\,T>\eps T$, which completes the proof of Theorem~\ref{thm:sampled-ball}.
\hfill$\qed$
\section{The Upper Bound for \texorpdfstring{$\ell_p$}{lp} Balls}
\label{sec:lp-upper}

In this section, we prove the upper bound in Theorem~\ref{thm:lp-main} for both games.
For announced distributions, it is due to \citet{fishelson2026harmonic}, and we extend it to sampled predictions.
We use the same approach as in Section~\ref{sec:sampling}, but we need a different potential for $p<2$.

For announced distributions, \citet[Theorem E.1]{fishelson2026harmonic} show that for some $T\le\exp\bigl(\frac C\eps\min\{\pstar,\log(2d)\}\bigr)$ their algorithm satisfies $\Cal_T\le\eps T$ for every sequence of outcomes in $\ball p$.
In the first round, this algorithm announces a fixed prediction.
After every round, it stores an average of the past outcomes, and in every later round it announces a distribution over the stored averages.
It therefore uses at most $T$ different predictions, so we can repeat it as in Construction~\ref{con:repeat}.
In this way, we extend the result to the sampled game.

\begin{theorem}
\label{thm:lp-sampled}
There is an absolute constant $C>0$ such that $\log\Ns(\ball p,\eps)\le\frac C\eps\min\{\pstar,\log(2d)\}$ for all $1\le p\le\infty$, $d\ge1$ and $\eps\in(0,1]$.
\end{theorem}

For $p\ge2$, we can apply Lemma~\ref{lem:repeat} with a suitable $r$.
For $p<2$, the condition $\norm x_p\le\norm x_r$ in this lemma does not hold for any $r\ge2$, and we use a potential with $r\le2$ instead.
The following lemma bounds the increase of both potentials in one round.

\begin{lemma}
\label{lem:martingale}
Let $x\in\R^d$, and let $\xi$ be a random vector in $\R^d$ that takes finitely many values and satisfies $\E[\xi]=0$.
\begin{enumerate}[label=(\roman*),nosep]
\item If $2\le r<\infty$, then $\E\bigl[\norm{x+\xi}_r^2\bigr]\le\norm x_r^2+2(r-1)\,\E\bigl[\norm\xi_r^2\bigr]$.
\item If $1\le r\le2$, then $\E\bigl[\norm{x+\xi}_r^r\bigr]\le\norm x_r^r+2\,\E\bigl[\norm\xi_r^r\bigr]$.
\end{enumerate}
\end{lemma}

The second part goes back to \citet{vonbahr1965inequalities}, and the first part is a well-known consequence of the smoothness of $\ell_r$.
We include a short proof of both parts.

\begin{proof}
Let $f(x)=\norm x_r^2$ and $c=r-1$ in the first part, and let $f(x)=\norm x_r^r$ and $c=1$ in the second part.
In both cases $f$ is convex, and for all $x,y\in\R^d$ it satisfies
\begin{equation}
\label{eq:smooth}
f(x+y)+f(x-y)\;\le\;2f(x)+2c\,f(y) .
\end{equation}
For $r\ge2$ this was proved by \citet{ball1994sharp}.
For $r\le2$ it suffices to consider a single coordinate.
For real numbers $x$ and $y$, the concavity of $z\mapsto z^{r/2}$ implies that $|x+y|^r+|x-y|^r\le2(x^2+y^2)^{r/2}\le2|x|^r+2|y|^r$.

We apply \eqref{eq:smooth} with $y=\xi$ and take expectations.
Since $\E[\xi]=0$, Jensen's inequality shows that $\E[f(x-\xi)]\ge f(x)$, and we get $\E[f(x+\xi)]\le f(x)+2c\,\E[f(\xi)]$.
\end{proof}

\begin{proof}[Proof of Theorem~\ref{thm:lp-sampled}]
Let $F$ be the forecaster of \citet{fishelson2026harmonic} with $n$ rounds and average error at most $\eps/2$, so that $\log n\le\frac{C}{\eps}\min\{\pstar,\log(2d)\}$.
We repeat it as in Construction~\ref{con:repeat} with blocks of length $S=\ceil{(16e/\eps)^{r_*}}$, where $r_*=\min\{\pstar,\max\{2,\log d\}\}$.
Since $r_*\le3\min\{\pstar,\log(2d)\}$ and $\log(16e/\eps)=O(1/\eps)$, we have $\log S\le2r_*\log(16e/\eps)=O(\frac1\eps\min\{\pstar,\log(2d)\})$, so the number of rounds $T=nS$ satisfies the claimed bound.
It remains to show that the sampling increases the average error by at most $\frac\eps2$.

\emph{The case $p\ge2$.}
Let $r=r_*$.
Then $2\le r\le p$, and $\norm x_p\le\norm x_r\le e\norm x_p$ for any $x\in\R^d$, because either $r=p$, or $d^{1/r}\le e$.
Hence we can apply Lemma~\ref{lem:repeat} with $D=2e$.
The additional average error is at most $2e\sqrt{2(r-1)/S}$, which is at most $\frac\eps2$ because $S\ge(16e/\eps)^r\ge2(r-1)(4e/\eps)^2$ for $r\ge2$.

\emph{The case $p<2$.}
Let $r$ be the dual exponent of $r_*$.
Then $p\le r\le2$, and $\norm x_r\le\norm x_p\le d^{1/p-1/r}\norm x_r\le e\norm x_r$ for any $x\in\R^d$, because either $r=p$, or $d^{1/p-1/r}\le d^{1/r_*}\le e$.
In particular, $\norm{y_t-v}_r\le2$ for every prediction $v$.
We define the vectors $\Xi_t(v)$ as in the proof of Lemma~\ref{lem:repeat}, and we condition on everything that happens before the draw of $v_t$.
By \eqref{eq:split}, it suffices to show that $\E\bigl[\sum_v\norm{\Xi_T(v)}_p\bigr]\le\frac\eps2T$.
For any prediction $v$, let $a=\mu_{j(t)}(v)$ be the conditional probability of $v_t=v$, so that $\Xi_t(v)=\Xi_{t-1}(v)+(\ind{v_t=v}-a)(y_t-v)$.
The expectation of $|\ind{v_t=v}-a|^r$ is $a(1-a)^r+(1-a)a^r\le2a$, so part (ii) of Lemma~\ref{lem:martingale} shows that the conditional expectation of $\norm{\Xi_t(v)}_r^r$ is at most $\norm{\Xi_{t-1}(v)}_r^r+2^{r+2}a$.
Hence the expectation of the potential $\sum_v\norm{\Xi_t(v)}_r^r$ increases by at most $2^{r+2}$ in every round.
Since $n=\frac TS$, $\frac1r+\frac1{r_*}=1$ and $2^{1+2/r}\le8$, Jensen's inequality and H\"older's inequality for the sum over at most $n$ predictions imply that
\[
\E\Bigl[\sum_v\norm{\Xi_T(v)}_p\Bigr]\le e\,n^{1/r_*}\Bigl(\E\Bigl[\sum_v\norm{\Xi_T(v)}_r^r\Bigr]\Bigr)^{1/r}\le e\,n^{1/r_*}\bigl(2^{r+2}\,T\bigr)^{1/r}\le8e\,T\,S^{-1/r_*}\le\frac\eps2T .\qedhere
\]
\end{proof}
\section{Norms That Contain a Cube}
\label{sec:products}

In this section, we extend our lower bounds for the cube to all norms whose unit ball contains a high-dimensional cube as a section, and we apply them to products of Euclidean balls and to polytopes.

\begin{proposition}
\label{prop:section}
Let $Y$ be the unit ball of a norm $\norm\cdot$ on $\R^d$, and suppose that there is a linear map $J:\R^m\to\R^d$ satisfying $\norm{Jx}=\norm x_\infty$ for all $x\in\R^m$.
If the calibration error for outcomes in $Y$ is measured in $\norm\cdot$, then $\Nr(Y,\eps)\ge\Nr([-1,1]^m,\eps)=\Nr([0,1]^m,\eps/2)$ for any $\eps>0$, and the same holds for $\Ns$.
\end{proposition}

\begin{proof}
For any $i\in[m]$, the functional $Jx\mapsto x_i$ is well-defined on the image of $J$ and has norm at most $1$, so by the Hahn--Banach theorem we can extend it to a linear functional on $\R^d$ with norm at most $1$.
Together, these functionals define a linear map $P:\R^d\to\R^m$ satisfying $P(Jx)=x$ for all $x\in\R^m$ and $\norm{Pv}_\infty\le\norm v$ for all $v\in\R^d$.

Given a forecaster for $Y$, we construct a forecaster for $[-1,1]^m$ with the same guarantee.
When the outcome is $x_t\in[-1,1]^m$, we give $Jx_t\in Y$ to the forecaster for $Y$.
When this forecaster announces a distribution $\mu_t$, we announce the distribution $\nu_t$ of $Pv$ for $v\sim\mu_t$, which is supported on $[-1,1]^m$.
For any $u\in[-1,1]^m$ we have
\[
\Bignorm{\sum_{t=1}^T\nu_t(u)(x_t-u)}_\infty
=\Bignorm{\sum_{v:Pv=u}P\sum_{t=1}^T\mu_t(v)(Jx_t-v)}_\infty
\le\sum_{v:Pv=u}\Bignorm{\sum_{t=1}^T\mu_t(v)(Jx_t-v)} .
\]
Summing over $u$ shows that the calibration error does not increase.
The same argument applies to sampled predictions, where we announce $Pv_t$ and keep $v_t$ private.
Finally, the map $y\mapsto2y-1$ from $[0,1]^m$ to $[-1,1]^m$ multiplies all calibration errors by $2$.
\end{proof}

\begin{corollary}[Products of Euclidean balls]
\label{cor:products}
Let $Y=\{(y_1,\ldots,y_k):y_i\in B_2^{d_i}\}$ be a product of $k$ Euclidean unit balls, with the norm $\max_i\norm{y_i}_2$.
For any $\beta>0$ there exists $c_\beta>0$ such that $\log\Nr(Y,\eps)\ge\frac{c_\beta\log k}{\eps}$ for all $\eps\in(0,1/16]$ and $k\ge\eps^{-(2+\beta)}$.
Moreover, for any $\eta>0$ there exists $\eps_0>0$ such that $\log\Nr(Y,\eps)\ge\frac{(2-\eta)\log k-6\log(2/\eps)}{\eps}$ for all $\eps\in(0,\eps_0)$ and $k\ge1$.
\end{corollary}

\begin{proof}
We choose a unit vector $u_i\in\R^{d_i}$ for each $i\in[k]$ and define $J(x)=(x_1u_1,\ldots,x_ku_k)$.
By Proposition~\ref{prop:section}, $\Nr(Y,\eps)\ge\Nr([-1,1]^k,\eps)=\Nr([0,1]^k,\eps/2)$.
The claims follow from Theorem~\ref{thm:lp-lower} with $p=\infty$ and from Theorem~\ref{thm:cube-lower}.
\end{proof}

\citet[Corollary E.4]{fishelson2026harmonic} show that $\log\Nr(Y,\eps)\le\frac{C\log(2k)}{\eps}$ for an absolute constant $C$.
Hence the exponent is of order $\frac{\log k}\eps$ for $k\ge\eps^{-(2+\beta)}$, no matter how large the dimensions $d_1,\ldots,d_k$ are.

The same proof applies to symmetric polytopes.
If $Y$ has $m$ pairs of opposite facets, then $\log\Nr(Y,\eps)\le\frac{C\log(2m)}\eps$ by \citet[Corollary E.3]{fishelson2026harmonic}, and this is optimal up to a constant factor if Proposition~\ref{prop:section} applies with a cube of dimension $m'\ge\max\{m^c,\eps^{-(2+\beta)}\}$ for some constants $c,\beta>0$.
\section{Formal Verification}
\label{sec:lean}

We formalized both versions of the calibration problem and our results in Lean~4 \citep{demoura2021lean} using the library Mathlib \citep{mathlib2020}.
In this section, we present the definitions that are needed to read the formal statements, and we list the formal theorems.
The code is included in the ancillary files of the arXiv version of this paper.

\paragraph{Definitions.}
A deterministic forecaster is a function that maps the past outcomes to a distribution with finite support, and the calibration error is defined as in \eqref{eq:cal}:
\begin{Verbatim}[fontsize=\small,commandchars=\\\{\},codes={\catcode`\$=3\catcode`\^=7\catcode`\_=8},xleftmargin=1em]
def Strategy (F : Set E) := (t : $\mathbb{N}$) $\to$ (Fin t $\to$ E) $\to$ Forecast F

noncomputable def cal \{F : Set E\} ($\sigma$ : Strategy F) (y : $\mathbb{N}$ $\to$ E) (T : $\mathbb{N}$) : $\mathbb{R}$ :=
  $\sum$ p $\in$ $\sigma$.reports y T, $\|\sum$ t $\in$ range T, $\sigma$.play y t p $\bullet$ (y t - p)$\|$
\end{Verbatim}
For announced distributions, an upper bound on the number of rounds consists of a single deterministic forecaster whose calibration error is small for every sequence of outcomes, so it holds against every adaptive adversary.
For sampled predictions, upper bounds are stated for adaptive adversaries.

We state lower bounds for both versions of the problem at the same time, as follows:
\begin{Verbatim}[fontsize=\small,commandchars=\\\{\},codes={\catcode`\$=3\catcode`\^=7\catcode`\_=8},xleftmargin=1em]
def Hard (F O : Set E) ($\varepsilon$ x : $\mathbb{R}$) : Prop :=
  $\forall$ T : $\mathbb{N}$, 1 $\leq$ T $\to$ Real.log T < x $\to$ $\exists$ L : Law O,
    ($\forall$ $\rho$ : RandomStrategy F O T, $\varepsilon$ * T < $\sum$ $\omega$, L.prob $\omega$ * $\rho$.score (L.y $\omega$)) $\wedge$
    $\forall$ $\rho$ : RandomSampled F O T, $\varepsilon$ * T < $\sum$ $\omega$, L.prob $\omega$ * $\rho$.score (L.seq $\omega$)
\end{Verbatim}
Here \texttt{F} is the set of possible predictions, \texttt{O} is the set of possible outcomes, and \texttt{L} is the distribution of a random sequence of outcomes that takes finitely many values.
In words, for any number of rounds $T<e^x$ there is an oblivious adversary such that the expected calibration error of every forecaster is larger than $\eps T$.
The two types \texttt{RandomStrategy} and \texttt{RandomSampled} represent the forecasters in the two versions of the problem, which may use private randomness.

For example, the formal version of Theorem~\ref{thm:ball-factor} is as follows, where \texttt{LogHorizonLE} expresses an upper bound on $\log\Nr$:
\begin{Verbatim}[fontsize=\small,commandchars=\\\{\},codes={\catcode`\$=3\catcode`\^=7\catcode`\_=8},xleftmargin=1em]
def BallFactor : Prop :=
  $\exists$ C : $\mathbb{R}$, 0 < C $\wedge$ $\forall$ (d : $\mathbb{N}$) ($\varepsilon$ : $\mathbb{R}$), 0 < $\varepsilon$ $\to$ $\varepsilon$ $\leq$ 1 $\to$ C / $\varepsilon$ \^{} 5 $\leq$ d $\to$
    LogHorizonLE (ball2 d) (ball2 d) $\varepsilon$ (Real.pi / $\varepsilon$) $\wedge$
    Hard (ball2 d) (ball2 d) $\varepsilon$ (Real.pi / $\varepsilon$ - 9)
\end{Verbatim}

The lower bound in Theorem~\ref{thm:sampled-ball} uses an adaptive adversary, so we state this theorem without \texttt{Hard}:
\begin{Verbatim}[fontsize=\small,commandchars=\\\{\},codes={\catcode`\$=3\catcode`\^=7\catcode`\_=8},xleftmargin=1em]
def SampledGuarantee (F O : Set E) (T : $\mathbb{N}$) ($\varepsilon$ : $\mathbb{R}$) : Prop :=
  $\exists$ $\sigma$ : SampledStrategy F, $\forall$ A : Opponent O, expScore $\sigma$ A T [] $\leq$ $\varepsilon$ * T

def SampledBall : Prop :=
  $\exists$ c C : $\mathbb{R}$, 0 < c $\wedge$ 0 < C $\wedge$ $\forall$ (d : $\mathbb{N}$) ($\varepsilon$ : $\mathbb{R}$), 0 < $\varepsilon$ $\to$ $\varepsilon$ $\leq$ 1 $\to$
    ($\exists$ T : $\mathbb{N}$, 1 $\leq$ T $\wedge$ T $\leq$ C / $\varepsilon$ \^{} 3 * Real.exp (Real.pi / $\varepsilon$) $\wedge$
      SampledGuarantee (ball2 d) (ball2 d) T $\varepsilon$) $\wedge$
    (C / $\varepsilon$ \^{} 5 $\leq$ d $\to$ $\forall$ T : $\mathbb{N}$, 1 $\leq$ T $\to$ T < c / $\varepsilon$ \^{} 3 * Real.exp (Real.pi / $\varepsilon$) $\to$
      $\exists$ L : AdaptiveLaw (ball2 d), $\forall$ $\rho$ : SampledForecaster (ball2 d) (ball2 d) T,
        $\varepsilon$ * T < $\sum$ $\omega$, L.prob $\omega$ * $\rho$.score (L.A $\omega$))
\end{Verbatim}
Here \texttt{$\sigma$} maps the past predictions and outcomes to the distribution of the next prediction, \texttt{A} maps them to the next outcome, and \texttt{expScore} is the expected calibration error after \texttt{T} rounds.
Since \texttt{A} can be chosen after \texttt{$\sigma$}, it can also react to the distribution of the present round.
In the lower bound, \texttt{L} is a random adaptive adversary, and \texttt{$\rho$} is a forecaster that may use additional private randomness.

\paragraph{Verified statements.}
Table~\ref{tab:lean} lists the formal versions of all theorems, lemmas, propositions and corollaries.
They have the same constants as the results in this paper, and the same or slightly weaker assumptions, so they are at least as strong.
Except for Theorem~\ref{thm:sampled-ball}, which only concerns sampled predictions, all lower bounds on the number of rounds cover both versions of the problem, and so do the upper bounds in Theorems~\ref{thm:cube-main} and~\ref{thm:lp-main} and in the second part of Theorem~\ref{thm:ball-main}.
The formal versions of Theorems~\ref{thm:blocks}, \ref{thm:ball-lower} and~\ref{thm:pulses} are stated for deterministic forecasters, which is sufficient by Lemma~\ref{lem:easiest}.
The formal versions of Theorems~\ref{thm:cube-main} to~\ref{thm:lp-main} combine the upper and lower bounds from the later sections.
The formal proofs follow the arguments in this paper, up to small changes that are convenient for the formalization.
The formalization also contains a complete proof of the upper bound in Theorem~\ref{thm:lp-main}, which we cite from \citet{fishelson2026harmonic}.
The proofs use Lean~4.37.1, version 4.37.1 of Mathlib, and only the standard axioms \texttt{propext}, \texttt{Classical.choice} and \texttt{Quot.sound}.

\begin{table}[H]
\centering
\small
\begin{tabular}{@{}ll@{\hspace{1.3em}}ll@{}}
\toprule
Result & Lean theorem & Result & Lean theorem\\
\midrule
Theorem~\ref{thm:cube-main} & \texttt{cubeMain} & Lemma~\ref{lem:pulse-pairing} & \texttt{pulseVisible}\\
Theorem~\ref{thm:ball-main} & \texttt{ballFactor}, \texttt{ballMain} & Lemma~\ref{lem:collisions} & \texttt{pulseCollisions}\\
Theorem~\ref{thm:lp-main} & \texttt{lpMain} & Lemma~\ref{lem:hidden} & \texttt{pulseHidden}\\
Theorem~\ref{thm:algorithm-main} & \texttt{anyHorizon}, \texttt{exactRounds} & Theorem~\ref{thm:pulses} & \texttt{pulses}\\
Theorem~\ref{thm:sampled-main} & \texttt{sampledBall} & Theorem~\ref{thm:cube-lower} & \texttt{cubeBinary}\\
Lemma~\ref{lem:easiest} & \texttt{easiest} & Theorem~\ref{thm:any-horizon} & \texttt{anyHorizon}\\
Lemma~\ref{lem:replay} & \texttt{replay} & Corollary~\ref{cor:exact-rounds} & \texttt{exactRounds}\\
Lemma~\ref{lem:hilbert} & \texttt{hilbertIdentity} & Bounds \eqref{eq:phi-bounds} on $\Phi_T$ & \texttt{phiBounds}\\
Theorem~\ref{thm:ball-upper} & \texttt{ballUpper} & Theorem~\ref{thm:ball-factor} & \texttt{ballFactor}\\
Lemma~\ref{lem:level} & \texttt{levelSets} & Theorem~\ref{thm:ball-constant} & \texttt{ballConstant}\\
Theorem~\ref{thm:cube-upper} & \texttt{cubeUpper} & Formula \eqref{eq:phi-constant} for $\Phi_T$ & \texttt{phiConstant}\\
Corollary~\ref{cor:anytime} & \texttt{anytime} & Factorization norm, Section~\ref{sec:ball-constant} & \texttt{triangleConstant}\\
Lemma~\ref{lem:fresh} & \texttt{freshTests} & Theorem~\ref{thm:sampled} & \texttt{sampledUpper}\\
Lemma~\ref{lem:blocks} & \texttt{blockTests} & Theorem~\ref{thm:sampled-ball} & \texttt{sampledBall}\\
Theorem~\ref{thm:blocks} & \texttt{blocks} & Lemma~\ref{lem:repeat} & \texttt{repetition}\\
Theorem~\ref{thm:lp-lower} & \texttt{lpLower} & Example $T=2$, Section~\ref{sec:sampling} & \texttt{twoRounds}\\
Corollary~\ref{cor:all-dim} & \texttt{allDimensions} & Lemma~\ref{lem:anticipate} & \texttt{LpFixedAux.anticipate}\\
Lemma~\ref{lem:first} & \texttt{firstTests} & Lemma~\ref{lem:good-signs} & \texttt{goodSigns}\\
Lemma~\ref{lem:sharp} & \texttt{sharpTests} & Lemma~\ref{lem:one-prediction} & \texttt{onePrediction}\\
Proposition~\ref{prop:limits} & \texttt{testLimits} & Theorem~\ref{thm:lp-sampled} & \texttt{lpSampled}\\
Theorem~\ref{thm:ball-lower} & \texttt{ballLower} & Lemma~\ref{lem:martingale} & \texttt{smoothNorms}\\
Theorem~\ref{thm:ball-rounds} & \texttt{ballRounds} & Proposition~\ref{prop:section} & \texttt{cubeSection}\\
Theorem~\ref{thm:lp-constant} & \texttt{lpConstant} & Corollary~\ref{cor:products} & \texttt{products}\\
\bottomrule
\end{tabular}
\caption{The formal theorems.}
\label{tab:lean}
\end{table}
\end{document}